%% file: main_v9.tex
\pdfoutput=1
\makeatletter
\IfFileExists{arXiv_MMC_v9_submission/sections/intro.tex}{\def\draftdir{arXiv_MMC_v9_submission/}}{\def\draftdir{}}
\ifx\draftdir\@empty\else\edef\input@path{{\draftdir}}\fi
\makeatother
\PassOptionsToPackage{table,dvipsnames}{xcolor}
\PassOptionsToPackage{capitalize}{cleveref}
\PassOptionsToPackage{shortlabels}{enumitem}
\RequirePackage{amsmath}
\RequirePackage{amsthm}
\documentclass[band,gold]{mllab_preprint}
\graphicspath{{\draftdir}}
\usepackage{amssymb,mathtools}
\usepackage{algorithm}
\usepackage{algorithmic}
\renewcommand{\algorithmicrequire}{\textbf{Input:}}
\usepackage{float}
\hypersetup{pdftitle={Generative Couplings via Majorization--Minimization}}
\newcommand{\algorithmtitle}[2]{\refstepcounter{algorithm}\label{#2}Algorithm~\thealgorithm\ (#1)}

\theoremstyle{plain}
\newtheorem{theorem}{Theorem}[section]
\newtheorem{proposition}[theorem]{Proposition}
\newtheorem{lemma}[theorem]{Lemma}
\newtheorem{corollary}[theorem]{Corollary}
\theoremstyle{definition}
\newtheorem{definition}[theorem]{Definition}
\newtheorem{assumption}{Assumption}

\crefname{assumption}{Assumption}{Assumptions}
\theoremstyle{remark}
\newtheorem{remark}[theorem]{Remark}

\input{math_commands}

\title{Generative Couplings via Majorization–Minimization}
\author[1]{Mathieu Chalvidal}
\author[1,2]{Eric Vanden-Eijnden}
\affiliation[1]{ML Lab, Capital Fund Management}
\affiliation[2]{Courant Institute, NYU}
\abstract{
We cast deep generative modeling as a functional minimization problem in the space of coupling distributions pairing a tractable source $\mu_0$ to a targeted data distribution $\mu_1$. Our generic functional objective is the sum of a concave functional $F$ measuring, for a given coupling $\pi$, the best regression cost achievable by a selected class of approximation models, and a convex term $G$ constraining the coupling, typically through its target marginal. We minimize this objective by iteratively constructing a Bregman divergence of $-F$ anchored at the current approximated coupling (Majorization), which enable decreasing the functional cost by solving a tractable convex problem (Minimization). The same formulation relates learning update proposed in \textit{drifting models} or \textit{WGANs} and motivates coupling updates for \textit{flow matching} and \textit{rectified flow}. We show that for a hard marginal constraint, the coupling update is an optimal transport projection of the model output onto the data. For this idealized scheme, we prove monotone descent, characterize fixed points, and show that the smallest frozen-model gap over $K$ iterations decays as $O(1/K)$ up to controlled accumulated errors of jointly inexact MM steps (mini-batch or approximate transport, nonconvex regression). At finite batch size, we implement this projection with a debiased estimator: its expected update vanishes at the target for every batch size, it reduces to the projection as the batch grows, and, with one partner per output, its expected step is the gradient of a fixed transport discrepancy. On ImageNet $256\times256$, post-training a pretrained \textit{primed} denoiser with our method lowers its FID to $\textbf{1.03}$, to our knowledge the lowest reported for one-step generators not trained on a Fréchet-distance objective. We extend our method to offline reinforcement learning with one-step policies reaching an average success rate of  $\textbf{90.2\%}$ over 20 tasks of OGBench, without any iterative sampler at training or test time. Code repository: \href{https://github.com/mathieuchal/majorization-minimization-couplings}{\texttt{majorization-minimization-couplings}}.
}

\usepackage{needspace}
\begin{document}

\maketitle
\suppressfloats[t]
\begingroup
\renewcommand{\thefootnote}{}
\footnotetext{Preprint. Correspondence: \email{mathieu.chalvidal@gmail.com}.}
\endgroup

\input{sections/intro}
\input{sections/setting}
\input{sections/scheme}
\input{sections/algorithm}
\input{sections/related_methods}
\input{sections/experiments}

\input{sections/conclusion}

\bibliographystyle{plainnat}
\bibliography{\draftdir references}

\beginappendix
\crefalias{section}{appendix}\crefalias{subsection}{appendix}
\input{sections/appendix}

\end{document}

%% file: math_commands.tex
\DeclareMathOperator*{\argmin}{arg\,min}
\DeclareMathOperator*{\argmax}{arg\,max}
\DeclareMathOperator{\OT}{OT}
\DeclareMathOperator{\KL}{KL}

\DeclareMathOperator{\dist}{dist}
\DeclareMathOperator{\Var}{Var}
\DeclareMathOperator{\Lip}{Lip}

\DeclareMathOperator{\proj}{proj}

\DeclareMathOperator{\sg}{sg}

\newcommand{\cX}{\mathcal{X}}
\newcommand{\cZ}{\mathcal{Z}}
\newcommand{\cP}{\mathcal{P}}

\newcommand{\cE}{\mathcal{E}}
\newcommand{\Ppz}{\mathcal{P}_{\mu_0}}
\newcommand{\Cpl}{\Pi(\mu_0,\mu_1)}
\newcommand{\Id}{\mathrm{Id}}
\newcommand{\E}{\mathbb{E}}
\newcommand{\R}{\mathbb{R}}
\newcommand{\Wtwo}{W_2}
\newcommand{\inner}[2]{\langle #1,\, #2\rangle}
\newcommand{\norm}[1]{\left\lVert #1\right\rVert}
\newcommand{\abs}[1]{\left\lvert #1\right\rvert}
\newcommand{\BF}{B_{F}}
\newcommand{\Leb}{\mathrm{Leb}}
\newcommand{\dd}{\,\mathrm{d}}

\newcommand{\piTk}{\pi_{T_{\theta^k}}}

\definecolor{mmorange}{HTML}{D9822B}
\definecolor{mmblue}{HTML}{2B5C8F}
\definecolor{mmred}{HTML}{C8323C}
\definecolor{mmgreen}{HTML}{2E8B57}

%% file: sections/intro.tex
\begin{figure}[h!]
	\centering
	\begin{minipage}[t]{0.593\textwidth}
		\centering
		\includegraphics[width=\linewidth]{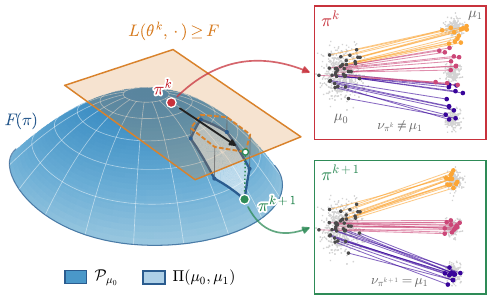}
	\end{minipage}\hfill
	\begin{minipage}[t]{0.365\textwidth}
		\centering
		\includegraphics[width=\linewidth]{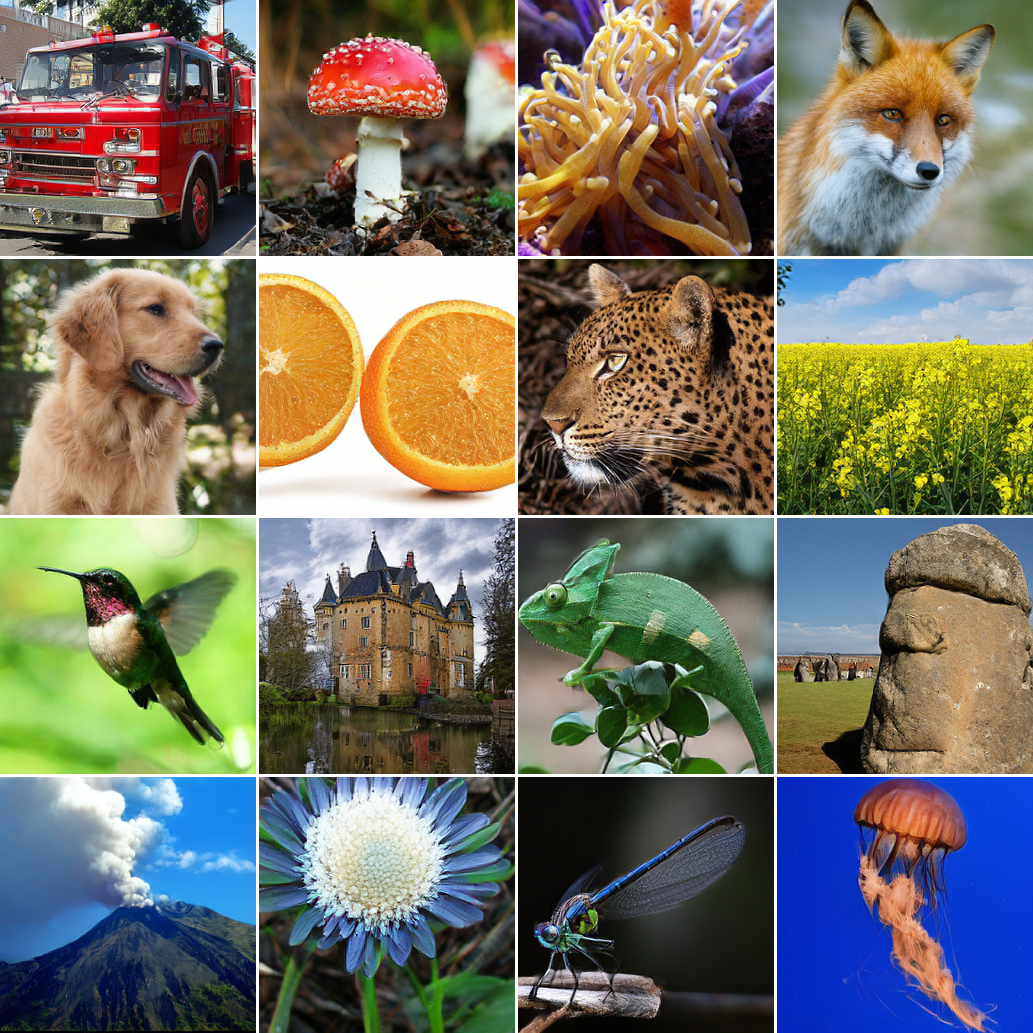}
	\end{minipage}
	\caption{\emph{Left:} Schema of a Majorize-Minimize step in the coupling space $\textcolor{Blue}{\Ppz}$. The model $T_{\theta^k}$ implies a functional cost $\textcolor{Orange}{L(\theta^k,\cdot)}$ over $\Ppz$ which is a tangent majorant of the concave learnability functional $\textcolor{RoyalBlue}{F}$, tight at $\pi^k$. Minimizing the surrogate $Q_k=L(\theta^k,\cdot)+G$ (infinite outside $\Cpl$, dashed orange line) transport the output of $T_{\theta^k}$ (which leave mass between modes, red box) onto $p_1$, thus generating an admissible coupling $\smash{\pi^{k+1}\in\Cpl}$ (green box, colored segments join $z$ to its target $x$ under $\smash{\pi^{k+1}}$) that can be regressed to obtain $T_{\theta^{k+1}}$ \emph{Right:} Selected samples of a one-step class-conditional generator ($1$ NFE) trained on ImageNet $256\times256$ (L-scale). The generator has been post-trained with the debiased estimator of the hard Minimize step ($G=\iota_{\Cpl}$, \cref{sec:exp-imagenet}.)}
	\label{fig:overview}\label{fig:samples}
\end{figure}
\section{Introduction}\label{sec:intro}

A generative model learns a map $T$ that turns noise samples $z\sim\mu_0$ into outputs $T(z)$ distributed according to the data distribution $\mu_1$. Such a map pairs each noise sample with its output: the joint law of $(z,T(z))$ is a deterministic coupling of $\mu_0$ and $\mu_1$. Training the model raises naturally the following question: which data sample $x$ should serve as the training target for a given noise sample $z$?

Flow matching \citep{lipmanflow,liu2023flow,albergo2023building} illustrates why the training pairing can differ from the coupling produced by the generator. Consider the case in which $z\sim\mu_0$ and $x\sim\mu_1$ are drawn independently. One forms the straight interpolant $I_t=(1-t)z+tx$ and learns a velocity field that predicts $x-z$ from $(t,I_t)$ in the least-squares sense. Integrating the resulting ODE from $z$ gives an endpoint $T(z)$, which generally differs from the particular $x$ paired with $z$ during training. Nevertheless, if the velocity is learned exactly, $T(z)$ has law $\mu_1$. Flow matching can thus start from the independent coupling and produce a deterministic coupling through the flow. Several methods exploit the freedom to choose the training pairs. Minibatch optimal-transport flow matching pairs noise and data by solving an assignment problem \citep{pooladian2023multisample,tong2024improvinggeneralizingflowbasedgenerative}. Stochastic interpolants can use data-dependent couplings to incorporate known relationships between source and target samples \citep{albergo2024stochastic}. Reflow uses the endpoint pairs $(z,T(z))$ produced by one flow to train the next \citep{liu2023flow}. Other methods build the targets from the generator's own outputs. Drifting models displace those outputs toward the data along a field estimated from real and generated samples \citep{deng2026drifting,cao2026gradientflow}, and GANs can be read the same way: a generator step along the gradient of a learned critic moves each output toward a new target \citep{goodfellow2014gan,arjovsky2017wgan}. In reflow, the targets inherit the marginal error of the previous model; in drifting models and GANs, they approach the data only through a penalty. This motivates our question: {\color{labnavy}\bfseries can the training pairs adapt to the current generator while their targets remain true data samples?}

Write $\pi$ for the joint law of a training pair $(z,x)$, and let $\Cpl$ denote the set of all such laws with $z\sim\mu_0$ and $x\sim\mu_1$. Every pairing in this set uses the data with the correct frequencies, but some pairings are easier for a generator to learn. For example, if $z$ and $x$ are independent, the best direct predictor of $x$ from $z$ under squared loss is the constant $\E_{\mu_1}[x]$. Given a family of generators $\{T_\theta\}_{\theta\in\Theta}$, we call the best loss that the class achieves on a pairing $\pi$ its \emph{learnability} $F(\pi)$, and we seek the pairing that the model class can fit most accurately:
\[
\min_{\pi\in\Cpl}\ \underbrace{\min_{\theta\in\Theta}\E_{(z,x)\sim\pi}\big[\norm{T_\theta(z)-x}^2\big]}_{F(\pi)},
\]

This problem suggests alternating two steps (\cref{fig:overview}). With the pairing fixed, fit the generator on its assigned pairs. With the generator fixed, optimally transport its outputs to the data and use that transport plan to update the pairing. For a fixed generator, the cost of the best pairing is exactly $\Wtwo^2((T_\theta)_\#\mu_0,\mu_1)$, the squared Wasserstein distance between the output and data distributions. This identity appears in the primal formulation of Wasserstein autoencoders \citep{tolstikhin2018wasserstein}, and generator training by regression onto transport maps has been studied by \citet{chen2019gradual} and \citet{laschos2019training}. The same identity gives a guarantee along the iteration. Let $\pi'$ be the new pairing, obtained by exact rematching, and $\theta'$ a refit that does not increase the loss on it. Then
\[
\Wtwo^2\big((T_{\theta'})_\#\mu_0,\mu_1\big)\le\E_{\pi'}\norm{T_{\theta'}(z)-x}^2\le\E_{\pi'}\norm{T_\theta(z)-x}^2=\Wtwo^2\big((T_\theta)_\#\mu_0,\mu_1\big).
\]
The first inequality holds because the refitted outputs and their targets form a transport plan, the second is the refit, and the equality is the rematching. Any refit that lowers its loss on the new pairs therefore brings the generator closer to the data.

More generally, we minimize $F(\pi)+G(\pi)$ over all joint laws with first marginal $\mu_0$, where the \emph{admissibility term} $G$ says which pairings are acceptable. To keep every training target a true data sample, we take for $G$ the exact constraint that the targets have law $\mu_1$ ($G=0$ on $\Cpl$ and $+\infty$ elsewhere), possibly with a transport cost on the pairs. The fitted model's loss gives an upper bound on $F$ that is exact at the current pairing, and minimizing this bound together with $G$ gives a Majorization--Minimization algorithm whose update, for the exact constraint, is the transport step above. The same objective describes the methods discussed earlier. A penalty on the discrepancy between the targets and the data replaces the targets by displaced outputs, as in drifting models and Wasserstein GANs, and $G\equiv0$ keeps the model's own outputs as targets, as in reflow (\cref{tab:costs}).

In practice, the transport step is computed on minibatches, so the data sample paired with a given noise sample changes from batch to batch. Regression averages these targets, and a one-step generator that learns their mean loses variance. Our algorithm, \emph{Majorization--Minimization Couplings} (MMC), corrects this by also matching the outputs to an equally large batch of the generator's own samples and subtracting the resulting pull. When the generator already produces the data distribution, the two pulls cancel on average for every batch size. We evaluate MMC on image generation, time-series generation and offline reinforcement learning. On ImageNet $256\times256$, post-training the same pretrained Priming-L checkpoint gives a one-step FID of $1.19$ with Sinkhorn, $1.047$ with MMC using white noise, and $1.028$ with MMC using a Gaussian source matched to class moments.

\begin{summarybox}[Contributions]
\begin{itemize}
\item We formulate generator fitting as optimization over training couplings, connecting exact transport updates, soft marginal penalties and the choice of pairs for flow matching (\cref{sec:setting,sec:scheme,sec:related}).
\item For the hard population iteration, we prove that the Wasserstein distance to the data decreases under exact rematching and any refit that does not increase the loss. We also characterize the fixed points for the selected fitted model and show that the smallest gain from rematching over $K$ iterations decays as $O(1/K)$, for exact steps or summable errors. A transport cost makes the Brenier coupling the unique global minimizer when the model can realize it (\cref{sec:scheme}).
\item We characterize the variance lost by regression on fresh minibatch assignments, derive a debiased update for one-step generators whose expected training gradient vanishes at the target for every batch size, and evaluate MMC on ImageNet, time series and offline reinforcement learning (\cref{sec:algorithm,sec:experiments}).
\end{itemize}
\end{summarybox}

%% file: sections/setting.tex
\section{Couplings with a fixed source marginal}\label{sec:setting}

A generative map $T$ with $T_\#\mu_0=\mu_1$ defines the coupling $(\Id,T)_\#\mu_0\in\Cpl$, and this coupling determines $T$. We therefore work with couplings, in the space $\Ppz$ of probability measures on $\cZ\times\cX$ with first marginal $\mu_0$. A generative model must produce $\mu_1$ and be representable by the model class. In $\Ppz$, the first requirement is a convex constraint, and the second is measured by a regression loss that is linear in the coupling. This section equips this space with two structures. Under the flat (mixture) structure, the constraint is convex and the loss is linear. Under a fiberwise Wasserstein distance $D$, regression losses are squared distances (\cref{lem:dirac}). It then defines the learnability $F$ of a coupling, the best regression loss that the model class achieves on it (\cref{prop:F}). For squared loss, $F$ is the conditional variance of the coupling plus a fitting error, \eqref{eq:floor}: a coupling that attaches each noise sample to many targets cannot be learned exactly, whatever the model class. This is why the choice of training pairs matters.

\paragraph{The space of couplings.}
All the updates considered in this paper preserve the source marginal, so they act on the space, introduced above,
\begin{equation}
	\Ppz:=\big\{\pi\in\cP_2(\cZ\times\cX):\ (\proj_\cZ)_\#\pi=\mu_0\big\}
\end{equation}
where $\cP_2$ denotes probability measures with finite second moment.
Every $\pi\in\Ppz$ disintegrates as $\pi=\mu_0\otimes\kappa_z$, with $\kappa_z$ the conditional law of $x$ given $z$ under $\pi$. The admissible set $\Cpl\subset\Ppz$ consists of the couplings whose target marginal $\nu_\pi:=(\proj_\cX)_\#\pi=\int\kappa_z\dd \mu_0(z)$ equals $\mu_1$: inside $\Ppz$, this is the only active constraint. A map $T:\cZ\to\cX$ with $\int\norm{T}^2\dd \mu_0<\infty$ induces the \emph{deterministic coupling} $\pi_T:=(\Id,T)_\#\mu_0=\mu_0\otimes\delta_{T(z)}$, whose target marginal $T_\#\mu_0$ need not be $\mu_1$. Two couplings thus play different roles below: the \emph{training coupling} $\pi$, whose pairs $(z,x)$ are the regression targets, and the \emph{generator coupling} $\pi_{T_\theta}$ of the fitted model, whose target marginal is the model output. The regression loss controls how far the generator coupling is from the training coupling: it equals the squared $D$-distance between the couplings (\cref{lem:dirac}), which bounds the squared Wasserstein distance between their target marginals,
\[
\Wtwo^2\big((T_\theta)_\#\mu_0,\nu_\pi\big)\le\int\norm{T_\theta(z)-x}^2\dd\pi(z,x).
\]
When $\pi$ is admissible, $\nu_\pi=\mu_1$, and the loss bounds the distance between the model output and the data; an exact fit makes the generator coupling admissible too. $\Ppz$ carries two structures. Under the \emph{flat} (mixture) structure, $\Ppz$ and $\Cpl$ are convex and $\pi\mapsto\inner{c}{\pi}=\int c\dd\pi$ is linear: mixing two training couplings preserves their marginals and mixes their regression losses linearly. We also equip it with the \emph{fiberwise Wasserstein distance}
\begin{equation}\label{eq:D}
D^2(\pi,\pi'):=\int_\cZ\Wtwo^2(\kappa_z,\kappa'_z)\dd \mu_0(z),
\end{equation}
the cost of transporting $\pi$ onto $\pi'$ while moving mass only within the fibers $\{z\}\times\cX$, i.e.\ without changing which noise $z$ a point is attached to. It is the conditional Wasserstein distance of \citet{chemseddine2025conditional}, with the noise as the conditioning variable. We use $D$ because regression losses are squared $D$-distances to deterministic couplings:

\begin{lemma}[Regression losses are squared distances]\label{lem:dirac}
For every $\pi\in\Ppz$ and every map $T$ with $\int\norm{T}^2\dd \mu_0<\infty$,
\begin{equation}\label{eq:dirac}
D^2(\pi,\pi_T)=\int\norm{x-T(z)}^2\dd\pi(z,x).
\end{equation}
\end{lemma}
\begin{proof}
The only coupling between $\kappa_z$ and $\delta_{T(z)}$ is the product, so
\[\Wtwo^2(\kappa_z,\delta_{T(z)})=\int\norm{x-T(z)}^2\dd\kappa_z(x);\]
integrate against $\mu_0$.
\end{proof}

\begin{defbox}
\begin{assumption}\label{ass:A}
$\Theta$ is a compact metric space and $C:\cZ\times\cX\times\Theta\to(-\infty,+\infty]$ is jointly lower semicontinuous (l.s.c.) and bounded below, where $\cZ$ and $\cX$ are Euclidean spaces and $\mu_0,\mu_1\in\cP_2$.
\end{assumption}
\end{defbox}

\noindent For $\theta\in\Theta$ we write $c_\theta:=C(\cdot,\cdot,\theta)$ and $\inner{c_\theta}{\pi}:=\int c_\theta\dd\pi\in(-\infty,+\infty]$, which is well defined since $c_\theta$ is l.s.c.\ (hence Borel) and bounded below. We define the learnability functional and its solution set,
\begin{equation}\label{eq:F}
F(\pi):=\min_{\theta\in\Theta}\inner{c_\theta}{\pi},
\qquad
M(\pi):=\argmin_{\theta\in\Theta}\inner{c_\theta}{\pi}.
\end{equation}

\begin{resultbox}
\begin{proposition}[Structure of $F$]\label{prop:F}
Under \cref{ass:A}:
\begin{enumerate}[(i)]
\item The minimum in \eqref{eq:F} is attained, so $M(\pi)\neq\emptyset$. $F$ is concave for the flat structure and lower semicontinuous for weak convergence of measures; in particular it attains its minimum on $\Cpl$. (Topological statements refer to weak convergence throughout, not to the distance $D$.)
\item (Supporting majorants) For all $\theta\in\Theta$ and $\pi,\pi'\in\Ppz$, $F(\pi')\le\inner{c_\theta}{\pi'}$, with equality at $\pi'=\pi$ if and only if $\theta\in M(\pi)$.
\item Consequently, if $F(\pi)<\infty$ and $\theta\in M(\pi)$, $c_\theta$ is a supergradient of $F$ at $\pi$: $F(\pi')\le F(\pi)+\inner{c_\theta}{\pi'-\pi}$ for all $\pi'\in\Ppz$.
\end{enumerate}
\end{proposition}
\end{resultbox}
\noindent Proof in \cref{app:proofs}. Part (ii) is what makes the scheme of \cref{sec:scheme} a majorization: the regression loss of every model bounds $F$ from above, and a model fitted on the current coupling attains equality there.

\begin{figure}[H]
\centering
\includegraphics[width=0.9\textwidth]{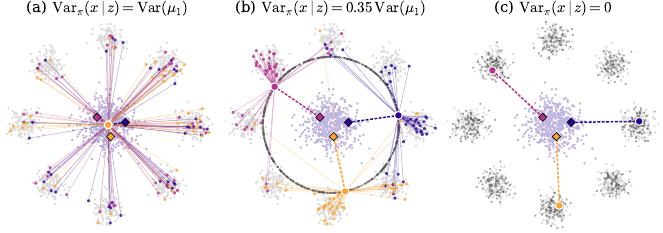}
\caption{The decomposition \eqref{eq:floor} with $\mu_0=\mathcal N(0,0.8^2I)$ (light purple) and $\mu_1$ eight Gaussians on a ring (light gray). For three noise points $z$ (diamonds), dots sample $\kappa_z$; the exact regression sends $z$ to $m_\pi(z)$ (large dots), and the residuals (thin lines) form the floor $\Var_\pi(x\mid z)$, which here is the same for every $z$ (titles). Dark gray: $m_\pi(z)$, $z\sim \mu_0$. \emph{(a)} Independent coupling: the outputs collapse to the mean of $\mu_1$. \emph{(b)} $z$ goes to the mode it points to or, less often, to a neighbor: the targets fall between modes. \emph{(c)} Deterministic coupling $\pi_T$, $T_\#\mu_0=\mu_1$.}
\label{fig:floor-eq}
\end{figure}

\paragraph{Example: $\ell_2$ regression.} Let $c_\theta(z,x)=\norm{T_\theta(z)-x}^2$. It satisfies \cref{ass:A} when $(z,\theta)\mapsto T_\theta(z)$ is continuous (e.g.\ a neural network with bounded weights), and $F<\infty$ when $T_\theta\in L^2(\mu_0)$ for every $\theta$ (e.g.\ $\norm{T_\theta(z)}\le a+b\norm{z}$ uniformly in $\theta$). \Cref{lem:dirac} then gives
\begin{equation}\label{eq:F-l2}
F(\pi)=\min_{\theta\in\Theta}D^2(\pi,\pi_{T_\theta}),
\end{equation}
the squared $D$-distance from $\pi$ to the set of couplings the class can represent. Writing $m_\pi(z):=\E_\pi[x\mid z]$, the bias--variance decomposition gives
\begin{equation}\label{eq:floor}
F(\pi)=\E_{\mu_0}\!\big[\Var_\pi(x\mid z)\big]+\min_{\theta}\norm{T_\theta-m_\pi}^2_{L^2(\mu_0)},
\end{equation}
so the learnability of a coupling is floored by its conditional variance, and $F(\pi)=0$ if and only if $\pi=\pi_{T_\theta}$ for some $\theta$. This floor is the main point of the section (\cref{fig:floor-eq}). A coupling is easy to learn when each noise $z$ is attached to a nearly unique target, and hard when it is spread over many: for the independent coupling, $\Var_\pi(x\mid z)=\Var(\mu_1)$, and OT couplings lower it. The same floor reappears for mini-batch plans in \cref{sec:algorithm}, and \cref{sec:related} gives the analogous floor for flow matching.

\paragraph{Two implementations of the model.} The model $T_\theta:\cZ\to\cX$ is implemented in one of two ways. A \emph{one-step map} is a network that returns $T_\theta(z)$ in a single evaluation, and it is fitted to a coupling by the regression above. A \emph{flow map} is the time-one flow of a learned drift $v_\theta$: $T_\theta(z)=x_1$, where $\dot x_t=v_\theta(t,x_t)$ and $x_0=z$. A flow map is fitted by flow matching on the pairs of the coupling, which regresses the velocity rather than the endpoint map (\cref{sec:related}). It is not simulation-free: the scheme of \cref{sec:scheme} needs its outputs at every iteration, and computing them requires integrating the ODE. One-step maps are the main practical instance of our scheme. Flow maps place flow matching and rectified flow in the same framework, and we use them as a check on time-series generation (\cref{sec:exp-ts}).

%% file: sections/scheme.tex
\section{Coupling refinement as Majorization--Minimization}\label{sec:scheme}

With squared loss, a fitted generator determines how much it costs to use any proposed law for its next training targets. If the targets must follow the data law, the cheapest choice of pairs is obtained by optimally transporting the current outputs to the data (\cref{sec:minimize-l2}). Once these pairs have been chosen, any refit that lowers their regression loss also lowers the squared Wasserstein distance to the data by at least as much (\cref{prop:marginal-descent}). We then study how much can still be gained by rematching with the generator held fixed (\cref{sec:convergence}), and terms that act on the coupling itself (\cref{sec:beyond}). Formally, we minimize over $\Ppz$ the functional
\begin{equation}\label{eq:energy}
\cE(\pi):=F(\pi)+G(\pi),
\end{equation}
where the \emph{admissibility term} $G$ depends on $\pi$ only through its target marginal,
\[
G(\pi)=g(\nu_\pi),
\]
with $g:\cP_2(\cX)\to(-\infty,+\infty]$ convex, l.s.c.\ and minimized at $\mu_1$. Since $\pi\mapsto\nu_\pi$ is linear under mixtures, $G$ is convex for the flat structure. Terms that act on the coupling itself are discussed in \cref{sec:beyond}.

The admissibility term decides which laws are acceptable for the training targets. Its role is clearest for the $\ell_2$ cost (\cref{sec:minimize-l2}). At iteration $k$, the current generator has output law $\nu_k=(T_{\theta^k})_\#\mu_0$, and the Minimize step chooses the targets on which to train it next. By \cref{lem:lift}, the least cost of pairing the current outputs with targets of law $q$ is $\Wtwo^2(\nu_k,q)$. The target law of the new coupling therefore solves
\begin{equation}\label{eq:target-law}
\nu_{\pi^{k+1}}\in\argmin_{q\in\cP_2(\cX)}\big\{\Wtwo^2(\nu_k,q)+g(q)\big\},
\end{equation}
and an optimal transport plan then pairs the current outputs with these targets (\cref{prop:soft}(i)). We consider two choices of $g$.
\begin{itemize}
\item \emph{Hard constraint:} $g=\iota_{\{\mu_1\}}$, where $\iota_A$ denotes the convex indicator of a set $A$ ($0$ on $A$, $+\infty$ outside). Then $G=\iota_{\Cpl}$, and minimizing $\cE$ means finding the most learnable admissible coupling: $\cE=F$ on $\Cpl$ and $\cE=+\infty$ elsewhere. The hard constraint is our proposal. The new targets have law $\mu_1$ at every iteration, so every training pairing uses the data distribution exactly, and the Minimize step moves each output all the way to the data (\cref{prop:hard}).
\item \emph{Soft penalty:} $g=2\tau\Psi$, with $\tau>0$ and $\Psi$ a convex discrepancy that vanishes only at $\mu_1$ (an MMD, a KL divergence or a Sinkhorn divergence). Then \eqref{eq:target-law} chooses the target law by balancing the cost of moving the current outputs against the discrepancy $\Psi(q)$ from the data. This choice of target law is a JKO step of size $\tau$ on $\Psi$ from $\nu_k$ (\cref{prop:soft}), and the hard constraint is its limit $\tau\to\infty$. For example, with $\Psi=\frac12\Wtwo^2(\cdot,\mu_1)$, the new targets lie a fraction $\tau/(1+\tau)$ of the way along the optimal transport from $\nu_k$ to $\mu_1$, and the generator is fitted to these intermediate targets.
\end{itemize}
With $g\equiv0$, \eqref{eq:target-law} returns $q=\nu_k$: the training pairs are the generator's own pairs $(z,T_{\theta^k}(z))$, as in rectified flows. For each choice of $g$, exact minimization of the surrogate gives the descent property of \cref{lem:descent}; the explicit steps of drifting models and GANs require their own analysis. They differ in the law of the training targets, not in the law of the trained generator, which reproduces the data only as well as it fits its targets (\cref{prop:marginal-descent}). The hard step uses the data law at every iteration. A soft step uses intermediate laws; at a fixed point of the soft scheme with a quadratic Wasserstein penalty, the target law itself misses $\mu_1$ by the inverse stiffness of the penalty times the residual regression force (\cref{prop:soft2hard}, formal). Drifting models and GANs do not compute the exact minimizer of \eqref{eq:target-law}, but take an explicit step along the field of the discrepancy (\cref{prop:soft}(ii), \cref{tab:costs}). In practice, every method also estimates its step from samples (a critic, a kernel field on a batch, a mini-batch assignment). The rest of this section develops the hard constraint; soft penalties, which give the updates of drifting models and GANs, are discussed in \cref{sec:related}. Throughout, we assume $F<\infty$ on $\Ppz$, which holds for the $\ell_2$ cost under the integrability condition of \cref{sec:setting}.

\begin{table}[t!]
\caption{Coupling-refinement methods as instances of the Majorize-Minimize scheme proposed in \cref{def:mm}. \emph{Majorize:} fitting $\theta^k$ builds the convex surrogate $Q_k=\inner{c_{\theta^k}}{\cdot}+G$.
 \emph{Minimize:} $\pi^{k+1}$ is the $D$-proximal point of $G$ at the model's coupling $\piTk=(\Id,T_{\theta^k})_\#\mu_0$. Methods essentially differ in the definition of $G$: $\psi_k=\frac{\delta\Psi}{\delta\nu}(\nu_k)$; $\nabla\varphi_k$: Brenier map from $\nu_k=(T_{\theta^k})_\#\mu_0$ to $\mu_1$. For rectified flows and MMC, the update is the minimizer of $Q_k$. For GANs and drifting models, it is the explicit (forward) step that these methods implement; the exact minimizer of $Q_k$ is the implicit JKO step of \cref{prop:soft}. The table lists the population steps; each method implements its step with a finite-sample estimator (a learned critic, a kernel field on a batch, or, for MMC, the mini-batch assignment and debiased step of \cref{sec:algorithm}).}
\label{tab:costs}
\vspace{4pt}
\centering
\footnotesize
\setlength{\tabcolsep}{3pt}
\renewcommand{\arraystretch}{1.25}
\resizebox{\textwidth}{!}{%
\begin{tabular}{@{}lllll@{}}
\toprule
& \multicolumn{1}{c}{Majorant} & \multicolumn{3}{c}{Minimize step} \\
\cmidrule(lr){2-2}\cmidrule(lr){3-5}
Method & $Q_k=\inner{c_{\theta^k}}{\cdot}+G$ & Coupling update $\pi^{k+1}$ & Oracle & Law of the new targets \\
\midrule
Rectified flows & $G=0$ & $\pi^{k+1}= (\Id,T_{\theta^k})_\#\mu_0$ & None & Current output $\nu_k$ \\[1pt]
GANs (WGAN) & $G=2\tau W_1(\nu_\pi,\mu_1)$ & $\pi^{k+1}=(\Id,T_{\theta^k}+\tau\nabla f_\phi\circ T_{\theta^k})_\#\mu_0$ & Learned critic $f_\phi$ & Moved towards $\mu_1$ \\[1pt]
Drifting models & $G=2\tau\Psi(\nu_\pi)$ & $\pi^{k+1}=(\Id,T_{\theta^k}-\tau\nabla\psi_k\circ T_{\theta^k})_\#\mu_0$ & MMD / Sinkhorn field & Moved towards $\mu_1$ \\[1pt]
\textbf{MMC (ours)} & $G=\iota_{\Cpl}$ & $\pi^{k+1}=(\Id,\nabla\varphi_k\circ T_{\theta^k})_\#\mu_0$ & Brenier map & Data $\mu_1$ \\
\bottomrule
\end{tabular}}
\vspace{8pt}
\end{table}

\subsection{The Majorize--Minimize scheme}\label{sec:mm-scheme}

By \cref{prop:F}-(ii), the regression loss $\inner{c_{\theta^k}}{\cdot}$ of a fitted model $\theta^k\in M(\pi^k)$ majorizes the concave $F$ and touches it at $\pi^k$. Replacing $F$ by this tangent majorant gives the following scheme.

\begin{boxeddefinition}{Majorize--Minimize scheme}{def:mm}
Starting from $\pi^0\in\Ppz$, iterate for $k=0,1,\dots$
\par\smallskip\noindent
{\color{mmorange}\textbf{Majorize}}\hfill{\footnotesize\color{gray}fit the model and build the surrogate}
\begin{align*}
\theta^k&\in\argmin_{\theta\in\Theta}\ \inner{c_\theta}{\pi^k},\\
Q_k&:=\inner{c_{\theta^k}}{\cdot}+G\ \ \ge\ \cE .
\end{align*}
\tcblower
\noindent{\color{mmblue}\textbf{Minimize}}\hfill{\footnotesize\color{gray}re-couple, model frozen}
\[
\pi^{k+1}\in\argmin_{\pi\in\Ppz}\ Q_k(\pi).
\]
\end{boxeddefinition}

\noindent Thus the surrogate $Q_k$ is convex, majorizes $\cE$, and is tight at the current coupling, $Q_k(\pi^k)=\cE(\pi^k)$ (\cref{fig:overview}, left). The Majorize step is the usual regression; the Minimize step is a convex problem in the coupling. The decrease of $\cE$ along the scheme is measured by a Bregman divergence generated by the model class. It is also the divergence for which the Minimize step is a proximal step on $\cE$.

\begin{definition}[Model-induced Bregman divergence]\label{def:bregman}
Given $\pi^k\in\Ppz$ and $\theta^k\in M(\pi^k)$, let
\begin{equation}\label{eq:BF}
\BF(\pi,\pi^k):=\inner{c_{\theta^k}}{\pi}-F(\pi)\ \ge 0 .
\end{equation}
\end{definition}

\begin{resultbox}
\begin{proposition}[Bregman structure and flatness]\label{prop:bregman}
$\BF(\pi,\pi^k)=F(\pi^k)-F(\pi)+\inner{c_{\theta^k}}{\pi-\pi^k}$ is the Bregman divergence of the convex functional $-F$ at $\pi^k$ along the supergradient $c_{\theta^k}$ of \cref{prop:F}(iii). It satisfies $\BF(\pi^k,\pi^k)=0$, and $\BF(\pi,\pi^k)=0$ if and only if $\theta^k\in M(\pi)$; it thus vanishes on the whole set of couplings for which the current model remains optimal.
\end{proposition}
\end{resultbox}
\begin{proof}
Use $F(\pi^k)=\inner{c_{\theta^k}}{\pi^k}$ and \cref{prop:F}(ii).
\end{proof}

\noindent Unlike a metric, $\BF$ is flat on that set; this is why the scheme does not select a particular map among those it can reach (\cref{rem:degenerate}). Since $\inner{c_{\theta^k}}{\pi}+G(\pi)=\cE(\pi)+\BF(\pi,\pi^k)$ for every $\pi$, minimizing the linearized objective is exactly a Bregman proximal-point step on $\cE$, in which the divergence $\BF$ is generated by the model class.
\begin{equation}\label{eq:MMstep}
\argmin_{\pi\in\Ppz}\big\{\inner{c_{\theta^k}}{\pi}+G(\pi)\big\}
=\argmin_{\pi\in\Ppz}\big\{\cE(\pi)+\BF(\pi,\pi^k)\big\}.
\end{equation}

\begin{lemma}[Descent]\label{lem:descent}
The iterates satisfy $\cE(\pi^{k+1})+\BF(\pi^{k+1},\pi^k)\le\cE(\pi^k)$. If $G=\iota_{\Cpl}$ and $\pi^k\in\Cpl$,
\begin{equation}\label{eq:split}
\cE(\pi^k)-\cE(\pi^{k+1})=\gamma_k+\BF(\pi^{k+1},\pi^k),
\end{equation}
with the \emph{stationarity gap} $\gamma_k:=\inner{c_{\theta^k}}{\pi^k}-\min_{\pi\in\Cpl}\inner{c_{\theta^k}}{\pi}\ge0$.
\end{lemma}
\begin{proof}
By \eqref{eq:MMstep}, $\pi^{k+1}$ does at least as well as $\pi^k$, for which $\BF(\pi^k,\pi^k)=0$. For \eqref{eq:split}, add and subtract $\inner{c_{\theta^k}}{\pi^{k+1}}=\min_{\Cpl}\inner{c_{\theta^k}}{\cdot}$ in $F(\pi^k)-F(\pi^{k+1})$, as $\theta^k\in M(\pi^k)$.
\end{proof}

\begin{figure}[t]
\centering
\includegraphics[width=0.9\textwidth]{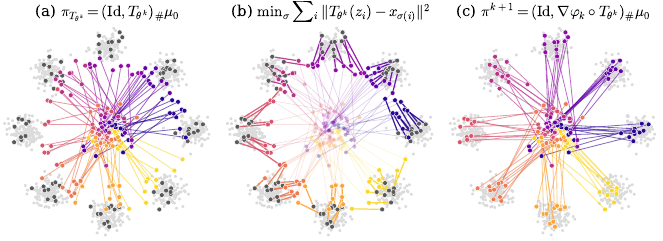}
\caption{One Minimize step on a mini-batch, for the distributions of \cref{fig:floor-eq} (light gray: target sample; dark gray: data batch; noise at the center). Atoms are colored by their final mode attribution. \emph{(a)} The coupling of the current model: its outputs fall between and short of the modes. \emph{(b)} The Minimize step assigns the outputs $T_{\theta^k}(z_i)$ to the data batch, the batch version of the optimal transport of \cref{lem:lift}. \emph{(c)} The new coupling pairs each $z_i$ with the data point assigned to $T_{\theta^k}(z_i)$: a batch from the admissible coupling of \cref{prop:hard}~(ii).}
\label{fig:mm-batch}
\end{figure}

\noindent The two terms of \eqref{eq:split} are the decreases from re-coupling with the model frozen ($\gamma_k$) and from refitting it on the new coupling ($\BF$); \cref{fig:mm-batch} shows one step on a batch.

\subsection{The Minimize step for the \texorpdfstring{$\ell_2$}{l2} cost}\label{sec:minimize-l2}

For $c_\theta(z,x)=\norm{T_\theta(z)-x}^2$, \cref{lem:dirac} turns the surrogate into a squared distance to the model's coupling:
\begin{equation}\label{eq:prox}
\pi^{k+1}\in\argmin_{\pi\in\Ppz}\Big\{D^2(\pi,\piTk)+G(\pi)\Big\}.
\end{equation}
The Minimize step is the $D$-proximal map of $G$ evaluated at $\piTk=(\Id,T_{\theta^k})_\#\mu_0$. The Minimize step depends on $\pi^k$ only through $\theta^k$. The state of the algorithm is carried by the network, and the coupling never needs to be stored. Let $\nu_k:=(T_{\theta^k})_\#\mu_0$ denote the model output. The hard Minimize step relies on the following lemma (proof in \cref{app:proofs}).

\begin{lemma}\label{lem:lift}
Let $T:\cZ\to\cX$ with $\nu_T:=T_\#\mu_0\in\cP_2(\cX)$, and let $q\in\cP_2(\cX)$. Then
\[
\min_{\pi\in\Pi(\mu_0,q)}D^2(\pi,\pi_T)=\Wtwo^2(\nu_T,q),
\]
and $\pi$ is a minimizer if and only if $(T,\Id)_\#\pi$ is an optimal plan between $\nu_T$ and $q$. In particular, $\mu_0\otimes\gamma^\ast_{T(z)}$ is a minimizer for every optimal plan $\gamma^\ast=\nu_T\otimes\gamma^\ast_u$.
\end{lemma}

\paragraph{A joint objective.} For the $\ell_2$ cost, write $L(\theta,\pi):=\inner{c_\theta}{\pi}=\int\norm{T_\theta(z)-x}^2\dd\pi(z,x)$. \Cref{lem:lift} with $q=\mu_1$ gives
\begin{equation}\label{eq:profiles}
\min_{\pi\in\Cpl}F(\pi)=\min_{\theta\in\Theta,\,\pi\in\Cpl}L(\theta,\pi)=\min_{\theta\in\Theta}\Wtwo^2\big((T_\theta)_\#\mu_0,\mu_1\big).
\end{equation}
Minimizing $L$ over the model gives the learnability $F$; minimizing it over the coupling gives Wasserstein fitting of the generator, the minimum Wasserstein (Kantorovich) estimator of \citet{bassetti2006minimum} and \citet{bernton2019parameter}. With $G=\iota_{\Cpl}$, the scheme of \cref{def:mm} is alternating minimization of $L$: the Majorize step in $\theta$, the Minimize step in $\pi$. The identity $\min_{\pi\in\Cpl}D^2(\pi,\pi_T)=\Wtwo^2(T_\#\mu_0,\mu_1)$ is, in coupling form, the primal formulation behind Wasserstein autoencoders \citep{bousquet2017optimal,tolstikhin2018wasserstein}. The coupling-space view adds the soft branches of \cref{tab:costs} to the same scheme, the analysis below, and the finite-batch estimator of \cref{sec:algorithm}.

\begin{resultbox}
\begin{proposition}[Minimize step $=$ OT from the model output to the data]\label{prop:hard}
Let $G=\iota_{\Cpl}$. The Minimize step is the metric projection of $\piTk$ onto $\Cpl$, and
\begin{enumerate}[(i)]
\item $\dist_D(\piTk,\Cpl)=\Wtwo(\nu_k,\mu_1)$;
\item if $\nu_k\ll\Leb$, the projection is unique and deterministic, $\pi^{k+1}=(\Id,\nabla\varphi_k\circ T_{\theta^k})_\#\mu_0$, where $\nabla\varphi_k$ is the Brenier map from $\nu_k$ to $\mu_1$ \citep{brenier1991polar};
\item for the projection $\pi^{k+1}=\mu_0\otimes\gamma^\ast_{T_{\theta^k}(z)}$, $\Var_{\pi^{k+1}}(x\mid z)=\Var_{\gamma^\ast}(x\mid u)\big|_{u=T_{\theta^k}(z)}$, which vanishes when $\nu_k\ll\Leb$.
\end{enumerate}
\end{proposition}
\end{resultbox}
\begin{proof}
(i) and (ii) follow from \cref{lem:lift} with $q=\mu_1$: when $\nu_k\ll\Leb$, the optimal plan $(\Id,\nabla\varphi_k)_\#\nu_k$ is unique, and any minimizer satisfies $x=\nabla\varphi_k(T_{\theta^k}(z))$ $\pi$-a.s. (iii) The conditional variance identity is immediate, and the last claim follows from (ii).
\end{proof}

\noindent If the model collapses part of the noise onto a single output, this lift can create a conditional variance on that part (\cref{app:collapse}). The Minimize step thus moves each output $T_{\theta^k}(z)$ along the optimal transport plan from the current output distribution to the data. With the hard constraint, the $\ell_2$ cost and $\nu_k\ll\Leb$, the whole scheme of \cref{def:mm} therefore reduces to a sequence of regressions,
\begin{equation}\label{eq:regress-ot}
\theta^{k+1}\in\argmin_{\theta\in\Theta}\ \E_{z\sim \mu_0}\big\lVert T_\theta(z)-\nabla\varphi_k\big(T_{\theta^k}(z)\big)\big\rVert^2,
\end{equation}
Each regression fits the model to the optimal transport of its own outputs, as in the generator training of \citet{chen2019gradual} and \citet{laschos2019training}, who compute this map with a potential network. On a batch, or for the atomic marginals of a pool (\cref{app:persistent-alg}), $\nabla\varphi_k$ is replaced by an assignment problem; \cref{sec:algorithm} describes this, and the variance floor that it creates.

\paragraph{Output distance along the iterates.} With the hard constraint, \eqref{eq:profiles} gives an exact account of the distance between the model output and the data. Write $\nu_k=(T_{\theta^k})_\#\mu_0$. If $\pi^{k+1}\in\Cpl$ is an exact rematch and the refit does not increase the loss on it,
\[
\Wtwo^2(\nu_{k+1},\mu_1)\le L(\theta^{k+1},\pi^{k+1})\le L(\theta^k,\pi^{k+1})=\Wtwo^2(\nu_k,\mu_1).
\]
The first inequality holds because the new outputs paired with the assigned targets form a transport plan between $\nu_{k+1}$ and $\mu_1$, the second is the refit, and the equality is \cref{lem:lift}. The argument needs neither an exact regression nor a density for the outputs. The following proposition gives the exact accounting, with the rematching gap and inexact steps.

\begin{resultbox}
\begin{proposition}[Gap and output distance]\label{prop:marginal-descent}
Let $c_\theta(z,x)=\norm{T_\theta(z)-x}^2$, $\pi^k\in\Cpl$, $V_k:=L(\theta^k,\pi^k)$ and $d_k:=\Wtwo(\nu_k,\mu_1)$.
\begin{enumerate}[(i)]
\item The stationarity gap of \cref{lem:descent} is the excess cost of the current pairing over the best pairing for the same model: $\gamma_k=V_k-d_k^2$. In particular, $d_k^2\le V_k$.
\item Let $\pi^{k+1}\in\Cpl$ satisfy $L(\theta^k,\pi^{k+1})\le d_k^2+\delta_k$, and let $r_k:=L(\theta^k,\pi^{k+1})-L(\theta^{k+1},\pi^{k+1})$ be the decrease obtained by refitting. Then
\[
d_{k+1}^2+\gamma_{k+1}+r_k\le d_k^2+\delta_k,
\]
with equality if $\delta_k=0$. Hence, with exact Minimize steps, every refit that does not increase its loss on $\pi^{k+1}$ ($r_k\ge0$) gives $d_{k+1}\le d_k$.
\item At a fixed point $\pi^\ast$ for the selected fit $\theta^\ast$ (\cref{sec:convergence}), $\Wtwo^2\big((T_{\theta^\ast})_\#\mu_0,\mu_1\big)=F(\pi^\ast)$.
\end{enumerate}
\end{proposition}
\end{resultbox}
\begin{proof}
(i) By \cref{lem:lift}, $\min_{\pi\in\Cpl}\inner{c_{\theta^k}}{\pi}=d_k^2$. (ii) By (i) at $k+1$, $L(\theta^{k+1},\pi^{k+1})=d_{k+1}^2+\gamma_{k+1}$; add $r_k$ and use the assumption on $\pi^{k+1}$, an equality when $\delta_k=0$ by \cref{lem:lift}. (iii) $\gamma^\ast=0$ in (i), and $V^\ast=F(\pi^\ast)$ since $\theta^\ast\in M(\pi^\ast)$.
\end{proof}

\noindent Part (ii) requires neither a density for the model output nor an exact regression: any partial fit that lowers its loss on the new coupling brings the output closer to the data. Part (iii) answers the question of what an admissible coupling buys when the model cannot fit it: at a fixed point, the squared distance between the output and the data is exactly the learnability of the fixed point.

\subsection{Fixed points and rate}\label{sec:convergence}

This subsection analyzes the scheme of \cref{def:mm} itself, at the population level. Our analysis focuses on the hard branch $G=\iota_{\Cpl}$, starting from $\pi^0\in\Cpl$, so that all iterates are admissible and $\cE=F$ along the iterates. The analysis covers population Minimize steps, the atomic pools of \cref{app:persistent-alg}, and their inexact versions \eqref{eq:inexMin}--\eqref{eq:inexMaj}. It does not cover the debiased step of \cref{sec:debiased}, which does not regress onto an admissible coupling; that step is characterized separately (\cref{prop:SB,prop:SB-grad,prop:partners}). Since $F$ is concave, the problem is a difference-of-convex program, and \cref{def:mm} is the corresponding DC algorithm \citep{tao1997convex}.

\paragraph{Fixed points.} We call $\pi^\ast\in\Cpl$ a \emph{fixed point} (for the selected majorizer) if $\pi^\ast\in\argmin_{\pi\in\Cpl}\inner{c_{\theta^\ast}}{\pi}$ for the majorizer $\theta^\ast\in M(\pi^\ast)$ selected by the Majorize step. The results below hold for any rule that selects $\theta^\ast$ when $M(\pi^\ast)$ has several elements.

\begin{resultbox}
\begin{proposition}[Fixed points]\label{thm:fixedpoint}
$\pi^\ast\in\Cpl$ is a fixed point if and only if its gap vanishes, $\gamma^\ast=0$, or equivalently
\begin{equation}\label{eq:VI}
\inner{c_{\theta^\ast}}{\pi-\pi^\ast}\ge0\qquad\text{for all }\pi\in\Cpl,
\end{equation}
which is the first-order condition of $\min_{\Cpl}F$ for the supergradient $c_{\theta^\ast}$. For the $\ell_2$ cost, \eqref{eq:VI} holds if and only if $(T_{\theta^\ast},\Id)_\#\pi^\ast$ is an optimal plan between the model output $(T_{\theta^\ast})_\#\mu_0$ and $\mu_1$.
\end{proposition}
\end{resultbox}
\begin{proof}
These are rewritings of $\inner{c_{\theta^\ast}}{\pi^\ast}=\min_{\Cpl}\inner{c_{\theta^\ast}}{\cdot}$; the last claim is \cref{lem:lift}.
\end{proof}

\noindent A zero gap means that the selected fitted model gains nothing from rematching. When several models fit $\pi^\ast$ equally well, another one can expose a descent direction; when the fit is unique, a fixed point is directionally stationary for $\min_{\Cpl}F$, under the continuity assumptions of \cref{prop:danskin}.

\begin{remark}[Degenerate fixed points]\label{rem:degenerate}
For the $\ell_2$ cost, every realizable admissible map is a fixed point: if $(T_\theta)_\#\mu_0=\mu_1$, then $\pi_{T_\theta}\in\Cpl$ and $F(\pi_{T_\theta})=0=\min F$. The scheme therefore does not select the Brenier map from $\mu_0$ to $\mu_1$: the descent pins values, not couplings. This degeneracy mirrors the flatness of $\BF$ (\cref{prop:bregman}). Changing the global minimizers requires an additional term, such as a cost on the coupling (\cref{sec:beyond}). A metric anchor, explicit (adding $\frac1{2\tau}D^2(\pi,\pi^k)$ to \eqref{eq:MMstep}) or implicit through warm starting (\cref{app:warmstart}), can influence which fixed point the iteration reaches, but it vanishes at a fixed point.
\end{remark}

\paragraph{Rate under jointly inexact steps.} In practice, the Minimize step returns an approximate admissible coupling, and the Majorize step is a nonconvex network regression that SGD does not solve globally. We model both errors, with $\pi^{k+1}\in\Cpl$:
\begin{align}
&\inner{c_{\theta^k}}{\pi^{k+1}}\le\min_{\pi\in\Cpl}\inner{c_{\theta^k}}{\pi}+\delta_k,\label{eq:inexMin}\\
&\inner{c_{\theta^{k+1}}}{\pi^{k+1}}\le F(\pi^{k+1})+\varepsilon_k.\label{eq:inexMaj}
\end{align}
Let $V_k:=\inner{c_{\theta^k}}{\pi^k}$ be the realized regression loss, and define the gap $\gamma_k:=V_k-\min_{\pi\in\Cpl}\inner{c_{\theta^k}}{\pi}\ge0$, which reduces to \cref{lem:descent} with exact steps. A key property of the MM structure is that $\inner{c_{\theta}}{\cdot}\ge F$ holds for \emph{any} $\theta$: a suboptimal regression does not invalidate the majorant, it only loosens it at the anchor.

\begin{resultbox}
\begin{theorem}[Stationarity rate]\label{thm:rate}
Under \eqref{eq:inexMin}--\eqref{eq:inexMaj} and \cref{ass:A}, with $\underline C:=\inf C$,
\begin{gather*}
V_{k+1}\le V_k-\gamma_k+\delta_k+\varepsilon_k,\\
\min_{k<K}\gamma_k\le\frac1K\Big(V_0-\underline C+\textstyle\sum_{k<K}(\delta_k+\varepsilon_k)\Big).
\end{gather*}
Hence, with exact steps or summable errors, $\min_{k<K}\gamma_k=O(1/K)$. If $\delta_k+\varepsilon_k\le\bar\delta$ for all $k$, then $\liminf_k\gamma_k\le\bar\delta$.
\end{theorem}
\end{resultbox}
\begin{proof}
$V_{k+1}\le F(\pi^{k+1})+\varepsilon_k\le\inner{c_{\theta^k}}{\pi^{k+1}}+\varepsilon_k\le V_k-\gamma_k+\delta_k+\varepsilon_k$, by \eqref{eq:inexMaj}, \cref{prop:F}(ii) and \eqref{eq:inexMin}. Telescoping and using $V_K\ge\underline C$ yields the bound.
\end{proof}

\Cref{thm:rate} is the coupling-space analogue of inexact proximal methods \citep{schmidt2011convergence}. Exact steps decrease the realized loss. With inexact steps, the same estimate gives the best-gap bound above. The Majorize error $\varepsilon_k$, measured against the best fit in the class, is not observable, but it is not needed: if each refit does not increase the loss on the new pairs, $\inner{c_{\theta^{k+1}}}{\pi^{k+1}}\le\inner{c_{\theta^k}}{\pi^{k+1}}$, then $V_{k+1}\le V_k-\gamma_k+\delta_k$, and the bound then involves only $\delta_k$. With summable errors, $\sum_k\gamma_k<\infty$, which also gives $\min_{k<K}\gamma_k=o(1/K)$. Neither requires convexity of the regression or step-size conditions: the cost of nonconvexity is entirely contained in $\varepsilon_k$. The Minimize errors are bounded in \cref{app:errors}. The mini-batch error $\delta^{\mathrm{MB}}_B$ is nonnegative and of order $L\,B^{-1/d^\ast}$ for an $L$-Lipschitz cost and data of intrinsic dimension $d^\ast$ (\cref{prop:mb}), and a greedy assignment is exact under a margin condition (\cref{prop:greedy}), which is sufficient but rarely met in high dimension. Finally, implementations warm-start the $k+1$-th regression step with the previous parameters $\theta^k$ and stop after $J$ steps. When such a fit under-relaxes the projection, the distance between the output and the data contracts geometrically, up to the part of the update transverse to the projection (\cref{app:warmstart}); warm starting alone does not guarantee under-relaxation.

\paragraph{Measuring the gap.} The gap $\gamma_k=V_k-d_k^2$ requires the transport cost $d_k^2$, which is not directly available from sampled assignments. With a fixed pool of noise atoms, re-solving the stored assignment by blocks gives a computable lower bound $\Delta^{\mathrm{block}}_k\le\gamma_k$; on MNIST it decays at a rate close to $O(1/k)$ with persistent atoms and stalls with fresh noise (\cref{app:mnist-floor}).

\subsection{Beyond marginal terms}\label{sec:beyond}

Nothing in the scheme of \cref{def:mm} requires $G$ to depend on $\pi$ only through its target marginal: the descent of \cref{lem:descent} holds for any $G$, and convexity of $G$ for the flat structure keeps each Minimize step a convex problem. A term that acts on the coupling itself can therefore encode structure that a marginal term cannot. The simplest such terms are linear, $G=\iota_{\Cpl}+\lambda\inner{c}{\cdot}$ with a fixed cost $c\ge0$ on $\cZ\times\cX$: the Minimize step is then optimal transport between $\mu_0$ and $\mu_1$ for the cost $c_{\theta^k}+\lambda c$, and on a batch it is the assignment of \cref{sec:minibatch} with the cost matrix $\norm{x_i-y_j}^2+\lambda\,c(z_i,y_j)$. Since $c_{\theta}+\lambda c$ again majorizes $F+\lambda\inner{c}{\cdot}$ and is tight at the anchor, \cref{lem:descent}, \cref{thm:fixedpoint} and \cref{thm:rate} hold with $c_\theta$ replaced by $c_\theta+\lambda c$. Such a term changes the global minimizers, which the marginal constraint alone leaves degenerate (\cref{rem:degenerate}).

\begin{resultbox}
\begin{proposition}[Selection by a transport cost]\label{prop:select}
Let $c:\cZ\times\cX\to[0,\infty)$ be l.s.c., let $\cE_\lambda:=F+\lambda\inner{c}{\cdot}$ on $\Cpl$, assume \cref{ass:A}, and let $\inner{c}{\bar\pi}<\infty$ for some $\bar\pi\in\argmin_{\Cpl}F$.
\begin{enumerate}[(i)]
\item As $\lambda\to0^+$, every weak cluster point of minimizers $\pi_\lambda\in\argmin_{\Cpl}\cE_\lambda$ minimizes $\inner{c}{\cdot}$ over $\argmin_{\Cpl}F$.
\item For the $\ell_2$ cost, $\cZ=\cX$, $c(z,x)=\norm{z-x}^2$ and $\mu_0\ll\Leb$: if the Brenier map $T^\ast$ from $\mu_0$ to $\mu_1$ is realized by the model class, the Brenier coupling $(\Id,T^\ast)_\#\mu_0$ is the unique minimizer of $\cE_\lambda$ for every $\lambda>0$.
\end{enumerate}
\end{proposition}
\end{resultbox}
\begin{proof}
(i) Let $F^\ast=\min_{\Cpl}F$. Since $\cE_\lambda(\pi_\lambda)\le\cE_\lambda(\bar\pi)$ and $F(\pi_\lambda)\ge F^\ast$, we get $\inner{c}{\pi_\lambda}\le\inner{c}{\bar\pi}$ and $F(\pi_\lambda)\le F^\ast+\lambda\inner{c}{\bar\pi}$. $\Cpl$ is weakly compact, and $F$ and $\inner{c}{\cdot}$ are weakly l.s.c.\ (\cref{prop:F}(i) and the Portmanteau inequality), so a cluster point $\pi_0$ satisfies $F(\pi_0)\le F^\ast$ and $\inner{c}{\pi_0}\le\inner{c}{\bar\pi}$; as $\bar\pi$ is an arbitrary minimizer of $F$ with finite cost, the claim follows. (ii) For the $\ell_2$ cost $F\ge0$, so $\cE_\lambda(\pi)\ge\lambda\inner{c}{\pi}\ge\lambda\Wtwo^2(\mu_0,\mu_1)$ on $\Cpl$, with equality if and only if $F(\pi)=0$ and $\pi$ is an optimal plan. The Brenier coupling achieves both, since $T^\ast$ is realized; it is the only optimal plan because $\mu_0\ll\Leb$.
\end{proof}

\noindent With $\lambda=0$, every realizable admissible map is a global minimizer (\cref{rem:degenerate}); any $\lambda>0$ singles out the Brenier coupling when it is realizable, at the price of a trade-off between learnability and transport cost when it is not. The proposition is about global minimizers: the scheme, a DC algorithm, can stop at other fixed points (\cref{app:pmid}).

\begin{remark}[Other terms on the coupling]\label{rem:beyond}
Convex constraints $G=\iota_{\mathcal K}$ with $\mathcal K\subset\Cpl$ closed and convex make the Minimize step a $D$-projection onto $\mathcal K$, that is, for the $\ell_2$ cost, optimal transport between $\mu_0$ and $\mu_1$ for the cost $\norm{T_{\theta^k}(z)-x}^2$ restricted to $\mathcal K$. Examples include couplings that pair only points with the same label (block-diagonal assignments, for conditional generation), couplings invariant under a group acting on $\cZ\times\cX$ (equivariant generators), bicausal couplings between sequences, which respect the arrow of time \citep{backhoff2017causal} (causal optimal transport, for time series), and couplings that contain prescribed pairs (paired or partially paired data). An entropic term, $G=\iota_{\Cpl}+\epsilon\,\mathrm{KL}(\pi\,\|\,\mu_0\otimes \mu_1)$, makes the Minimize step a Sinkhorn plan for the cost $\norm{T_{\theta^k}(z)-x}^2$, which trades the learnability of deterministic plans for smoother couplings, as in Schrödinger bridges. We leave these instances to future work.
\end{remark}

%% file: sections/algorithm.tex
\section{Finite-batch algorithm}\label{sec:algorithm}

On a batch, the Brenier map of \cref{prop:hard} is replaced by a discrete assignment between model outputs and data (\cref{sec:minibatch}). Because a fresh batch is drawn at every step, the same noise sample is matched to different data points from one step to the next. On average, the regression is then fitted to the mean of these targets, the conditional mean of the averaged plan. A model that fits this mean outputs a law with the mean of $\mu_1$ but a smaller variance, and its loss cannot fall below the conditional variance of the plan, the \emph{variance floor} (\cref{sec:floor}). For flow maps this contraction is harmless, and mini-batch plans enter the scheme through the Minimize error $\delta_k$ of \cref{app:errors}, which \cref{prop:mb} bounds by the convergence rate of empirical measures. For one-step maps, it is not, and it decays too slowly with the batch size. We therefore change the objective of the Majorize step (\cref{sec:debiased}): the same outputs are also matched to an equally large pool of independent outputs of the generator, and the resulting pull is subtracted, so that the expected training gradient vanishes when the generator produces $\mu_1$, for every batch size. This debiased step does not regress onto an admissible coupling, so it falls outside the analysis of \cref{sec:convergence}; we characterize its expected gradient at the target, its large-batch limit, its gradient structure and its noise (\cref{prop:SB,prop:SB-grad,prop:partners}), not its convergence. \Cref{app:persistent-alg} discusses an alternative remedy, which keeps a fixed pool of noise atoms $\hat z_{1:N}\sim\mu_0$ during training, at the price of a bias: the scheme then runs on the empirical source marginal $\frac1N\sum_{i\le N}\delta_{\hat z_i}$ instead of $\mu_0$. \Cref{tab:guarantees} (\cref{app:guarantees}) lists which guarantee applies to which implementation.

\subsection{The mini-batch Minimize step}\label{sec:minibatch}

Draw noise $z_{1:B}\sim \mu_0$, with outputs $x_i=T_{\theta^k}(z_i)$, and $B \times m$ data points $y\sim \mu_1$. The empirical version of \cref{prop:hard} is an assignment problem with capacity $m$, in which each output receives $m$ data points $y_{\sigma(i,1)},\dots,y_{\sigma(i,m)}$ and each data point is used once:
\begin{equation}\label{eq:assignment}
\sigma^k\in\argmin_{\sigma}\ \frac{1}{Bm}\sum_{i=1}^{B}\sum_{j=1}^{m}\big\lVert x_i-y_{\sigma(i,j)}\big\rVert^2.
\end{equation}
For $m=1$, $\sigma$ is a permutation and \eqref{eq:assignment} is a linear assignment problem, solved exactly in $O(B^3)$ operations by the Hungarian algorithm \citep{kuhn1955hungarian}. For $m>1$, the Hungarian algorithm applies after replicating each output $m$ times, which gives a square problem of size $Bm$. Alternatively, \eqref{eq:assignment} is the $B\times Bm$ optimal transport problem between the outputs, with mass $\frac1B$ each, and the data points, with mass $\frac1{Bm}$ each. Its constraint matrix is totally unimodular, so the network simplex algorithm \citep{ahuja1993network} returns an optimal vertex that is integral up to the factor $\frac1{Bm}$: every data point goes to a single output, and the plan is an exact solution of \eqref{eq:assignment}, without replication. Larger problems are solved approximately, by blocks or by greedy and entropic solvers (\cref{app:errors}). The Majorize step then refits the network on the matched pairs $(z_i,y_{\sigma(i,j)})$ by $J$ gradient steps, warm-started at $\theta^k$ (\cref{alg:mm}); for flow maps, this regression is flow matching on the same pairs (\cref{sec:related}). 

\subsection{The variance floor of fresh plans}\label{sec:floor}

\begin{figure}[t]
\centering
\begin{subfigure}[t]{0.49\textwidth}
\centering
\includegraphics[width=\linewidth]{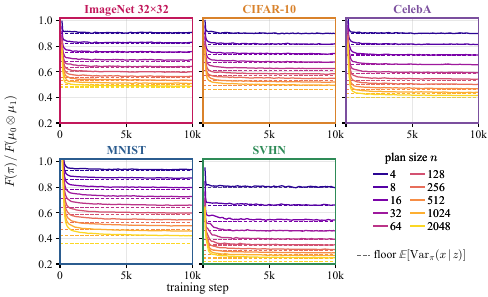}
\caption{Majorize loss during training}
\label{fig:floor-majorant}
\end{subfigure}\hfill
\begin{subfigure}[t]{0.49\textwidth}
\centering
\includegraphics[width=\linewidth]{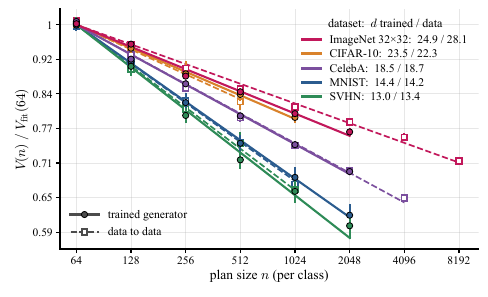}
\caption{Floor against the plan size}
\label{fig:floor-scaling}
\end{subfigure}
\caption{Variance floor of fresh mini-batch plans: exact plans between $n$ noise vectors and $n$ images (per class), re-solved at every step. \emph{(a)} Realized Majorize loss $L(\theta,\pi)$ during training, normalized by $F(\mu_0\otimes \mu_1)$ (not the minimum $F(\pi)$ over the class), one panel per dataset (frame colors as in (b)). Solid: realized Majorize loss, divided by the floor $F(\mu_0\otimes \mu_1)=\E_\ell\Var(\mu_1\mid \ell)$ of the independent coupling; color: plan size $n$. Dashed: floor $\E_{\mu_0}[\Var_\pi(x\mid z)]$ of the final model. One-step generators, $10$k steps, seed $0$; the first steps are clipped at $1.02$. The loss settles on the floor. \emph{(b)} Normalized floor $V(n)=\E[\Var_\pi(x\mid z)]/\E_\ell\Var(\mu_1\mid \ell)$, rescaled by its power-law fit on $n{\ge}64$; filled: trained one-step generators, open: the same plans between data samples. Legend: $d=-2/\text{slope}$ of each fit (\cref{tab:floor}). Details in \cref{app:floor}.}
\label{fig:floor}
\end{figure}

Let $\hat\pi_B$ be the plan that gives mass $\frac{1}{Bm}$ to each matched pair $(z_i,y_{\sigma(i,j)})$. Re-solving \eqref{eq:assignment} on fresh batches changes the partners of a given $z$ at every step. On average over batches, the Majorize step thus regresses $T_\theta(z)$ onto the mean of its partners, i.e.\ the conditional mean $\E_{\bar\pi_B}[x\mid z]$ of the averaged plan $\bar\pi_B:=\E[\hat\pi_B]\in\Cpl$. By \eqref{eq:floor}, this regression is floored by $\E_{\mu_0}[\Var_{\bar\pi_B}(x\mid z)]$. On image data, this floor decays slowly with $B$, as a power law whose fitted exponent depends on the data (\cref{fig:floor-scaling}); we know of no theory for this rate, which \cref{prop:mb}, a bound on the excess transport cost, does not give. The floor is also a bias. An average is less spread out than the points it averages, so a refit that realizes the conditional mean outputs a law with the mean of $\mu_1$ but a variance smaller by exactly the floor; a minimizer within a restricted class can differ from it. Write $\nu\le_{\mathrm{cx}}q$ ($\nu$ is smaller than $q$ in the convex order) if $\int\phi\dd\nu\le\int\phi\dd q$ for every convex $\phi$; taking $\phi$ affine, then $\phi=\norm{\cdot}^2$, shows that $\nu$ has the mean of $q$ and a smaller variance.

\begin{resultbox}
\begin{lemma}[Conditional means are more concentrated]\label{lem:cx}
Let $q_0,q_1$ be laws, $\pi\in\Pi(q_0,q_1)$, $h(z):=\E_\pi[x\mid z]$ and $\nu:=h_\#q_0$. Then $\nu\le_{\mathrm{cx}}q_1$ and
\[
\Var(q_1)-\Var(\nu)=\E_{q_0}\big[\Var_\pi(x\mid z)\big].
\]
In particular, $\nu=q_1$ if and only if $\pi$ is deterministic, i.e.\ $\pi=(\Id,h)_\#q_0$.
\end{lemma}
\end{resultbox}
\noindent With $q_0=\mu_0$, $q_1=\mu_1$ and $\pi=\bar\pi_B$, a refit that realizes the conditional mean on fresh plans outputs the law of $\E_{\bar\pi_B}[x\mid z]$, $z\sim \mu_0$, which is $\le_{\mathrm{cx}}\mu_1$, with a variance deficit equal to the floor, for every number of partners $m$ (proof and details in \cref{app:repulsion}).

\paragraph{Flow maps.} For flow maps this bias is harmless. The flow of the optimal velocity transports $\mu_0$ to $\mu_1$ for any coupling (\cref{sec:related}), so the floor costs straightness, not the target marginal, and flow-map MMC uses \eqref{eq:assignment} as it is to build its regression cost.

\subsection{A debiased Majorize step for one-step maps}\label{sec:debiased}

\begin{methodbox}{\algorithmtitle{Minibatch MMC, $G=\iota_{\Cpl}$}{alg:mm}}
	\begin{algorithmic}[1]
		\REQUIRE samplers of $\mu_0,\mu_1$; class $\{T_\theta\}$; batch size $B$; partners $m$; outer steps $K$; inner steps $J$; step size $\eta$; cost $c$
		\STATE initialize $\theta$
		\FOR{$k=0,\dots,K-1$}
		\STATE draw $z_{1:B}\sim \mu_0$ and $y_{1:Bm}\sim \mu_1$; $x_i\gets T_\theta(z_i)$ \hfill \textit{outputs}
		\STATE $\sigma\gets$ assignment of the $y$ to the $x_i$, capacity $m$ \hfill \textit{Minimize: match to data, \eqref{eq:assignment}}
		\IF{$T_\theta$ is a one-step map}
		\STATE draw $z'_{1:Bm}\sim \mu_0$; $x'_j\gets T_\theta(z'_j)$
		\STATE $\sigma'\gets$ assignment of the $x'$ to the $x_i$, same rule \hfill \textit{match to own outputs}
		\ENDIF
		\FOR{$s=1,\dots,J$}
		\STATE $\theta\gets\theta-\eta\nabla_\theta\hat L(\theta)$ \hfill \textit{Majorize: refit}
		\ENDFOR
		\ENDFOR
		\STATE \textbf{return} $\theta$
	\end{algorithmic}
	\smallskip
	{\small Lines 4--8 compute the empirical assignments, with the plans then held fixed; lines 9--11 refit the model. $\hat L$: regression on the pairs $(z_i,y_{\sigma(i,j)})$ for flow maps (flow matching); the debiased loss \eqref{eq:debiased}, built from $\sigma$ and $\sigma'$, for one-step maps.}
\end{methodbox}

\begin{figure}[t]
\centering
\includegraphics[width=0.75\textwidth]{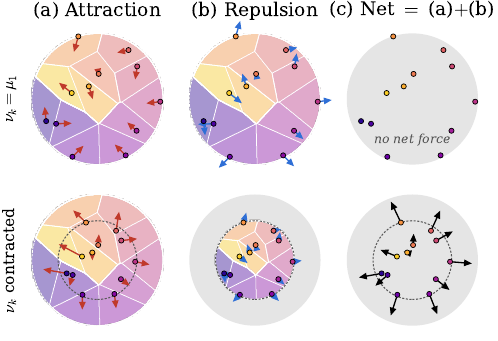}
\caption{Attraction and repulsion on a batch of $12$ outputs (dots) in 2D: $\mu_1$ is uniform on the unit disc (gray), and the output law $\nu_k$ equals $\mu_1$ (top) or is contracted to radius $0.6$ (bottom, dashed). In the limit of many partners ($m\to\infty$, \cref{app:repulsion}), the targets of an output fill its cell in the transport from the batch to $\mu_1$ (colors in (a)), and its repulsion samples fill its cell in the transport to $\nu_k$ (colors in (b)). \emph{(a)} The attraction moves each output to the barycenter of its cell: even when $\nu_k=\mu_1$, it fills the gaps of the batch and pulls its rim inwards. \emph{(b)} The repulsion pushes each output away from the barycenter of its cell for $\nu_k$. \emph{(c)} Their sum vanishes when $\nu_k=\mu_1$ and expands the contracted model.}
\label{fig:repulsion}
\end{figure}

\paragraph{Repulsion.} Each output $x_i=T_\theta(z_i)$ is matched, by the same rule, to $m$ data points among fresh data $y\sim \mu_1$ (plan $\sigma$) and to $m$ outputs among independent outputs $x'=T_\theta(z')$ (plan $\sigma'$). The output is attracted to its data partners and repelled from its model partners. This cross-minus-self structure is that of debiased discrepancies, such as the Sinkhorn divergence and the minibatch losses of OT-GAN and of \citet{fatras2020learning,fatras2021minibatch}, which introduce debiased minibatch OT (\citealp{salimans2018improving,genevay2018learning}; \cref{sec:related}). The debiased step is based on
\begin{equation}\label{eq:debiased}
\hat L(\theta)=\frac{1}{Bm}\sum_{i=1}^{B}\sum_{j=1}^{m}\Big[c\big(x_i,y_{\sigma(i,j)}\big)-c\big(x_i,\sg x'_{\sigma'(i,j)}\big)\Big].
\end{equation}
For the $\ell_2$ cost and fixed partners, $\hat L$ is affine in each output, so it is not minimized: the Majorize step takes $J$ gradient steps from $\theta^k$, with the partners held fixed (\cref{alg:mm}). Up to a factor, the force on each output, the negative gradient of $\hat L$ with respect to $x_i$, is $F_i:=\bar y_i-\bar x'_i$, the difference between the means of its two groups of $m$ partners (\cref{fig:repulsion}). Since the parameters are shared, the displacement of an individual output can depend on the forces at other outputs. If the model is exact, the two groups have the same law and the expected force vanishes, for every $B$ and $m$ (\cref{prop:debias}). In the contracted-disc example of \cref{fig:repulsion} (bottom), the net force points outward.

\paragraph{Self term and signal.} In the limit of many partners, the means of the partners of $x_i$ become the barycenters $b_i(\mu_1)$ and $b_i(\nu_k)$ of its cells in the semi-discrete transport from $\mu_1$ and from $\nu_k$ to the batch (\cref{fig:repulsion}; \cref{app:repulsion}), and the attraction splits as
\begin{equation}\label{eq:self-signal}
b_i(\mu_1)-x_i=\underbrace{b_i(\nu_k)-x_i}_{\text{self term}}+\underbrace{b_i(\mu_1)-b_i(\nu_k)}_{\text{signal}}.
\end{equation}
The self term does not depend on $\mu_1$: it is the bias of the attraction, which contracts even an exact model (\cref{lem:cx}). Its root mean square is at most the distance between the batch and $\nu_k$, so it shrinks with $B$; more partners change the bias of the attraction at finite $m$ but do not remove it (\cref{app:repulsion}). The debiased step keeps only the signal, which vanishes when $\nu_k=\mu_1$ for every $B$.

\paragraph{More partners reduce the noise but can leave an attraction bias.} The repulsion removes the bias at the price of variance, since the force is now a difference between two random groups of partners. Averaging over $m$ partners divides this noise by $m$: per output it is at most $4\E[\bar\ell]\,r^2/m$ for data in a ball of radius $r$, with $\bar\ell$ the mean length of an augmenting path of the assignment, and for the batch mean it is exactly $(\Var(\mu_1)+\Var(\nu_k))/(Bm)$ (\cref{prop:partners}). For the attraction alone, more partners do not remove the bias (\cref{fig:repulsion}a). We write $\hat\nu_B=\frac1B\sum_i\delta_{x_i}$, $\hat\mu_{1,n}$ and $\hat\nu'_n$ for empirical measures of $n$ independent samples of $\mu_1$ and $\nu_k$, and $\OT(q,q')$ for the optimal mean squared cost between two empirical measures (with capacity $m$ when their sizes are $B$ and $Bm$).

\begin{resultbox}
\begin{proposition}[Debiased Majorize step: zero expected gradient at the target and large-batch limit]\label{prop:SB}\label{prop:debias}
Let $x_i=T_{\theta^k}(z_i)$, $i\le B$, and let two independent pools of $Bm$ points, from $\mu_1$ and from $\nu_k$, be assigned to the outputs by exact assignments with capacity $m$, computed by the same rule; gradients are taken with the plans held fixed. Write $F_i:=\bar y_i-\bar x'_i$ for the force of \eqref{eq:debiased}, and assume $\norm{\partial_\theta T_\theta(z)}_{\mathrm{op}}\le L$.
\begin{enumerate}[(i)]
\item \emph{Zero expected gradient at the target.} If $\nu_k=\mu_1$, then $\E[F_i\mid z_{1:B}]=0$, hence $\E[\nabla_\theta\hat L(\theta)]=0$, for every $B$ and $m$. The cancellation requires pools of the same size assigned by the same rule; with pools of different sizes it fails in general (\cref{tab:imagenet-toy}).
\item \emph{Large-batch limit.} If $\mu_1$ and $\nu_k$ have compact supports and $\nu_k\ll\Leb$, then, as $B\to\infty$ with $m$ fixed,
\[
\E\Big[\frac1B\sum_{i=1}^B\big\lVert F_i-\big(\nabla\varphi_k(x_i)-x_i\big)\big\rVert^2\Big]\to0,\qquad
\E\big[\nabla_\theta\hat L\big]\big|_{\theta=\theta^k}\to\nabla_\theta\inner{c_\theta}{\pi^{k+1}}\big|_{\theta=\theta^k},
\]
where $\pi^{k+1}=(\Id,\nabla\varphi_k\circ T_{\theta^k})_\#\mu_0$ is the hard Minimize step of \cref{prop:hard}. The limiting output-space update $x_i\mapsto x_i+F_i$ recovers the Brenier map; \cref{thm:warmstart} gives the conditions under which a parameter refit under-relaxes it.
\end{enumerate}
\end{proposition}
\end{resultbox}
\noindent Proof in \cref{app:repulsion}. Part (i) concerns the expected gradient at the current model, not the net change after the $J$ inner steps of \cref{alg:mm}, and shows that $\mu_1$ is a zero of it, not that it is the only one: for $m=1$ the expected gradient is the gradient of a finite-batch discrepancy $S_B$ that tends to $\Wtwo^2(\cdot,\mu_1)$ as $B\to\infty$ but can have zeros other than $\mu_1$ at finite $B$ and, in dimension two or more, need not be minimized at $\mu_1$ (\cref{prop:SB-grad,prop:SB-1d,prop:SB-zeros}). Part (ii) carries no rate.

%% file: sections/related_methods.tex
\section{Relation to existing methods}\label{sec:related}

The methods of \cref{tab:costs} differ in the admissibility term $G$ and in how each step is solved. We derive them in the order of the table: flow maps, then the soft branch. We then place the finite-batch MMC step among debiased discrepancies, and close with other related work.

\paragraph{Flow maps: flow matching, OT couplings and rectified flow.} Flow matching and stochastic interpolants \citep{lipmanflow,albergo2023building,albergo2025stochastic,liu2023flow} regress a velocity field $v_\theta$ on the straight interpolants $x_t=(1-t)z+tx$ of a coupling $\pi$, and generate with the time-one flow $T_\theta$ of $v_\theta$. Flow matching is an instance of our scheme for flow maps: the Majorize step $\min_\theta\inner{\norm{T_\theta(z)-x}^2}{\pi^{k+1}}$ is replaced by flow-matching regression on the same pairs, and line~3 of \cref{alg:mm} obtains the outputs by integrating $\dot x_t=v_\theta(t,x_t)$ from $x_0=z_i$. Flow matching fits a velocity, not the endpoint map, and the two regressions can differ. For independent standard Gaussian endpoints, $\pi=\mu_0\otimes\mu_1$ with $\mu_0=\mu_1=\mathcal N(0,I)$, the best endpoint regression on these pairs is the zero map, while the exact flow of the straight interpolant returns each $z$ to itself: the coupling the model is trained on and the coupling it generates differ. The flow-matching loss is floored by the crossings of the coupling, the counterpart of the conditional variance floor \eqref{eq:floor}.

\begin{lemma}[Crossing floor]\label{lem:fmfloor}
Let $x_t=(1-t)z+tx$ with $(z,x)\sim\pi$ and $t\sim\mathcal U[0,1]$. For every velocity field $v$,
\[
\E\,\lVert v(t,x_t)-(x-z)\rVert^2\ \ge\ \E_{t,x_t}\big[\Var_\pi(x-z\mid x_t,t)\big],
\]
with equality if and only if $v(t,y)=\E_\pi[x-z\mid x_t=y,\,t]$ a.e. The right-hand side vanishes if and only if, for a.e.\ $t$, the map $(z,x)\mapsto x_t$ is $\pi$-a.s.\ injective (no crossings).
\end{lemma}
\begin{proof}
The conditional mean is the $L^2$-optimal predictor, and the residual is the conditional variance. Since $(x_t,x-z)$ determines $(z,x)=(x_t-t(x-z),\,x_t+(1-t)(x-z))$, the variance vanishes exactly when $x_t$ determines $(z,x)$.
\end{proof}

\noindent Because the two regressions differ, the endpoint regression error must be controlled separately. In \cref{thm:rate}, the Majorize error $\varepsilon_k$ of a flow map is the excess of its endpoint regression loss over the best loss in the class. This excess vanishes when the matched interpolants do not cross, the optimal velocity of \cref{lem:fmfloor} is realized by the class, and its ODE is well posed, since the flow then sends each $z$ to its matched $x$; otherwise the theorem gives no rate for flow maps. Even then, the flow of the optimal velocity transports $\mu_0$ to $\mu_1$ for any coupling \citep{liu2023flow}, so the variance floor of fresh plans (\cref{sec:algorithm}) costs straightness but not the target marginal. Existing flow methods differ in the coupling on which they run this Majorize step. Flow matching runs it once, on the independent coupling $\mu_0\otimes \mu_1$. OT-CFM \citep{tong2024improvinggeneralizingflowbasedgenerative,pooladian2023multisample} runs it once on mini-batch quadratic OT plans between $\mu_0$ and $\mu_1$, which lowers the conditional variance and straightens trajectories; when $\cZ=\cX$ and $T_{\theta^0}=\Id$, this plan is exactly the first hard Minimize step (\cref{lem:lift}). MMC continues with the model's output in place of the identity: each Minimize step transports $\nu_k$, rather than $\mu_0$, to $\mu_1$. Rectified flow \citep{liu2023flow} instead iterates the Majorize step on the model's own coupling $\piTk$: its first round is flow matching, and each subsequent round, or \emph{rectification}, refits the velocity on the pairs $(z,T_{\theta^k}(z))$. Rectification stops at any straight coupling, whose interpolants do not cross. \citet{liu2022rectified} interprets $c$-rectification, which restricts the velocity to a form determined by a transport cost $c$, as MM for that prescribed cost, gives a best-iterate $O(1/K)$ bound for its own optimality measure, and characterizes its fixed points as $c$-optimal couplings. Here the objective is instead the best regression loss attainable by the generator class, and the rematching gap measures the improvement available with that generator held fixed. Rectified flow is the scheme with $G\equiv0$ ($\sigma=\Id$ in \cref{alg:mm}; \cref{tab:costs}), whose objective $F$ is minimized by any coupling the model can represent, whatever its target marginal: the marginal error of each round is inherited by the next. The hard Minimize step re-projects every rectified coupling onto $\Cpl$.

\paragraph{The soft branch: drifting models and GANs.} Drifting models \citep{deng2026drifting} and W-Flow \citep{han2026} train a one-step generator by regressing each output onto a displaced copy of itself, $\sg\big(T_{\theta^k}(z)+\tau V_k(T_{\theta^k}(z))\big)$, where the field $V_k$ attracts the outputs to the data and repels them from each other. Drifting models were shown to target the fixed points of Wasserstein gradient flows, of the KL divergence, of the MMD or, approximately, of the Sinkhorn divergence \citep{cao2026gradientflow,gretton2026}. Our scheme recovers this gradient-flow reading as its soft branch: with $G(\pi)=2\tau\Psi(\nu_\pi)$, the Minimize step is a JKO step of $\Psi$ from $\nu_k$, its explicit Euler step moves each output along $V_k=-\nabla\frac{\delta\Psi}{\delta\nu}(\nu_k)$, and the next Majorize step is the drifting objective, with the stop-gradient as the frozen anchor $\theta^k$ (\cref{prop:soft}). The penalty selects the field: the squared MMD gives a kernel mean shift \citep{arbel2019maximum}, and the KL divergence a score difference, which drifting estimates with Parzen-smoothed scores. GANs \citep{goodfellow2014gan,nowozin2016fgan,arjovsky2017wgan} estimate the penalty with a critic: for an integral probability metric, one warm-started step on the drifting objective is one WGAN generator step (\cref{app:soft}), in line with functional-gradient readings of GANs \citep{johnson2018composite,franceschi2023unifying}. A soft step does not enforce the target marginal at each iteration, and the hard Minimize step is, formally, its limit of infinite stiffness (\cref{prop:soft2hard}).

\paragraph{Debiased discrepancies: W-Flow and finite-batch MMC.} The repulsion of \eqref{eq:debiased} shares the attraction-minus-repulsion structure of debiased discrepancies. With the product coupling, this structure gives the MMD for the kernel $-c$ \citep{gretton2012kernel,li2015generative,dziugaite2015training}; with entropic plans, it gives the Sinkhorn divergence, which interpolates between this kernel regime ($\epsilon\to\infty$) and optimal transport ($\epsilon\to0$) \citep{genevay2018learning,feydy2019interpolating}; computed on mini-batches, it gives the minibatch energy distance of OT-GAN, with entropic plans \citep{salimans2018improving}, and the minibatch Wasserstein losses of \citet{fatras2020learning}. The field of the Sinkhorn divergence is used by W-Flow and, feature by feature, by the post-training of Priming \citep{park2026are}. It attracts each output to the barycenter of its entropic partners among the data and repels it from that of its partners among the outputs, and $\epsilon$ sets their reach. Drifting normalizes a similar kernel, a proxy of this field \citep{gretton2026}. \Cref{eq:debiased} is the $\epsilon\to0$ end of this family, with the hard assignments $\sigma,\sigma'$ as partners (\cref{app:sinkhorn}). For $m=1$, its expected step is the gradient of a fixed discrepancy $S_B$, which tends to $\Wtwo^2$ as $B\to\infty$ (\cref{prop:SB-grad}): the expected step of finite-batch MMC thus has the form of a soft-branch step with $\Psi=S_B$, and its limit $B\to\infty$ is the hard step. The analogy concerns the gradient formula only: $S_B$ need not be convex for $B\ge2$ and, in dimension two or more, it can be negative, so $\mu_1$ need not minimize it (\cref{prop:SB-zeros}; see also \citealp{fatras2021minibatch}). Finite-batch MMC differs from the Sinkhorn post-training of W-Flow and Priming in three ways (\cref{app:imagenet-wflow}): exact plans, which in population correct the whole spread of the outputs, where entropic plans correct only part of it; $m$ pre-matched partners per output, which reduce the noise of the force without blurring the plan; and attraction and repulsion pools of the same size, which keep the debiasing exact at every $B$.

\begin{figure}[!t]
\centering
\includegraphics[width=\textwidth]{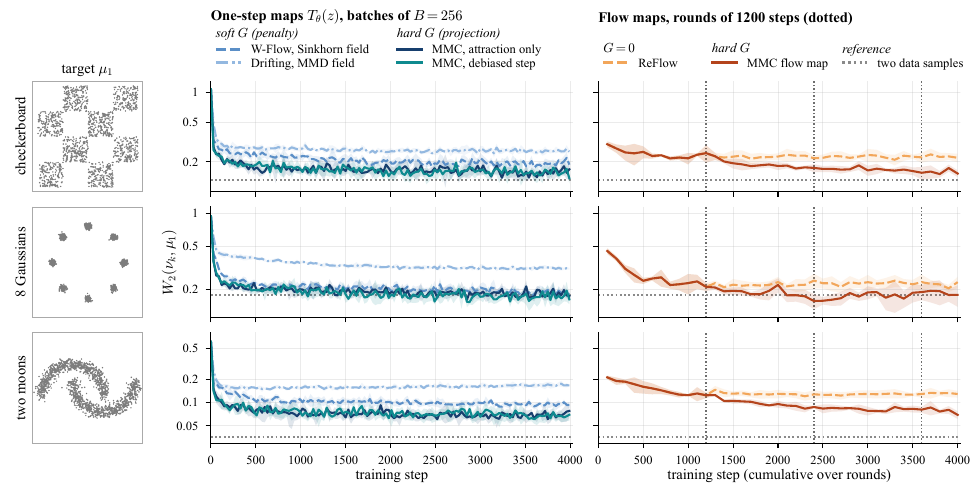}
\caption{Variations of the \emph{admissibility} potential $G$ in \cref{tab:costs} on three 2D targets (rows; a sample of each target $\mu_1$ on the left), with source $\mu_0=\mathcal N(0,I_2)$. We measure $\Wtwo(\nu_k,\mu_1)$ the distance between the output law $\nu_k$ and the data, estimated by an exact assignment between $1024$ generated and fresh data points (mean and $95\%$ interval over $5$ seeds). Dotted gray: the same estimate between two independent samples of $\mu_1$, a sampling reference (not a lower bound). \emph{Middle:} one-step generators $T_\theta(z)$, trained on batches of $B=256$. W-Flow and drifting regress each output on a step along the field of a soft penalty $G=2\tau\Psi$ (\cref{prop:soft}), with $\Psi$ a Sinkhorn divergence for W-Flow and an MMD for drifting. MMC projects onto $\Cpl$: each output is assigned to a fresh data point by the Hungarian algorithm and regressed on it, with the attraction alone or with the debiased step \eqref{eq:debiased} ($m{=}1$). \emph{Right:} flow maps trained by flow matching in rounds of $1200$ steps (dotted vertical lines). From the second round on, ReFlow ($G=0$) is trained on the pairs $(z,T_{\theta^k}(z))$ produced by the previous flow, while the MMC flow map first assigns the outputs $T_{\theta^k}(z)$ to fresh data points; the two coincide in the first round, which uses the independent coupling.}
\label{fig:admissibility}
\end{figure}

\paragraph{The three choices of $G$ on a 2D suite.} \Cref{fig:admissibility} follows, for each row of \cref{tab:costs} and for the debiased MMC step, the distance between the model output and the data during training on three 2D targets. All one-step maps reach their plateau within a few hundred steps. With the hard Minimize step, this plateau is the lowest; on the checkerboard and the 8 Gaussians, it is close to the same estimate between two independent data samples, a sampling reference rather than a lower bound. W-Flow, which follows the field of a Sinkhorn penalty, ends above it on all three targets, and an MMD-field variant of drifting, which is not the published normalized-kernel drift, far above. These finite-batch plateaus are consistent with soft steps that do not enforce the marginal, but they do not test \cref{prop:soft2hard}, which concerns a quadratic Wasserstein penalty. The debiased step \eqref{eq:debiased}, which removes the contraction of fresh plans (\cref{sec:floor}), ends slightly below the attraction alone, within the spread over seeds. For flow maps, ReFlow ($G=0$) keeps the marginal error of its first round, while re-projecting each rectified coupling onto $\Cpl$ keeps reducing it. Settings and final values are in \cref{app:admissibility}.

\paragraph{Other related work.} Wasserstein gradient flows and their proximal (JKO) discretization \citep{jordan1998variational,ambrosio2008gradient} underlie proximal algorithms over probability measures, which usually assume a geodesic convexity that our objective lacks \citep{NEURIPS2020_91cff01a,luu2025nongeodesicallyconvexoptimizationwassersteinspace}. They also underlie several generative models: particle flows of the MMD or of the sliced Wasserstein distance \citep{arbel2019maximum,liutkus2019sliced}, neural JKO schemes \citep{mokrov2021large}, and score-based diffusion models \citep{song2019generative,ho2020denoising,song2021score}, which learn the score of noised data to reverse the noising process and which \citet{zhang2024wassersteinproximaloperatorsscorebased} cast as Wasserstein proximal operators. Our scheme is an MM, difference-of-convex algorithm \citep{hunter2004tutorial,tao1997convex}, written as a Bregman proximal-point method in coupling space \citep{censor1992proximal}. With a smooth marginal penalty, its Minimize step is a JKO step on the model output (\cref{prop:soft}), which recovers the gradient-flow reading of drifting models (above). Because it acts on couplings rather than through a drift field, it also admits the hard constraint $G=\iota_{\Cpl}$, which has no drift field and whose Minimize step is the optimal transport implemented by MMC (\cref{prop:hard,prop:soft2hard}). Persistent assignments (\cref{app:persistent-alg}), which pair a fixed pool of noise vectors with data and refine the pairing over time, are close to Noise-As-Targets \citep{bojanowski2017unsupervised}, which matches images to fixed noise vectors with block Hungarian updates, and to implicit maximum likelihood estimation \citep{li2018implicit}. Solving the Minimize step against a whole pool, rather than on blocks, could use semi-discrete OT solvers \citep{genevay2016stochastic}.

%% file: sections/experiments.tex
\section{Experiments}\label{sec:experiments}

We finish our discussion by evaluating particular implementations of our generic scheme in three different experiments. First, we improve image generation quality of one-step class-conditional generation on ImageNet $256\times256$, by using the debiased mini-batch assignment of \cref{sec:debiased} over a pretrained denoising model \citep{park2026are}. Second, as a check of the flow-map implementation, we apply the scheme to the time-series generation benchmark of \citet{yuan2024diffusionts} (\cref{sec:exp-ts}). Finally, we show that our scheme can also be applied to behavioral cloning and policy optimization in offline reinforcement learning problems on the OGBench benchmark \citep{park2025ogbench} and compare favorably with state-of-the-art methods (\cref{sec:exp-rl}). Additionally, \Cref{app:exp-theory} gives controlled checks of \cref{sec:convergence,sec:algorithm}.

\input{sections/experiments_imagenet}

\subsection{Time-series generation with flow maps}\label{sec:exp-ts}

\paragraph{Setup.} We evaluate MMC for flow maps on the time-series generation benchmark of \citet{yuan2024diffusionts} (six datasets with 5 to 50 channels) for which we report the discriminative score \citep{yoon2019timegan} and Context-FID \citep{jeha2022psagan,yue2022ts2vec} (\cref{tab:ts}). All flows use the Diffusion-TS transformer ($x$-prediction) with the same budget. MMC is the flow-map \cref{alg:mm} with fresh noise: every 32 steps, the endpoints of 8192 fresh noise vectors under the current (EMA) flow (5 Euler steps) are matched to data windows by Hungarian matching in blocks of 2048, and each pair is regressed once. The next matching is computed in the background while the network trains, so a training step takes $1.0$--$1.5\times$ the wall-clock time of an OT-CFM step, depending on the dataset (\cref{app:ts}). For reference, we also report results for MMC trained with a one-step generator with the debiased Majorize step \eqref{eq:debiased}: at every step, each of 256 fresh outputs is matched by exact plans to $m{=}4$ fresh data windows and to $m{=}4$ independent outputs. Baselines: OT-CFM \citep{tong2024improvinggeneralizingflowbasedgenerative,pooladian2023multisample}, ReFlow \citep{liu2023flow} (\cref{app:ts}).

\begin{table}[!ht]
\centering\footnotesize\setlength{\tabcolsep}{4pt}
\begin{tabularx}{\textwidth}{@{}ll*{6}{>{\centering\arraybackslash}X}@{}}
\toprule
Metric & Method & Sines & Stocks & ETTh & MuJoCo & Energy & fMRI\\
\midrule
 & TimeGAN & $.011{\pm}.008$ & $.102{\pm}.021$ & $.114{\pm}.055$ & $.238{\pm}.068$ & $.236{\pm}.012$ & $.484{\pm}.042$ \\
 & Diffusion-TS & $.006{\pm}.007$ & $.067{\pm}.015$ & $.061{\pm}.009$ & $.008{\pm}.002$ & $.122{\pm}.003$ & $.167{\pm}.023$ \\
Discriminative & OT-CFM & $\mathbf{.006}{\pm}.001$ & $.014{\pm}.008$ & $\mathbf{.006}{\pm}.002$ & $.013{\pm}.006$ & $.051{\pm}.004$ & $\mathbf{.042}{\pm}.003$ \\
score & ReFlow$^\dagger$ & $\mathbf{.006}{\pm}.002$ & $.019{\pm}.007$ & $.011{\pm}.002$ & $.031{\pm}.023$ & $.069{\pm}.006$ & $.090{\pm}.036$ \\
\rowcolor{labrow}\cellcolor{white} & \textbf{MMC (flow map)} & $\mathbf{.006}{\pm}.001$ & $\mathbf{.012}{\pm}.004$ & $\mathbf{.006}{\pm}.001$ & $.007{\pm}.002$ & $\mathbf{.047}{\pm}.006$ & $.045{\pm}.006$ \\
\rowcolor{labrow}\cellcolor{white} & \textbf{MMC (one step)} & $\mathbf{.006}{\pm}.002$ & $.015{\pm}.002$ & $\mathbf{.006}{\pm}.001$ & $\mathbf{.006}{\pm}.001$ & $.262{\pm}.010$ & $.051{\pm}.018$ \\
\midrule
 & TimeGAN & $.101{\pm}.014$ & $.103{\pm}.013$ & $.300{\pm}.013$ & $.563{\pm}.052$ & $.767{\pm}.103$ & $1.292{\pm}.218$ \\
 & Diffusion-TS & $.006{\pm}.000$ & $.147{\pm}.025$ & $.116{\pm}.010$ & $.013{\pm}.001$ & $.089{\pm}.024$ & $.105{\pm}.006$ \\
\raisebox{-.5\normalbaselineskip}[0pt][0pt]{Context-FID} & OT-CFM & $.005{\pm}.000$ & $.005{\pm}.002$ & $.020{\pm}.002$ & $.015{\pm}.001$ & $.022{\pm}.001$ & $.116{\pm}.001$ \\
 & ReFlow$^\dagger$ & $.006{\pm}.001$ & $.006{\pm}.001$ & $.025{\pm}.002$ & $.019{\pm}.001$ & $.027{\pm}.003$ & $\mathbf{.111}{\pm}.002$ \\
\rowcolor{labrow}\cellcolor{white} & \textbf{MMC (flow map)} & $\mathbf{.004}{\pm}.000$ & $\mathbf{.004}{\pm}.001$ & $\mathbf{.010}{\pm}.000$ & $\mathbf{.010}{\pm}.001$ & $\mathbf{.018}{\pm}.002$ & $.115{\pm}.002$ \\
\rowcolor{labrow}\cellcolor{white} & \textbf{MMC (one step)} & $.006{\pm}.001$ & $.006{\pm}.001$ & $.013{\pm}.002$ & $.026{\pm}.002$ & $.029{\pm}.003$ & $.136{\pm}.005$ \\
\bottomrule
\end{tabularx}
\captionsetup{position=bottom}
\caption{Generation quality metrics on time-series generation from the Diffusion-TS \citep{yuan2024diffusionts} benchmark (lower is better; bold: best among the flows we trained). Ours: mean${\pm}$std over 5 seeds, each the average of two independent sample draws; Energy: discrete channels snapped to their allowed values at decoding (\cref{app:ts}).
Flows use an adaptive solver (${\approx}200$ NFE); MMC (one step) uses a single network evaluation and no teacher. $^\dagger$Needs an OT-CFM teacher.}
\label{tab:ts}
\end{table}

\begin{figure}[!htb]
\centering
\includegraphics[width=\textwidth]{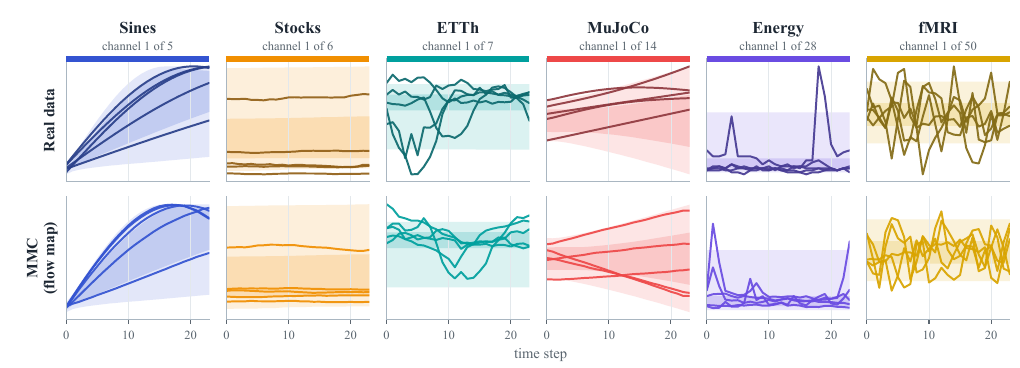}
\caption{Real training windows (top) and windows generated by MMC with flow maps (bottom; accurate solver, seed $0$) on the six datasets of \cref{tab:ts}: first channel, in the $[0,1]$ scale of the benchmark, $5$ random windows per panel (no selection). Shaded: per-step $5$--$95\%$ and $25$--$75\%$ quantiles of the real windows, repeated in both rows; the two panels of a column share their vertical scale.}
\label{fig:ts-flow}
\end{figure}

\paragraph{Results.} With an accurate ODE solver, the discriminative score of MMC is within one standard deviation of the best flow on every dataset, and at or below the published Diffusion-TS on all six (OT-CFM: five; \cref{tab:ts}). Its Context-FID is the lowest of the flows on every dataset but fMRI (within $.004$ of ReFlow there), and 18--50\% below OT-CFM on ETTh, MuJoCo and Energy; its correlational score is the lowest on Stocks and MuJoCo and within the range of the other flows elsewhere (\cref{tab:ts-corr}). With a single network evaluation and no teacher, the one-step MMC matches the discriminative score of the flows on Sines, Stocks, ETTh and MuJoCo, with a lower Context-FID than OT-CFM on ETTh, but fails on Energy. Few-step sampling, longer windows and repulsion ablation are studied in \cref{app:ts}. \Cref{fig:ts-flow} shows random windows of the flow map next to real ones: they reproduce the shape and the spread of the real windows on every dataset.

\input{sections/experiments_rl}

%% file: sections/experiments_imagenet.tex
\providecommand{\IMtbd}{\textcolor{red}{\textit{tbd}}}

\subsection{Class-conditional ImageNet \texorpdfstring{$256\times256$}{256x256}}\label{sec:exp-imagenet}

\begin{table}[h]
\centering\small\setlength{\tabcolsep}{0pt}
\begin{tabularx}{\textwidth}{@{}l*{5}{>{\centering\arraybackslash}X}@{}}
\toprule
Models & FID$\downarrow$ & FDr$^5\downarrow$ & IS$\uparrow$ & Precision$\uparrow$ & Recall$\uparrow$\\
\midrule
\multicolumn{6}{@{}l}{\emph{B-scale (<130M param.)}}\\
Drifting-B (MMD)$^\dagger$ \citep{deng2026drifting} & $1.74$ & $15.30$ & $\mathbf{297.6}$ & $\mathbf{.806}$ & $.601$\\
W-Flow-B (Sinkhorn)$^\ddagger$ \citep{han2026} & $1.52$ & $13.59$ & $271.8$ & $.793$& $.621$\\
Priming-160-B \citep{park2026are} & $1.36{\pm}.02$ & $11.22{\pm}.02$ & $279.3$ & $.783$ & $.624$\\
\midrule
\rowcolor{labrow}\textbf{MMC}, $m{=}4$ & $1.26$ & $11.24$ & $283.6$ & $.784$ & $.633$\\
\rowcolor{labrow}\textbf{MMC}, $m{=}4$, $4{\times}4$ regions & $1.23$ & $10.81$ & $284.4$ & $.783$ & $.638$\\
\rowcolor{labrow}\textbf{MMC}, $m{=}4$, shaped source & $\mathbf{1.22}$ & $\mathbf{10.80}$ & $285.9$ & $.783$ & $\mathbf{.641}$\\
\midrule[\heavyrulewidth]
\multicolumn{6}{@{}l}{\emph{L-scale (<460M param.)}}\\
Drifting-L (MMD)$^\dagger$ \citep{deng2026drifting} & $1.61$ & $12.59$ & $\mathbf{304.4}$ & $\mathbf{.815}$ & $.602$\\
W-Flow-L (Sinkhorn)$^\ddagger$ \citep{han2026} & $1.35$ & 12.30 & $272.5$ & $.794$ & $.633$ \\
Priming-160-L \citep{park2026are} & $1.19{\pm}.01$ & $7.59{\pm}.04$ & $279.4$ & $.778$ & $.641$\\
\midrule
\rowcolor{labrow}\textbf{MMC}, $m{=}2$ & $1.10$ & $7.33$ & $283.1$ & $.781$ & $.644$\\
\rowcolor{labrow}\textbf{MMC}, $m{=}4$ & $1.06$ & $6.92$ & $281.3$ & $.776$ & $.647$\\
\rowcolor{labrow}\textbf{MMC}, $m{=}8$ & $1.05$ & $6.80$ & $282.4$ & $.777$ & $.652$\\
\rowcolor{labrow}\textbf{MMC}, $m{=}8$, shaped source & $\mathbf{1.03}$ & $\mathbf{6.72}$ & $283.8$ & $.776$ & $\mathbf{.664}$\\
\bottomrule
\end{tabularx}
\caption{One-step class-conditional ImageNet $256\times256$ in pixel space: MMC is post-trained from the released Priming-B-160 and Priming-L-160 pretrained checkpoints \citep{park2026are} for $25$k updates. FID, FDr$^5$, IS, precision and recall: official evaluator, mean${\pm}$std over 3 sampling seeds of $50$k images of the final EMA weights. One training run per row; bold: best in each block. $m$: targets per noise atom. MMC solves one exact plan per feature map, or, with $4{\times}4$ regions, one per cell of a $4\times4$ grid on each spatial feature map. Shaped source: the generator input is drawn, in training and sampling, from the moment-matched Gaussian described in this section instead of $\mathcal N(0,I)$. Priming-160: the Sinkhorn post-training of Priming, rerun with its released configuration. $^\dagger$ Trained from scratch in pixel space ($134$M and $464$M parameters) \citep{deng2026drifting}, not post-trained; $^\ddagger$Trained from scratch in the SD-VAE latent space \citep{han2026}, not post-trained.}
\label{tab:imagenet}
\end{table}

\paragraph{Setup.} We test whether the finite-batch estimator of the hard Minimize step (the debiased step \eqref{eq:debiased}, \cref{prop:SB}) scales to one-step generation of ImageNet $256\times256$ \citep{deng2009imagenet} in pixel space. Priming \citep{park2026are} pretrains a one-step generator $T_\theta(z,\ell)$ (class $\ell$) and post-trains it with a sum, over $97$ frozen feature maps $\phi_f$ (ConvNeXt and ResNet-MAE stages), of debiased Sinkhorn divergences between generated and real images of a class. This post-training is the soft branch with $\Psi=\sum_fS^f_\epsilon$ (\cref{sec:related}). Here \emph{soft} refers to the penalty on the law of the outputs, not to the entropic regularization of the plans: an entropic plan between two given laws still has exactly these marginals. The comparison below is therefore between featurewise Sinkhorn post-training and debiased featurewise exact assignments. We start from the released checkpoints (B-160 and L-160) and hold the pretrained initialization, optimizer, update count and evaluator fixed; \cref{tab:imagenet} specifies the matching rule and the source of each run, and the pool sizes are given in \cref{app:imagenet}. We report FID \citep{heusel2017gans} and FDr$^5$, the mean normalized Fréchet distance over five encoders \citep{park2026are}.

\paragraph{Pretraining from a coupling perspective.} The pretraining of \citet{park2026are} is itself a Majorize step, on a coupling with a different source. Let $\varepsilon\sim\mu_0=\mathcal N(0,I)$ be independent of $X_1\sim\mu_1$, and let $\eta_s$ be the law of the interpolant $X_s=s\varepsilon+(1-s)X_1$. The pretraining loss $\E\norm{T_\theta(X_s,\ell)-X_1}^2$, at a fixed noise level $s\in(0,1]$, is the regression \eqref{eq:F-l2} on the coupling $\pi_s\in\Pi(\eta_s,\mu_1)$, the law of $(X_s,X_1)$, which is admissible for the source $\eta_s$ instead of $\mu_0$. To compare it with our problem, we carry it to the source $\mu_0$ (class by class, which we leave implicit). Let $S$ be the optimal transport map from $\mu_0$ to $\eta_s$, invertible almost everywhere for $s>0$ since both laws have densities, and let $\tilde\pi_s\in\Cpl$ attach to each $z$ the targets that $\pi_s$ attaches to $S(z)$. Its conditional mean is $m_s\circ S$, where $m_s(u)=\E[X_1\mid X_s=u]$ is the posterior mean, and its conditional variance at $z$ is that of $\pi_s$ at $S(z)$. We analyze the pixel-space squared term of this loss (the released recipe also uses a perceptual term, for which the posterior mean below need not be optimal). For a fixed $\theta$, the decomposition \eqref{eq:floor} and the triangle inequality, using $S_\#\mu_0=\eta_s$, give
\begin{equation}\label{eq:priming-bv}
\inner{c_\theta}{\tilde\pi_s}=\underbrace{V(s)}_{\text{variance}}+\underbrace{\norm{T_\theta-m_s\circ S}^2_{L^2(\mu_0)}}_{\text{bias}},\quad\Big|\norm{T_\theta-m_s\circ S}_{L^2(\mu_0)}-\underbrace{\norm{T_\theta\circ S-T_\theta}_{L^2(\mu_0)}}_{\text{mismatch}}\Big|\le\underbrace{\norm{T_\theta-m_s}_{L^2(\eta_s)}}_{\text{approximation}},
\end{equation}
where $V(s):=\E[\Var(X_1\mid X_s)]$. Minimizing over $\theta$ gives $F(\tilde\pi_s)\ge V(s)$, with equality if the class can fit $m_s\circ S$: the variance is the floor of the coupling, while the mismatch is a property of the generator. By \eqref{eq:floor}, the pretraining loss is $V(s)+\norm{T_\theta-m_s}^2_{L^2(\eta_s)}$: pretraining minimizes the approximation term but never sees the mismatch term. By \eqref{eq:priming-bv}, the bias of the pretrained generator on $\mu_0$ is then its mismatch, the change of its output when its input $S(z)$ is replaced by $z$, up to its approximation error. Pretraining thus fits the generator on an easily samplable coupling, but leaves it with a coupling $\pi_{T_\theta}$ that is not admissible. Post-training must carry $\pi_{T_\theta}$ to $\Cpl$, removing the mismatch and restoring the variance of the output generator lost by averaging (\cref{lem:cx}). The noise level $s$ trades this variance against the mismatch. The variance grows with $s$, from $0$ at $s=0$, where $\pi_s$ is the identity coupling, to $\Var(\mu_1)$ at $s=1$, where $\pi_s=\mu_0\otimes\mu_1$ and the regression collapses each class to its mean. The mismatch is at most $\mathrm{Lip}(T_\theta)\,\Wtwo(\mu_0,\eta_s)$, since $\E\norm{S(Z)-Z}^2=\Wtwo^2(\mu_0,\eta_s)$, and $\Wtwo(\mu_0,\eta_s)\le(1-s)\,\E[\norm{X_1-\varepsilon}^2]^{1/2}$: this upper bound shrinks with $s$ and vanishes at $s=1$, although the mismatch itself need not decrease monotonically. This is the trade-off that \citet{park2026are} observe on B ($80$ epochs, $12.5$k post-training updates): FID $2.46$, $1.76$, $1.65$, $1.97$ and $65.1$ for $s=0.5$, $0.7$, $0.8$, $0.9$ and $1$; at $s=1$, nothing is left to warm-start. The mismatch can also be reduced without changing $s$, by moment matching (shaped rows of \cref{tab:imagenet}): the generator input is drawn from a Gaussian $\tilde\eta_s$ with the class means and the within-class covariance of $\eta_s$, with the covariance approximated per DCT coefficient. Replacing $\mu_0$ by $\tilde\eta_s$ bounds the mismatch by $\mathrm{Lip}(T_\theta)\,\Wtwo(\tilde\eta_s,\eta_s)$, which only measures the non-Gaussianity of $\eta_s$ and the error of the approximated moments. The source remains a fixed Gaussian per class and the generator remains one-step, so the MMC scheme is unchanged.

\paragraph{Method.} Similar to previous one-step methods, we consider a cost defined as distance over feature maps, $\smash{c=\sum_fc_f}$, with $\smash{c_f(x,y)=\frac{w_f}{2\sigma_f^2}\norm{\phi_f(x)-\phi_f(y)}^2}$. Rather than one coupling for the summed cost, we split the problem and give each feature map its own coupling $\pi_f$. The learnability functional of the tuple is
\begin{equation}\label{eq:F-split}
F(\pi_1,\dots,\pi_{97})=\min_{\theta\in\Theta}\sum_f\inner{c_{f,\theta}}{\pi_f},\qquad c_{f,\theta}(z,x)=c_f\big(T_\theta(z),x\big).
\end{equation}
This split learnability is still concave, as a pointwise minimum of linear functionals, so the scheme of \cref{def:mm} applies verbatim. With $G=\sum_f\iota_{\Cpl}$, the Minimize step splits into one transport problem per feature, with cost $c_{f,\theta^k}$, and the Majorize step fits all features at once, each to its own partners. The optimal value $\sum_f\OT_{c_f}$ of the split problem is at most $\OT_c$, so it relaxes the joint one, as the featurewise Sinkhorn loss does. Matching each feature law separately identifies the image law only if these feature marginals determine it, a limitation shared with the featurewise Sinkhorn loss. In practice, the Majorize step is the debiased step \eqref{eq:debiased} on this split cost, class by class, with repulsion samples $x'=T_\theta(z',\ell)$ of the same class, since the attraction alone contracts the outputs (\cref{app:imagenet}). Each noise atom is given $m$ real images of its class and $m$ repulsion samples. At every update, we solve an exact plan between the current outputs of the atoms in the batch and these partners, for each feature, class and side ($97$ plans per class and side). In a finer variant ($4{\times}4$ regions), each spatial feature map is cut into a $4\times4$ grid and each cell is treated as a feature of its own ($838$ plans per class and side on B-160). We did not investigate splitting the cost assignment further but we note it might be an avenue for future improvement. 

\paragraph{Results.} On B-160 (\cref{tab:imagenet}), per-feature MMC with $m{=}4$ lowers the FID from $1.365$ (Sinkhorn rerun; $1.384$ published) to $1.257$, on each of the three sampling seeds, and ties on FDr$^5$. With $4{\times}4$ regions, it improves both metrics on each seed: FID $1.232$ and FDr$^5$ $10.81$ against $11.22$. On L-160, it improves both metrics, more so with more targets per atom: FID $1.064$ ($m{=}4$) and $1.047$ ($m{=}8$) against $1.187$, and FDr$^5$ $6.922$ and $6.802$ against $7.105$. Drawing the generator input from the moment-matched Gaussian $\tilde\eta_s$ defined above (shaped rows) improves both metrics further. On B-160, it reaches FID $1.224$ and FDr$^5$ $10.80$, below per-feature MMC with white noise on each seed for both metrics. On L-160 with $m{=}8$, it lowers FDr$^5$ from $6.802$ to $6.722$ and FID from $1.047$ to $1.028$, on each seed. For reference, W-Flow, which follows the Sinkhorn field from scratch in latent space, reports $1.35$ (L) and $1.29$ (XL) \citep{han2026}. In a pilot with Drifting models in latent space (one run of $30$k updates), adding the hard Minimize step lowered the best FID from $7.36$ to $6.30$ (\cref{app:imagenet}). Training curves (\cref{fig:imagenet}) and ablations are in \cref{app:imagenet}.

%% file: sections/experiments_rl.tex
\providecommand{\RLtbd}{\textcolor{red}{\textit{tbd}}}
\providecommand{\clip}[1]{\lfloor #1\rceil}

\subsection{Offline reinforcement learning}\label{sec:exp-rl}

We now consider an offline reinforcement learning application to demonstrate the broad applicability of our deep generative modeling procedure. Recent works have shown the benefit of learning a stochastic policy from deep generative models: Demonstration datasets containing play or navigation data of a reference policy might contain several ways of acting in the same state. A Gaussian policy fitted by regression averages this multimodality and outputs actions that the data never took. Generative models have therefore become a policy class of choice \citep{fujimoto2019off,chen2023offline,hansenestruch2023idql}, with diffusion \citep{wang2023diffusion}, consistency \citep{ding2024consistency} and flow models \citep{park2025fql,zhou2026reinforcement}. Moreover, the latency induced by the policy computation must also be constrained to achieve real-time control, making one-step generative maps particularly appealing in this context. We show in this section that our Majorization-Minimization scheme on one-step maps can be readily applied for efficient behavioral cloning and offline policy reinforcement.

\subsubsection{Generative models as policies}\label{sec:rl-context}

In offline reinforcement learning (RL), a policy is learned from a fixed dataset $\mathcal D=\{(s,a,r,s')\}$ collected from an unknown behavior policy $\pi_b$, without interacting with the environment \citep{levine2020offline}. A critic $Q_\phi$ is fitted by temporal-difference (TD) regression, and the policy must climb $Q_\phi$ while staying on the support of $\pi_b$, where the critic has been fitted. A principled target is the KL-regularized improvement of the behavior policy \citep{peng2019advantage,abdolmaleki2018maximum}:
\begin{equation}\label{eq:rl-target}
\pi^\star_\beta(a\mid s)=\frac{\pi_b(a\mid s)\,e^{A(s,a)/\beta}}{Z_\beta(s)}
=\argmax_{\pi(\cdot\mid s)}\ \E_{a\sim\pi}\big[A(s,a)\big]-\beta\,\KL\big(\pi(\cdot\mid s)\,\big\|\,\pi_b(\cdot\mid s)\big),
\qquad A=Q_\phi-V.
\end{equation}

A generative model serves two purposes in \eqref{eq:rl-target}. \emph{(a) A model of $\pi_b$.} The dataset holds a single action per state, so drawing candidate actions at a given state requires a conditional model fitted by behavior cloning (BC). \emph{(b) A policy class for $\pi^\star_\beta$.} Fitting a generator to a law known only through samples needs a distributional loss: regressing $T_\theta(s,z)$ onto random samples of a multimodal law returns their mean. With iterative samplers, both are costly. Flow Q-learning \citep[FQL,][]{park2025fql}, a strong recent baseline on OGBench \citep{park2025ogbench}, trains a 10-step BC flow and distills it into a one-step policy that also climbs the critic. Advantage guidance \citep[AG,][]{zhou2026reinforcement} trains a flow conditioned on the advantage and steers it towards high advantage by guidance, at the price of 10 integration steps of two networks per action at test time. MMC fits one-step generators to laws known by samples (\cref{sec:debiased}), and we use it for both purposes: to clone the behavior policy (\cref{sec:rl-bc}) and to fit the policy to the advantage-tilted target (\cref{sec:rl-tilt}), with no iterative sampler at training or test time (\cref{tab:rl-positioning}).

\subsubsection{Behavior cloning with conditional couplings}\label{sec:rl-bc}

We start by learning a behavior model as a one-step conditional generator $a=T_b(s,z)$, $z\sim \mu_0=\mathcal N(0,I)$, fitted to the state--action pairs of $\mathcal D$ by the debiased step \eqref{eq:debiased}. In this case, the coupling is conditioned on the state: an output at state $s_i$ should be matched to actions taken at $s_i$ or at similar states. Each atom $x_i=T_b(s_i,z_i)$ of a block of $n$ atoms brings $m$ partner transitions, its own and $m-1$ transitions at states drawn among the 16 nearest states from other episodes. On the $nm$ partners of the block, the cost charges a price $\lambda$ for borrowing the action of another state:
\begin{equation}\label{eq:rlcost}
c\big((s_i,x_i),(s_j,u_j)\big)=\norm{\clip{x_i}-u_j}^2+\lambda\,\frac{\norm{e(s_i)-e(s_j)}^2}{d_{\rm nn}},
\end{equation}
where $\clip{x}=\mathrm{clip}(x,-1,1)$ is the executed action, $e$ standardizes states and $d_{\rm nn}$ is the mean nearest-neighbor state distance in the block. Two exact capacity-$m$ plans are computed with this cost on the same partner states: $\sigma$ assigns the data actions $u_j=a_j$ to the atoms, and $\sigma'$ assigns fresh model samples $u_j=\clip{x'_j}$, $x'_j=T_b(s_j,z'_j)$. With the mean partners $\bar y_i=\frac1m\sum_{j\in\sigma(i)}a_j$ and $\bar r_i=\frac1m\sum_{j\in\sigma'(i)}\clip{x'_j}$, the BC loss is
\begin{equation}\label{eq:rl-bc}
L_b=\frac1n\sum_{i=1}^n\Big[\norm{x_i-\bar y_i}^2-\norm{x_i-\sg\bar r_i}^2+\norm{(|x_i|-1)_+}^2\Big],
\end{equation}
which has the gradient of \eqref{eq:debiased} for the squared cost, plus a penalty that keeps the outputs in the action box. Assume that $T_b(s,\cdot)_\#\mu_0=\pi_b(\cdot\mid s)$ at every state, that the data actions and the model samples at the partner states have the same joint law given the anchors (for instance, partner transitions drawn independently given their states), and that the raw outputs lie in the action box, so that the penalty is inactive. Then the two partner arrays are exchangeable and $\E[\nabla L_b]=0$ for every $\lambda$ and $m$ (\cref{prop:debias}): $\lambda$ decides which states share partners, but not where the expected gradient vanishes. For small $\lambda$, neighboring states share their actions, so each state sees several actions and $T_b(s,\cdot)$ learns their spread; as $\lambda$ grows, the assignment is decided by the states alone and the actions enter only through the means of the partner groups. $T_b$ never sees a reward: it is trained once per dataset, frozen, and shared by all seeds and by the five tasks of a dataset.

\subsubsection{Advantage tilting with per-state couplings}\label{sec:rl-tilt}

We then learn the advantage-tilted policy of \eqref{eq:rl-target} as a second one-step generator $a=T_\theta(s,z)$ fitted state by state, again by the debiased step, to a particle approximation of $\pi^\star_\beta$ built from the proposals and the critic.

\paragraph{Particle target.} At each state $s$ of a batch, the candidates are the dataset action $a^0$ and $K$ proposals $a^k=\clip{T_b(s,\varepsilon^k)}$, $\varepsilon^{1:K}\sim \mu_0$. They are scored pessimistically with the two target critics, $q^k=\min_{l=1,2}\bar Q_{\phi_l}(s,a^k)$, standardized at the state, and tilted:
\begin{equation}\label{eq:rl-weights}
\tilde A^k=\frac{q^k-\bar q(s)}{\big(\widehat{\mathrm{Var}}_k[q^k]+\delta\big)^{1/2}},\qquad
w^k=\frac{\exp(\tilde A^k/\beta)}{\sum_{l=0}^{K}\exp(\tilde A^l/\beta)},\qquad k=0,\dots,K,
\end{equation}
where the mean score $\bar q(s)$ plays the role of $V(s)$. Systematic resampling then draws $m$ equally weighted targets $y_{s,1},\dots,y_{s,m}$ from the weights $w$. This procedure is sampling--importance--resampling with $\pi_b$ as proposal: the targets approximately sample (exactly as $K\to\infty$) the tilted law \eqref{eq:rl-target} at the state-adaptive temperature $\beta\omega_s$, where $\omega_s=(\widehat{\mathrm{Var}}_k[q^k]+\delta)^{1/2}$ is the stabilized spread of the scores among the candidates.

\paragraph{Per-state coupling.} At each state, $m$ atoms $x_{s,i}=T_\theta(s,z_{s,i})$ are assigned to the $m$ targets (plan $\sigma_s$) and to $m$ independent policy samples $x'_{s,j}$ (plan $\sigma'_s$). For $m=4$, both exact plans are found by enumerating the $4!=24$ permutations on the GPU. The actor minimizes
\begin{equation}\label{eq:rl-actor}
J(\theta)=\frac{\alpha}{Bm}\sum_{s,i}\Big[\norm{x_{s,i}-y_{s,\sigma_s(i)}}^2-\norm{x_{s,i}-\sg\clip{x'_{s,\sigma'_s(i)}}}^2+\norm{(|x_{s,i}|-1)_+}^2\Big]
-\frac{\kappa}{Bm}\sum_{s,i}Q_\phi\big(s,\clip{x_{s,i}}\big),
\end{equation}
the debiased step \eqref{eq:debiased} on the particle target, plus the deterministic policy-gradient term \citep{silver2014deterministic} of FQL's actor loss, with $Q_\phi$ the mean of the two critics. The critic is trained as in FQL, by TD on the policy's next action, with the clipped double-$Q$ target (\cref{app:rl}). At test time, an action costs a single call $\clip{T_\theta(s,z)}$. As in \cref{sec:rl-bc}, the matching terms vanish in expectation at the tilted law under ideal sampling. Take a fixed critic, an exact $T_b$, $\kappa=0$ and $m$ targets drawn independently from $\pi^\star_{\beta\omega_s}(\cdot\mid s)$ (the limit $K\to\infty$ of independent resampling). If $T_\theta(s,\cdot)_\#\mu_0=\pi^\star_{\beta\omega_s}(\cdot\mid s)$, the targets and the policy's own samples are i.i.d.\ with the same law at every state, and the expected gradient vanishes (\cref{prop:debias}). The tilted law is then a zero of the expected update, obtained from two MMC fits, without a flow, a gradient of $Q_\phi$ or test-time guidance; we do not show that it is the only one or that training converges to it. Systematic resampling from a common candidate pool draws dependent targets, and $\kappa>0$, which we use, adds FQL's policy-gradient term, which moves the actor even where the matching terms cancel.

\begin{table}[!ht]
\centering\small\setlength{\tabcolsep}{6pt}
\renewcommand{\arraystretch}{1.15}
\newcommand{\featrule}{\arrayrulecolor{black!25}\midrule\arrayrulecolor{black}}
\begin{tabularx}{\textwidth}{@{}>{\raggedright}p{0.2\textwidth}>{\raggedright}X>{\raggedright}X>{\raggedright\arraybackslash}X@{}}
\toprule
 & \textbf{FQL}\newline{\footnotesize\citep{park2025fql}} & \textbf{AG}\newline{\footnotesize\citep{zhou2026reinforcement}} & \textbf{MMC}\newline{\footnotesize (this work)}\\
\midrule
\textbf{Model of $\boldsymbol{\pi_b}$} & 10-step BC flow & 10-step BC flow & one-step $T_b$, fitted by MMC (\cref{sec:rl-bc})\\
\featrule
\textbf{Policy improvement} & policy gradient on $Q_\phi$ & advantage-conditioned flow $+$ guidance & tilted particle target \eqref{eq:rl-target} $+$ policy gradient\\
\featrule
\textbf{Policy fit} & regression onto the flow at the same noise & flow matching & per-state MMC (\cref{sec:rl-tilt})\\
\featrule
\textbf{Iterative sampler} {\footnotesize(training\,/\,test)} & yes\,/\,no & yes\,/\,yes & no\,/\,no \\
\bottomrule
\end{tabularx}
\caption{Methodological differences for the three considered generative modeling approaches for offline RL policy.}
\label{tab:rl-positioning}
\end{table}

\subsubsection{Experimental setup}\label{sec:rl-setup}

\paragraph{Benchmark and protocol.} We use the state-based single-task OGBench environments \citep{park2025ogbench} on four datasets, \texttt{cube-single-play}, \texttt{scene-play}, \texttt{puzzle-3x3-play} and \texttt{antmaze-large-navigate}. Each holds about $10^6$ transitions of task-agnostic play or navigation and comes with five evaluation tasks, which share the data but differ in goal and reward. We consider two settings of the action and reward interface: single actions with OGBench's default reward, and the setting of AG \citep{zhou2026reinforcement}, in which the policy outputs open-loop chunks of 5 actions and the reward is sparse ($-1$ until the task is solved, $0$ after). The sparse reward differs from the default only on scene and puzzle, where the default counts the unsolved subtasks. Neither setting is better for every method and dataset (\cref{tab:rl-settings}): we run MMC and AG in both, and report each method in the setting with the higher mean over the five tasks of each dataset, chosen on the reported seeds. All agents, ours and the baselines, are trained for $10^6$ gradient steps with batch size 256 and evaluated every $10^5$ steps on 50 episodes. The score of a run is its success rate averaged over the evaluations at $8\cdot10^5$, $9\cdot10^5$ and $10^6$ steps.

\paragraph{MMC.} We fork the FQL implementation and keep its networks (4$\times$512 MLPs), optimizer (Adam, learning rate $3\cdot10^{-4}$), critic architecture and per-environment $\alpha$. The behavior model $T_b$ has the actor's architecture and is pre-trained for $5\cdot10^5$ steps with $n=64$, $m=4$ and $\lambda=0.01$ ($0.1$ on antmaze). The policy uses $K=7$ proposals, $\beta=1$, $m=4$ and $\kappa=1$, and the discount is $\gamma=0.995$ on the manipulation datasets and $0.99$ on antmaze. Design choices were made on seeds 0--1 of the default tasks with single actions, and we report evaluation seeds 2--4 with the online actor. Results on seeds 2--4 prompted three changes (the scene investigation and two switches to a constant learning rate), each then checked on seeds 0--1 (\cref{app:rl}); an exponential moving average of the actor (rate $10^{-4}$) scores similarly (\cref{app:rl}). In AG's setting, $T_b$ and $T_\theta$ output the 5 actions of a chunk as one vector, the critic is trained on 5-step returns, and $T_b$ is pre-trained again on chunks; all other choices are kept, without re-tuning.

\paragraph{Baselines.} \emph{FQL}: the official implementation with its published hyperparameters, at our discount (the only change; seeds 0--2), with single actions and the default reward. At its published $\gamma=0.99$, the return-optimal policy on puzzle task 4 stops at 8 of 9 lights, and FQL scores $13.8\%$ there instead of $76.9\%$ (\cref{app:rl}). \emph{AG}: the official implementation with the hyperparameters of its OGBench experiments, run in both settings with our discount, $10^6$ steps and our evaluation (seeds 0--4). We fixed its guidance weight before the runs to the published value per dataset (1 on cube and scene, 2.5 on puzzle, and 1 on antmaze, for which none is published). Each AG evaluation also scores eight guidance weights; their per-task maximum, selected on the reported seeds, is shown as an optimistic reference.

\subsubsection{Results}\label{sec:rl-results}

\begin{figure}[t]
\centering
\includegraphics[width=\textwidth]{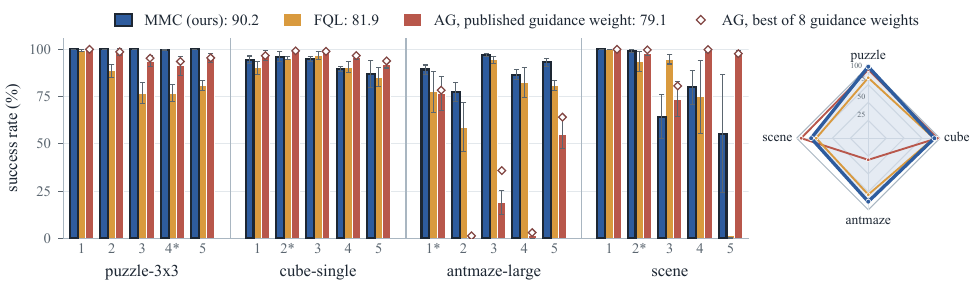}
\caption{Success rate on the 20 OGBench tasks (mean${\pm}$std over seeds; default task of each dataset marked $^\ast$), each method in its better setting per dataset (action chunking and reward), selected on each method's reported seeds (\cref{tab:rl-settings}); FQL is run with single actions only. AG use the official configuration at its published guidance weight, diamonds: best of the eight logged guidance weights per task, selected on the same seeds. Right: mean success rate on each dataset, the average over its five tasks. Legend: average over the 20 tasks.}
\label{fig:rl-bars}
\end{figure}

\paragraph{MMC against FQL and AG.} We report two fixed protocols. With single actions and the default reward, MMC reaches a success rate of $87.9\%$ over the 20 tasks, against $81.9\%$ for FQL and $44.1\%$ for AG, which was not designed for this setting. With chunks of five actions and the sparse reward of AG, AG leads, with $76.8\%$ against $68.2\%$ for MMC (\cref{tab:rl-settings}). The critics also differ: MMC takes the minimum of the two target critics in the TD target on every dataset, FQL only on antmaze (\cref{app:rl}). Attributing the single-action gain to per-state matching would therefore require a comparison with a matched critic. With each method in its better setting per dataset (FQL in the single-action setting only), MMC reaches $90.2\%$, against $81.9\%$ for FQL and $79.1\%$ for AG ($81.5\%$ with its best guidance weight per task; \cref{fig:rl-bars}), and $96.1\%$ on the four default tasks, against $85.8\%$ and $91.3\%$. MMC leads on puzzle ($100.0$, vs.\ $84.5$ for FQL and $95.8$ for AG) and on antmaze ($88.7$ vs.\ $78.8$ and $30.2$). AG leads on cube ($96.5$, vs.\ $92.4$ for MMC and $91.6$ for FQL) and on scene ($93.7$ vs.\ $79.8$ and $72.7$), where MMC is behind on tasks 3--5 ($64.4$, $80.0$ and $55.3$, against $73.7$, $99.2$ and $97.7$ for AG). The setting matters for both methods (\cref{tab:rl-settings}). AG's setting lifts AG from $79.8$ to $96.5$ on cube, from $50.1$ to $93.7$ on scene and from $16.2$ to $95.8$ on puzzle. For MMC, it solves scene task 5 ($0.2\to55.3$) and reaches $100\%$ on puzzle, but costs $13.6$ points on cube and fails on antmaze, where action chunks also hurt AG ($30.2\to21.2$).

%% file: sections/conclusion.tex
\section{Conclusion}\label{sec:conclusion}

We cast the iterative refinement of generative couplings as a Majorization--Minimization, or Bregman proximal-point, scheme on a concave learnability functional over couplings with a fixed source marginal. The regression is the Majorize step, and the admissibility term $G$ determines the Minimize step: no correction (rectified flow), an explicit step along the field of a marginal discrepancy (drifting models and GANs), or the exact projection onto the admissible couplings, which is optimal transport between the model output and the data. With squared loss, this projection makes the scheme alternating minimization for Wasserstein fitting of the generator. The distance between the output and the data decreases whenever the refit does not increase its loss, and at a fixed point for the selected fit its square equals the learnability of the fixed point. The smallest frozen-model gap over the first $K$ iterations decays as $O(1/K)$, up to the accumulated errors of inexact steps.

At finite batch size, fresh assignments floor the regression at the conditional variance of the averaged plan, and the fitted outputs are more concentrated than the data. Flow maps tolerate this floor. For one-step maps, a repulsion from independent model samples removes the resulting bias: the expected training gradient of the debiased step vanishes at the target for every batch size and tends to that of the projection as the batch grows. With one partner per output, it follows the gradient of a debiased transport discrepancy, which, however, can vanish at laws other than the target at finite batch size. Empirically, flow-map MMC matches or improves on OT-CFM in time-series generation, the debiased step lowers the one-step FID of released Priming checkpoints on ImageNet $256\times256$ to $1.03$, and conditional couplings fitted by the debiased step give one-step offline-RL policies that need no flow teacher.

The scheme also admits terms that act on the coupling rather than on its marginal; a transport cost, for instance, makes the Brenier coupling the unique global minimizer when the model can realize it (\cref{prop:select}), although the iteration can stop at other fixed points. Several questions remain open: instances of such terms (label, symmetry or causality constraints, entropic plans; \cref{rem:beyond}) and their effect in practice; a quantitative account of the debiased step at finite batch size in high dimension, of its spurious zeros, and of its stability with several partners per output; as well as scaling the Minimize step beyond mini-batch assignment

%% file: sections/appendix.tex
\makeatletter
\newcommand{\appendixpart}[2]{%
  \par\addvspace{1.2em}%
  \phantomsection\addcontentsline{toc}{part}{#1\quad #2}%
  \noindent{\normalfont\Large\bfseries\color{labink}#1\quad #2}\par
  \nobreak\vspace{0.4em}{\color{labhair}\hrule height 0.8pt}\nobreak\vspace{1em}\@afterheading}
\newcommand{\appendixtocstart}{\setcounter{tocdepth}{2}}
\newcommand{\appendixcontents}{%
  \addtocontents{toc}{\protect\appendixtocstart}%
  \edef\appendix@tocdepth{\the\c@tocdepth}%
  {\noindent\normalfont\Large\bfseries\color{labink}Contents\par}\vspace{0.6em}%
  \IfFileExists{\jobname.toc}{}{\noindent\textit{The contents of the appendix appear after a second LaTeX run.}\par}%
  \begingroup
  \setcounter{tocdepth}{-3}%
  \renewcommand*\l@part[2]{\addpenalty{-\@highpenalty}\addvspace{1.4em}%
    {\noindent\normalfont\large\bfseries\color{labink}##1\hfill##2\par}\nobreak\vspace{0.3em}}%
  \renewcommand*\l@section[2]{\addpenalty{\@secpenalty}\addvspace{0.5em}%
    {\bfseries\@dottedtocline{1}{0em}{1.8em}{##1}{##2}}}%
  \@starttoc{toc}%
  \endgroup
  \setcounter{tocdepth}{\appendix@tocdepth}}
\makeatother

\appendixcontents
\clearpage

\appendixpart{Part I}{Theory}

\section{Continuous-time motivation and the soft-to-hard limit}\label{app:flow}

This section is formal (Otto calculus); it motivates the discrete scheme but is not used in its analysis. A natural way to minimize \eqref{eq:energy} would be to discretize its gradient flow for the distance $D$ by the \emph{minimizing-movement} (JKO) scheme $\pi^{k+1}\in\argmin_\pi\{\cE(\pi)+\frac{1}{2\tau}D^2(\pi,\pi^k)\}$ \citep{jordan1998variational,ambrosio2008gradient}. Each step of this scheme is a nonconvex problem, however, since $F$ is concave. Instead, we linearize $F$ at the current model, which turns each step into a convex problem and gives a majorization--minimization scheme. By \cref{prop:F}(iii), $c_{\theta^\ast(\pi)}$ is a supergradient of $F$ at $\pi$, and the fiberwise structure of $D$ makes $\nabla_x c_{\theta^\ast(\pi)}$ the corresponding velocity in each fiber.

\begin{proposition}[Penalized gradient flow, formal]\label{prop:penalflow}
The $D$-gradient flow of $\cE=F+G$ is the fiberwise transport
\begin{equation}\label{eq:penalflow}
\partial_t\kappa_{z,t}+\nabla_x\cdot\big(\kappa_{z,t}\,u_{z,t}\big)=0\quad \mu_0\text{-a.s.},\qquad
u_{z,t}=-\nabla_x\big[c_{\theta^\ast(\pi_t)}(z,\cdot)+\xi_t\big],
\end{equation}
where the potential $\xi_t:\cX\to\R$ is common to all fibers and is determined by $G$:
\begin{itemize}
\item \emph{Soft}, $G=\Psi(\nu)$: $\xi_t=\frac{\delta\Psi}{\delta\nu}(\nu_t)$. The target marginal reaches $\mu_1$ only asymptotically.
\item \emph{Hard}, $G=\iota_{\Cpl}$: $\xi_t$ is the Lagrange multiplier of the constraint $\nu_t=\mu_1$, determined up to a constant by $\nabla_x\cdot\big(\int\kappa_{z,t}\,\nabla_x(c_{\theta^\ast(\pi_t)}+\xi_t)\dd \mu_0(z)\big)=0$, i.e.\ $\partial_t\nu_t=0$.
\end{itemize}
In both cases the source marginal is preserved, since no mass moves across fibers.
\end{proposition}

\begin{figure}[h]
\centering
\includegraphics[width=0.9\textwidth]{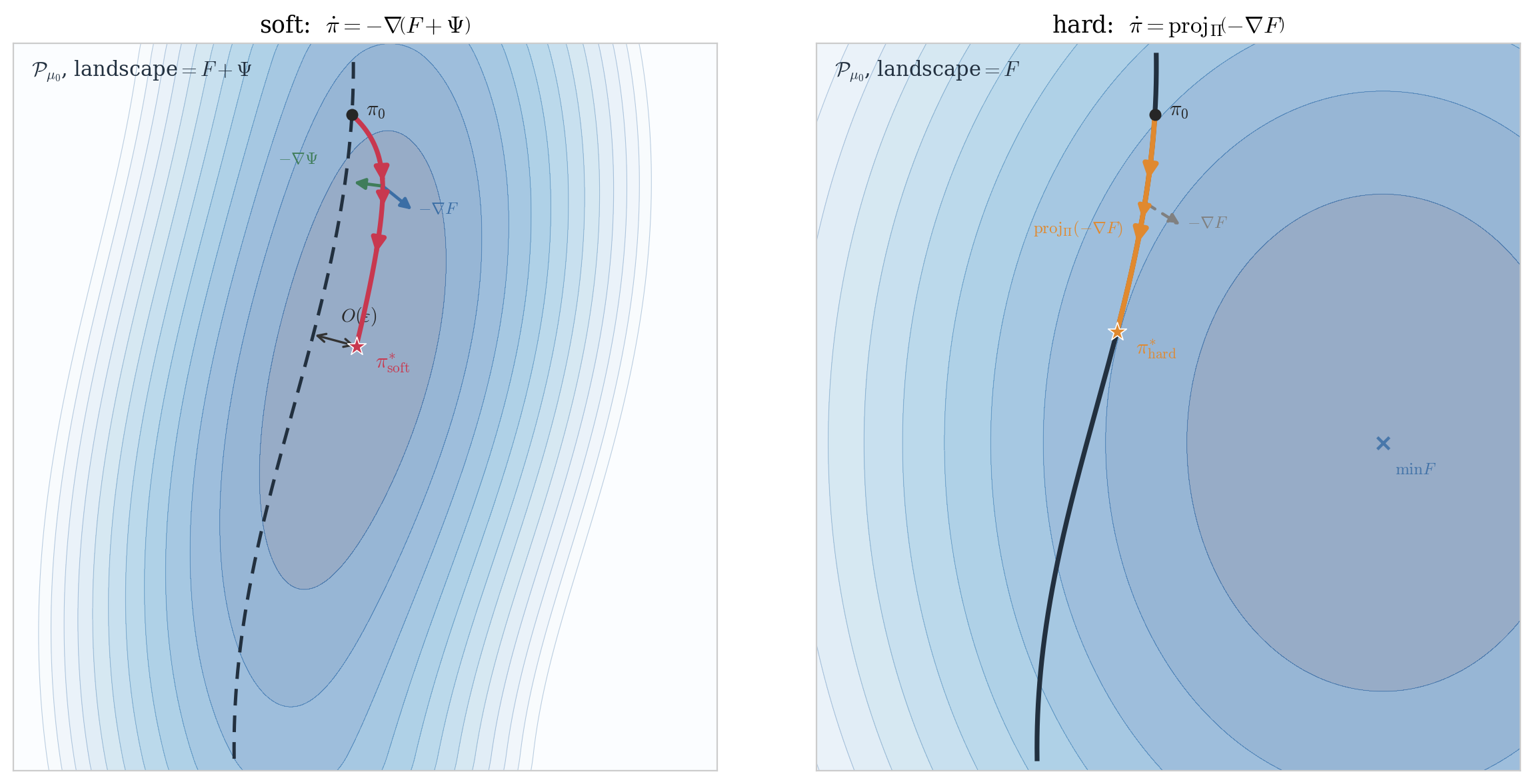}
\caption{The two penalized gradient flows of \eqref{eq:penalflow}. In the hard case (right), the coupling flows within $\Cpl$; in the soft case (left), an additional potential $\Psi$ pulls the marginal towards $\mu_1$, which can leave a marginal error at the fixed point (\cref{prop:soft2hard}).}
\label{fig:gradflow}
\end{figure}

\begin{proposition}[Force balance for a quadratic marginal penalty, formal]\label{prop:soft2hard}
Let the soft term of \eqref{eq:penalflow} be $G(\pi)=\Psi_\varepsilon(\nu_\pi)$ with $\Psi_\varepsilon=\frac1{2\varepsilon}\Wtwo^2(\cdot,\mu_1)$, so that $\xi_t=\varepsilon^{-1}\varphi_t$, where $\varphi_t$ is a Kantorovich potential from $\nu_t$ to $\mu_1$ with optimal map $\Id-\nabla\varphi_t$. At a deterministic stationary point $\pi^\ast=(\Id,T)_\#\mu_0$ of \eqref{eq:penalflow} with $\nu^\ast=T_\#\mu_0\ll\Leb$, stationarity $u_z(T(z))=0$ gives $\nabla\varphi^\ast(T(z))=-\varepsilon\nabla_xc_{\theta^\ast}(z,T(z))$, hence
\[
\Wtwo(\nu^\ast,\mu_1)=\norm{\nabla\varphi^\ast}_{L^2(\nu^\ast)}=\varepsilon\,\Big(\int\norm{\nabla_xc_{\theta^\ast}(z,T(z))}^2\dd \mu_0(z)\Big)^{1/2}.
\]
The marginal error of the soft scheme is thus $\varepsilon$ times the residual regression force at the fixed point. It vanishes when the model exactly reproduces its coupling (for the $\ell_2$ cost, $\nabla_xc_{\theta^\ast}(z,T(z))=2(T(z)-T_{\theta^\ast}(z))$), even at finite stiffness, and as $\varepsilon\to0$ provided the residual force is $o(1/\varepsilon)$, e.g.\ bounded uniformly in $\varepsilon$. Here $\nu^\ast$ is the target marginal of the coupling; the model output $\nu_{\theta^\ast}=(T_{\theta^\ast})_\#\mu_0$ differs from it by the fit residual, $\Wtwo(\nu_{\theta^\ast},\nu^\ast)\le\inner{c_{\theta^\ast}}{\pi^\ast}^{1/2}$ for the $\ell_2$ cost, so $\Wtwo(\nu_{\theta^\ast},\mu_1)\le F(\pi^\ast)^{1/2}+\Wtwo(\nu^\ast,\mu_1)$ when $\theta^\ast\in M(\pi^\ast)$. For the hard constraint, $\nu^\ast=\mu_1$ and the first term alone remains (\cref{prop:marginal-descent}(iii)). The force balance above is specific to the quadratic Wasserstein penalty; it does not describe the plateaus of MMD or Sinkhorn penalties estimated on batches.
\end{proposition}

\section{The soft branch: drifting models and GANs}\label{app:soft}

We take $G(\pi)=2\tau\Psi(\nu_\pi)$ in the Minimize step \eqref{eq:prox}, with $\Psi$ convex and minimized at $\mu_1$, and write $\nu_k:=(T_{\theta^k})_\#\mu_0$. Let $\psi_k:=\frac{\delta\Psi}{\delta\nu}(\nu_k)$.

\begin{proposition}[Soft Minimize step $=$ JKO step on the output]\label{prop:soft}
(i) $\pi^{k+1}$ minimizes $Q_k$ if and only if its target marginal satisfies
\[
\nu_{\pi^{k+1}}\in\argmin_{\nu\in\cP_2(\cX)}\Big\{\tfrac{1}{2\tau}\Wtwo^2(\nu,\nu_k)+\Psi(\nu)\Big\},
\]
a JKO step of $\Psi$ from the model output, and $\pi^{k+1}$ minimizes $D(\cdot,\piTk)$ over $\Pi(\mu_0,\nu_{\pi^{k+1}})$.
(ii) Replace this JKO step by its explicit Euler step $\nu'=(\Id-\tau\nabla\psi_k)_\#\nu_k$. If $x\mapsto\frac12\norm{x}^2-\tau\psi_k(x)$ is convex, the coupling $\pi'=(\Id,T_{\theta^k}-\tau\nabla\psi_k\circ T_{\theta^k})_\#\mu_0$ minimizes $D(\cdot,\piTk)$ over $\Pi(\mu_0,\nu')$, and the next Majorize step is the drifting objective
\begin{equation}\label{eq:drifting}
\min_{\theta}\ \E_{z\sim \mu_0}\Big\lVert T_\theta(z)-\sg\big(T_{\theta^k}(z)+\tau V_k(T_{\theta^k}(z))\big)\Big\rVert^2,
\end{equation}
with $V_k:=-\nabla\psi_k$.
\end{proposition}
\begin{proof}
(i) For a fixed target marginal $\nu$, \cref{lem:lift} gives $\min_{\Pi(\mu_0,\nu)}D^2(\cdot,\piTk)=\Wtwo^2(\nu_k,\nu)$, so minimizing $Q_k$ amounts to minimizing $\Wtwo^2(\nu_k,\nu)+2\tau\Psi(\nu)$ over $\nu$, then lifting. (ii) $\Id-\tau\nabla\psi_k$ is the gradient of a convex function, so the plan $(\Id,\Id-\tau\nabla\psi_k)_\#\nu_k$ is optimal \citep{villani2009optimal}; lifting it through \cref{lem:lift} gives $\pi'$.
\end{proof}

\noindent The stop-gradient is therefore the frozen Majorize anchor $\theta^k$, and the drift field is the negative Wasserstein gradient of the marginal penalty: a squared MMD yields the kernel mean-shift field, and the KL divergence yields the score difference $\nabla\log(\mu_1/\nu_k)$. Unlike the hard constraint, a soft step does not enforce $\nu=\mu_1$ at each iteration; for the soft term $G=\frac{1}{2\varepsilon}\Wtwo^2(\nu_\pi,\mu_1)$ of the flow in \cref{prop:soft2hard} (that is, $2\tau\Psi$ with $\Psi=\frac1{4\tau\varepsilon}\Wtwo^2(\cdot,\mu_1)$ in the notation of this section), the marginal error at a fixed point equals $\varepsilon$ times the residual regression force, which vanishes when the model fits its coupling exactly (\cref{prop:soft2hard}). The implicit and explicit steps also differ: for $\Psi=\frac12\Wtwo^2(\cdot,\mu_1)$, the JKO step of (i) moves the output a fraction $\tau/(1+\tau)$ of the way along the optimal displacement, while the explicit step of (ii) with $\tau=1$ moves it all the way.

\paragraph{Adversarial critics.} If $\Psi(\nu)=\sup_{\phi}\{\E_{\mu_1}[f_\phi]-\E_{\nu}[f_\phi]\}$ is an integral probability metric (e.g.\ $W_1$ over 1-Lipschitz critics), $\Psi$ is convex as a supremum of linear functionals, and by the envelope theorem $\psi_k=-f_{\phi^\ast_k}$ for an optimal critic $\phi^\ast_k$ at $\nu_k$, so $V_k=\nabla f_{\phi^\ast_k}$. One gradient step of size $\eta$ on \eqref{eq:drifting}, warm-started at $\theta^k$, has gradient
\[
-2\tau\,\E_{z\sim \mu_0}\big[J_{\theta^k}(z)^{\!\top}\nabla f_{\phi^\ast_k}(T_{\theta^k}(z))\big]=-2\tau\,\nabla_\theta\,\E_{z\sim \mu_0}\big[f_{\phi^\ast_k}(T_\theta(z))\big]\Big|_{\theta=\theta^k},
\]
with $J_\theta$ the Jacobian of $T_\theta$ in $\theta$. This is one generator step of size $2\eta\tau$ on the WGAN loss $-\E_z[f_\phi(T_\theta(z))]$. Alternating critic and generator updates is therefore the soft branch with a learned estimate of $\psi_k$ and a Majorize step truncated to one gradient step. Whether such a step under-relaxes the projection depends on the separate conditions of \cref{thm:warmstart}. The identity holds step by step only, since the critic changes between generator steps, and assumes an optimal critic. Other GAN losses correspond to other divergences; the non-saturating loss, for instance, approximately minimizes a particular $f$-divergence \citep{shannon2020nonsaturating}. We state the identity for integral probability metrics only.

\paragraph{Debiased discrepancies, from MMD to optimal transport.}\label{app:sinkhorn} The debiased step \eqref{eq:debiased} shares the structure of every debiased discrepancy: an attraction to the data minus a repulsion from the model's own samples. With the product coupling,
\[
\E_{\nu\otimes \mu_1}c-\tfrac12\E_{\nu\otimes\nu}c-\tfrac12\E_{\mu_1\otimes \mu_1}c=\tfrac12\mathrm{MMD}^2_{-c}(\nu,\mu_1)
\]
is a squared MMD for the kernel $-c$ \citep{gretton2012kernel}. The attraction alone is linear in the output law $\nu$, hence minimized by a Dirac mass, and the quadratic repulsion turns it into a discrepancy. This discrepancy is a divergence when $-c$ is a characteristic conditionally positive definite kernel, e.g.\ the energy distance for $c=\norm{x-y}$; for the squared $\ell_2$ cost, it only compares means. Entropic regularization connects this kernel regime to optimal transport. The Sinkhorn divergence
\[
S_\epsilon(\nu,\mu_1)=\OT_\epsilon(\nu,\mu_1)-\tfrac12\OT_\epsilon(\nu,\nu)-\tfrac12\OT_\epsilon(\mu_1,\mu_1),
\]
where $\OT_\epsilon(q,q')$ adds $\epsilon\KL(\pi\,\|\,q\otimes q')$ to the transport cost of $\pi\in\Pi(q,q')$ \citep{genevay2018learning}, tends to $\frac12\mathrm{MMD}^2_{-c}(\nu,\mu_1)$ as $\epsilon\to\infty$ and to $\OT_c(\nu,\mu_1)$ as $\epsilon\to0$ \citep{feydy2019interpolating}. For a quadratic cost, its Wasserstein gradient flow moves each output $x$ along
\[
T^\epsilon_{\nu,\mu_1}(x)-T^\epsilon_{\nu,\nu}(x),\qquad T^\epsilon_{q,q'}(x):=\E_{\pi^\epsilon_{q,q'}}[y\mid x],
\]
where $\pi^\epsilon_{q,q'}$ is the entropic plan: the barycenter of its entropic partners among the data minus that of its entropic partners among the outputs \citep{feydy2019interpolating,han2026}. The temperature sets the reach of these partners: the entropic plan weights each partner $y$ of $x$ by the Gibbs kernel $e^{-c(x,y)/\epsilon}$, rescaled by Sinkhorn iterations so that both marginals are respected. For large $\epsilon$, the weights flatten and every output is attracted to all the data and repelled from all the outputs, as with the product coupling. At intermediate $\epsilon$, they define a local kernel mean shift normalized by rows and columns, close to the kernel fields of drifting models. As $\epsilon\to0$, they concentrate on the optimal transport plan, which pairs every output with its own share of the data. W-Flow \citep{han2026} follows this field at a fixed $\epsilon$, with an independent batch of outputs for the self-transport. Drifting \citep{deng2026drifting} normalizes a similar kernel by rows and columns, which \citet{gretton2026} analyze as a proxy of the Sinkhorn field, and the anti-symmetry of its field plays the role of \cref{prop:debias}(i). \Cref{eq:debiased} is the $\epsilon\to0$ end of this family: the entropic plans become the assignments $\sigma$ and $\sigma'$, and the barycenters become the partner means $\bar y_i$ and $\bar x'_i$. The independent batch of outputs is essential at this end, since the hard plan from a batch to itself is the identity, for which the repulsion vanishes.

\section{Geometry of the projection}\label{app:projection}

Fiberwise displacement interpolations are constant-speed geodesics of the distance $D$ of \eqref{eq:D}. The admissible set $\Cpl$ is convex for the flat structure, but not geodesically convex for $D$, and the projection onto it is not Lipschitz. Classical contraction arguments therefore do not apply, which is why the analysis of \cref{sec:convergence} relies only on descent.

\begin{proposition}[$\Cpl$ is not geodesically convex]\label{prop:nonconvex}
$\Cpl$ is convex for the flat structure, but in general not geodesically convex in $(\Ppz,D)$.
\end{proposition}
\begin{proof}
Let $\mu_0=\mathcal U[0,1]$, $\cX=\R$, $a\ne b$, $s>0$. Let $\pi^0$ have conditionals $\mathcal N(a,s^2)$ for $z<\frac12$ and $\mathcal N(b,s^2)$ for $z\ge\frac12$, and let $\pi^1$ have them swapped. Both have target marginal $\mu_1=\frac12\mathcal N(a,s^2)+\frac12\mathcal N(b,s^2)$. The $D$-geodesic interpolates each fiber by displacement interpolation, so at $t=\frac12$ every fiber is $\mathcal N(\frac{a+b}2,s^2)$, whose marginal is not $\mu_1$.
\end{proof}

Write $\Gamma(\pi_S)$ for the projection of \cref{prop:hard} when it is unique.

\begin{proposition}[The projection is not Lipschitz]\label{prop:noncontraction}
There exist maps $S_0,S_1$ with absolutely continuous outputs such that $D(\Gamma\pi_{S_0},\Gamma\pi_{S_1})/D(\pi_{S_0},\pi_{S_1})$ is arbitrarily large.
\end{proposition}
\begin{proof}
Let $\cZ=\cX=\R$, $\mu_0=\mu_1=\mathcal N(0,1)$, and $S_0=\varepsilon\Id$, $S_1=-\varepsilon\Id$. Both outputs equal $\mathcal N(0,\varepsilon^2)$, whose Brenier map to $\mu_1$ is $u\mapsto u/\varepsilon$. Hence $\Gamma\pi_{S_0}=(\Id,\Id)_\#\mu_0$ and $\Gamma\pi_{S_1}=(\Id,-\Id)_\#\mu_0$, so $D(\pi_{S_0},\pi_{S_1})=2\varepsilon$ while $D(\Gamma\pi_{S_0},\Gamma\pi_{S_1})=2$.
\end{proof}

\begin{remark}[On stability]
The degeneration in \cref{prop:noncontraction} comes from the conditioning of the output $\nu=\mathcal N(0,\varepsilon^2)$. Any stability estimate must be stated in terms of $D(\pi_S,\pi_{S'})=\norm{S-S'}_{L^2(\mu_0)}$ and not of $\Wtwo(S_\#\mu_0,S'_\#\mu_0)$: if $S'=S\circ R$ for a $\mu_0$-preserving rearrangement $R$, the outputs coincide but the projections differ. Local Hölder stability when the densities of $\nu$ and $\mu_1$ are bounded above and below on convex domains can be expected from quantitative stability of OT maps \citep{delalande2023quantitative}; we do not use it.
\end{remark}

\section{Warm starting as under-relaxation}\label{app:warmstart}

Implementations warm-start the regression at $\theta^k$ and stop after $J$ steps, so they do not jump to the projection. We now quantify this effect. Let $T_k:=T_{\theta^k}$, assume $\nu_k\ll\Leb$, and let $T_k^+:=\nabla\varphi_k\circ T_k$ be the projection target of \cref{prop:hard}(ii), with $T^+_k\ne T_k$. All norms are in $L^2(\mu_0)$. Decompose the update along the direction of the projection:
\begin{equation}\label{eq:underrelax}
T_{k+1}=\underbrace{(1-\alpha_k)T_k+\alpha_kT^+_k}_{S_k}+w_k,\qquad w_k\perp T^+_k-T_k .
\end{equation}

\begin{theorem}[Warm start as under-relaxed projection]\label{thm:warmstart}
\begin{enumerate}[(i)]
\item If the update decreases the regression residual, i.e.\ $\norm{T_{k+1}-T^+_k}<\norm{T_k-T^+_k}$, then $0<\alpha_k<2$. Values in $(1,2)$ overshoot the projection, so residual decrease alone does not give under-relaxation.
\item For $\alpha_k\in(0,1)$, $S_k$ is the damped proximal step
\[
S_k=\argmin_S\Big\{D^2(\pi_S,\pi_{T_k^+})+\tfrac{1}{2\tau_k}D^2(\pi_S,\pi_{T_k})\Big\},
\]
with $\tau_k=\frac{\alpha_k}{2(1-\alpha_k)}$.
\item For $\alpha_k\in(0,1]$, the marginal error contracts up to the transverse residual, and the displacement splits orthogonally:
\begin{align*}
\Wtwo(\nu_{k+1},\mu_1)&\le(1-\alpha_k)\Wtwo(\nu_k,\mu_1)+\norm{w_k},\\
D^2(\pi_{T_{k+1}},\pi_{T_k})&=\alpha_k^2\,\Wtwo^2(\nu_k,\mu_1)+\norm{w_k}^2.
\end{align*}
Consequently, if $\alpha_k\ge\underline\alpha>0$ and $\norm{w_k}\le\bar w$ for all $k$, then $\limsup_k\Wtwo(\nu_k,\mu_1)\le\bar w/\underline\alpha$. In particular, $\Wtwo(\nu_k,\mu_1)\le(1-\underline\alpha)^k\Wtwo(\nu_0,\mu_1)$ when $w_k\equiv0$.
\end{enumerate}
\end{theorem}
\begin{proof}
All norms are in $L^2(\mu_0)$; let $d_k:=T^+_k-T_k\neq0$ and $\Delta_k:=T_{k+1}-T_k=\alpha_kd_k+w_k$.
(i) Expanding $\norm{T_{k+1}-T^+_k}^2=\norm{d_k}^2-2\inner{\Delta_k}{d_k}+\norm{\Delta_k}^2$, residual decrease gives $\inner{\Delta_k}{d_k}>\frac12\norm{\Delta_k}^2\ge\frac12\alpha_k^2\norm{d_k}^2$, i.e.\ $\alpha_k=\inner{\Delta_k}{d_k}/\norm{d_k}^2>\frac12\alpha_k^2$, hence $0<\alpha_k<2$.
(ii) By \cref{lem:dirac}, the objective equals $\int\big(\norm{S-T^+_k}^2+\omega\norm{S-T_k}^2\big)\dd \mu_0$ with $\omega=\frac1{2\tau_k}=\frac{1-\alpha_k}{\alpha_k}$. It is minimized pointwise by $S=(T^+_k+\omega T_k)/(1+\omega)=(1-\alpha_k)T_k+\alpha_kT^+_k=S_k$.
(iii) Since $\nabla\varphi_k$ is the Brenier map from $\nu_k$ to $\mu_1$, the curve $s\mapsto[(1-s)\Id+s\nabla\varphi_k]_\#\nu_k$ is a constant-speed $\Wtwo$-geodesic, so $\tilde\nu_k:=(S_k)_\#\mu_0$ satisfies $\Wtwo(\tilde\nu_k,\mu_1)=(1-\alpha_k)\Wtwo(\nu_k,\mu_1)$. The coupling $(T_{k+1},S_k)_\#\mu_0$ gives $\Wtwo(\nu_{k+1},\tilde\nu_k)\le\norm{w_k}$, and the triangle inequality yields the contraction. Orthogonality gives $\norm{\Delta_k}^2=\alpha_k^2\norm{d_k}^2+\norm{w_k}^2$, and $\norm{d_k}^2=\int\norm{\nabla\varphi_k(u)-u}^2\dd\nu_k=\Wtwo^2(\nu_k,\mu_1)$; \cref{lem:dirac} identifies $\norm{\Delta_k}^2=D^2(\pi_{T_{k+1}},\pi_{T_k})$. Finally, $r_{k+1}\le(1-\underline\alpha)r_k+\bar w$ implies $\limsup r_k\le\bar w/\underline\alpha$.
\end{proof}

\noindent The inner budget $J$ sets $\alpha_k$: an exact fit gives $\alpha_k=1$ (undamped), and a short warm-started fit typically gives $\alpha_k<1$, although nothing in the regression guarantees it. Under-relaxation acts as a metric anchor in the sense of \cref{rem:degenerate}; we do not show that it selects a particular coupling. The transverse residual $w_k$ measures fit quality, and it is the geometric counterpart of the Majorize error $\varepsilon_k$.

\section{Complements to Sections 2 and 3}\label{app:complements}

\subsection{Fixed points and directional stationarity}\label{app:danskin}

\begin{proposition}[Directional stationarity]\label{prop:danskin}
Let $\pi^\ast\in\Cpl$, and assume that $\theta\mapsto\inner{c_\theta}{\pi}$ is finite and continuous for every $\pi\in\Cpl$ (for the $\ell_2$ cost, under the growth condition of \cref{sec:setting}). The one-sided derivative of $F$ along a feasible segment is
\begin{equation}\label{eq:danskin}
F'_+(\pi^\ast;\pi-\pi^\ast)=\min_{\theta\in M(\pi^\ast)}\inner{c_\theta}{\pi-\pi^\ast},
\end{equation}
so $\pi^\ast$ is directionally stationary for $\min_{\Cpl}F$ if and only if \eqref{eq:VI} holds for every $\theta\in M(\pi^\ast)$. When $M(\pi^\ast)=\{\theta^\ast\}$, a fixed point is therefore directionally stationary; when several models are optimal, it need not be.
\end{proposition}
\begin{proof}
Let $\pi_t:=\pi^\ast+t(\pi-\pi^\ast)$, $t\in(0,1]$. For $\theta\in M(\pi^\ast)$, \cref{prop:F}(iii) gives $F(\pi_t)\le F(\pi^\ast)+t\inner{c_\theta}{\pi-\pi^\ast}$, an upper bound on the difference quotients. Conversely, let $\theta_t\in M(\pi_t)$; then $F(\pi_t)=\inner{c_{\theta_t}}{\pi^\ast}+t\inner{c_{\theta_t}}{\pi-\pi^\ast}\ge F(\pi^\ast)+t\inner{c_{\theta_t}}{\pi-\pi^\ast}$. Along a sequence $t_n\to0$ realizing the lower limit of the quotients, compactness gives $\theta_{t_n}\to\bar\theta$ along a subsequence. Joint lower semicontinuity and $F(\pi_{t_n})\le\inner{c_{\theta^\ast}}{\pi_{t_n}}\to F(\pi^\ast)$ give $\inner{c_{\bar\theta}}{\pi^\ast}\le F(\pi^\ast)$, so $\bar\theta\in M(\pi^\ast)$, and the continuity of $\theta\mapsto\inner{c_\theta}{\pi}$ and $\theta\mapsto\inner{c_\theta}{\pi^\ast}$ gives $\liminf_n\frac1{t_n}\big(F(\pi_{t_n})-F(\pi^\ast)\big)\ge\inner{c_{\bar\theta}}{\pi-\pi^\ast}$.
\end{proof}

A fixed point for the selected majorizer can hide a descent direction. Let $\mu_0=\mu_1$ be uniform on $\{-1,1\}$, let the class contain two maps, $T\equiv0$ and $T=\Id$, and let $p$ be the probability that the coupling pairs $z$ with $x=z$. The two losses are $1$ and $4(1-p)$, so $F=\min(1,4(1-p))$, and they tie at $p=\frac34$. If the Majorize step selects $T\equiv0$ there, its loss is $1$ on every admissible coupling, every coupling minimizes it and the gap vanishes; yet $F$ decreases as $p$ increases.

\subsection{Output collapse and the lift of the projection}\label{app:collapse}

If $\mu_1\ll\Leb$ and the model collapses a set $A$ with $\mu_0(A)>0$ onto a point $u_0$, then $\nu_k(\{u_0\})\,\gamma^\ast_{u_0}\le \mu_1$, so $\gamma^\ast_{u_0}$ is absolutely continuous, hence not a Dirac mass, and the projected coupling of \cref{prop:hard}(iii) has $\Var_{\pi^{k+1}}(x\mid z)>0$ on $A$: output collapse therefore creates a variance floor for the lift of \cref{prop:hard}(iii). Other optimal lifts can avoid it: for $\mu_0=\mu_1=\mathcal U[0,1]$ and $T\equiv0$, every admissible coupling is optimal, including the deterministic one $x=z$.

\subsection{Fixed points with a transport cost}\label{app:pmid}

The proposition is about global minimizers. The scheme, a DC algorithm, can stop at other fixed points. Let $\cZ=\cX=\R$, let $\mu_0=\mu_1$ be symmetric with a density, and let the class contain the two maps $\pm\Id$. The Brenier coupling $(\Id,\Id)_\#\mu_0$ is the unique minimizer of $\cE_\lambda$. At $T_{\theta^k}=-\Id$, the cost of the Minimize step is $(1+\lambda)(z^2+x^2)+2(1-\lambda)zx$, whose integral over $\Pi(\mu_0,\mu_0)$ is minimized, for $0<\lambda<1$, by the antitone coupling $x=-z$, which the model $-\Id$ fits exactly. The coupling $(\Id,-\Id)_\#\mu_0$ is therefore a fixed point of the scheme with the transport cost.

\section{Proofs}\label{app:proofs}

\begin{proof}[Proof of \cref{prop:F}]
(i) The pairing $(\theta,\pi)\mapsto\inner{c_\theta}{\pi}$ is jointly l.s.c.: if $\theta_n\to\theta$ and $\pi_n\to\pi$ weakly, then $\delta_{\theta_n}\otimes\pi_n\to\delta_\theta\otimes\pi$ weakly on $\cZ\times\cX\times\Theta$, and the Portmanteau inequality for l.s.c.\ functions bounded below gives $\liminf_n\inner{c_{\theta_n}}{\pi_n}\ge\inner{c_\theta}{\pi}$. Hence $\theta\mapsto\inner{c_\theta}{\pi}$ attains its minimum on the compact $\Theta$. Concavity holds because $F$ is a pointwise minimum of functionals that are affine under mixtures (with values in $(-\infty,+\infty]$). For weak lower semicontinuity, let $\pi_n\to\pi$ and $\theta_n\in M(\pi_n)$; along a subsequence realizing $\liminf_nF(\pi_n)$, compactness gives $\theta_n\to\theta$, and joint lower semicontinuity gives $\liminf_nF(\pi_n)\ge\inner{c_\theta}{\pi}\ge F(\pi)$. $\Cpl$ is weakly compact, since its marginals are fixed and hence tight. (ii) is the definition of a minimum, and (iii) rewrites (ii) using $F(\pi)=\inner{c_\theta}{\pi}$, which is finite.
\end{proof}

\begin{proof}[Proof of \cref{lem:lift}]
By \cref{lem:dirac}, $D^2(\pi,\pi_T)=\int\norm{x-T(z)}^2\dd\pi=\int\norm{x-u}^2\dd\gamma(u,x)$ with $\gamma:=(T,\Id)_\#\pi$, which has marginals $\nu_T$ and $q$ when $\pi\in\Pi(\mu_0,q)$. The map $\pi\mapsto(T,\Id)_\#\pi$ is onto $\Pi(\nu_T,q)$: given $\gamma=\nu_T\otimes\gamma_u$, the coupling $\pi:=\mu_0\otimes\gamma_{T(z)}$ has source marginal $\mu_0$, target marginal $\int\gamma_{T(z)}\dd \mu_0(z)=\int\gamma_u\dd\nu_T(u)=q$, and $(T,\Id)_\#\pi=\gamma$. Hence $\inf_{\Pi(\mu_0,q)}D^2(\cdot,\pi_T)=\inf_{\Pi(\nu_T,q)}\int\norm{x-u}^2\dd\gamma=\Wtwo^2(\nu_T,q)$, the minimizers are exactly the preimages of optimal plans, and optimal plans exist.
\end{proof}

\begin{corollary}[Limit points]\label{cor:limit}
In addition to \cref{ass:A}, assume that $C$ is bounded and continuous and that $\theta\mapsto c_\theta$ is continuous for the uniform norm. If $\gamma_{k_j}\to0$ along a subsequence with $(\pi^{k_j},\theta^{k_j})\to(\bar\pi,\bar\theta)$ (weakly), exact Majorize steps, and $\bar\theta$ selected at $\bar\pi$, then $\bar\pi$ is a fixed point.
\end{corollary}
\begin{proof}
Under these assumptions, $(\theta,\pi)\mapsto\inner{c_\theta}{\pi}$ is jointly continuous and $\theta\mapsto\min_{\Cpl}\inner{c_\theta}{\cdot}$ is continuous, so the gap is continuous and vanishes at $(\bar\pi,\bar\theta)$. By Berge's maximum theorem, $M$ has a closed graph, so $\bar\theta\in M(\bar\pi)$. Conclude with \cref{thm:fixedpoint}.
\end{proof}

\section{Oracle errors of the Minimize step}\label{app:errors}

\begin{proposition}[Mini-batch error]\label{prop:mb}
Let $\hat\pi_B$ be the optimal plan between the empirical measures $\hat\mu_0^B,\hat\mu_1^B$ for a cost $c$, and $\bar\pi_B:=\E[\hat\pi_B]$. Then $\bar\pi_B\in\Cpl$, and its Minimize error is
\[
\delta^{\mathrm{MB}}_B=\E\big[\OT_c(\hat\mu_0^B,\hat\mu_1^B)\big]-\OT_c(\mu_0,\mu_1)\ \ge0.
\]
If $c$ is $L$-Lipschitz in each argument, $\delta^{\mathrm{MB}}_B\le L\,\E\big[W_1(\hat\mu_0^B,\mu_0)+W_1(\hat\mu_1^B,\mu_1)\big]\lesssim L\,B^{-1/d^\ast}$, where $d^\ast$ bounds the upper Wasserstein dimensions of the two laws, under the moment and dimension conditions of \citet{weed2019sharp}. For the $\ell_2$ cost on a ball of radius $R$, $L\lesssim R\,(1+\Lip T_\theta)$.
\end{proposition}
\begin{proof}
The marginals of $\hat\pi_B$ are $\hat\mu_0^B,\hat\mu_1^B$, whose expectations are $\mu_0,\mu_1$; by linearity, $\inner{c}{\bar\pi_B}=\E[\OT_c(\hat\mu_0^B,\hat\mu_1^B)]$. Nonnegativity follows from Jensen's inequality for the jointly convex $\OT_c$. For an $L$-Lipschitz cost, the Kantorovich potentials can be chosen $L$-Lipschitz, which gives $\abs{\OT_c(\mu,\nu)-\OT_c(\mu',\nu')}\le L(W_1(\mu,\mu')+W_1(\nu,\nu'))$.
\end{proof}

\noindent Although each $\hat\pi_B$ is a permutation, $\bar\pi_B$ is an average of permutations and is not deterministic. The regression target therefore keeps a conditional variance even when $\nu_k\ll\Leb$, which motivates persistent assignments.

\begin{proposition}[Greedy exactness under a margin]\label{prop:greedy}
Let $\hat x^{(i)}=T_{\theta^k}(z^{(i)})$ and let $\sigma^\ast$ be a permutation such that, for some $\Delta>0$ and all $i$, $j\neq\sigma^\ast(i)$ and $\ell\neq i$,
\[
\norm{\hat x^{(i)}-x^{(\sigma^\ast(i))}}+\Delta\le\min\big(\norm{\hat x^{(i)}-x^{(j)}},\ \norm{\hat x^{(\ell)}-x^{(\sigma^\ast(i))}}\big).
\]
Then $\sigma^\ast$ is the optimal assignment, and the greedy algorithm (repeatedly match the closest unmatched pair) returns it.
\end{proposition}
\begin{proof}
Each term of $\sum_i\norm{\hat x^{(i)}-x^{(\sigma(i))}}^2$ is minimized by $\sigma^\ast$, hence $\sigma^\ast$ is optimal. The globally closest pair must be a $\sigma^\ast$-pair, since otherwise the margin is violated. Removing it preserves the condition for the remaining points, and the claim follows by induction.
\end{proof}

\noindent In the worst case, greedy matching is within a factor $O(B^{\log_2 3-1})$ of optimal for metric costs \citep{reingold1981greedy}.

\begin{proposition}[Entropic error]\label{prop:entropic}
Let $P_\epsilon$ minimize $\inner{c}{P}+\epsilon\KL(P\,\|\,\hat\nu_B\otimes\hat\mu_1^B)$ over $\Pi(\hat\nu_B,\hat\mu_1^B)$ for uniform $B$-atom marginals. Then $0\le\inner{c}{P_\epsilon}-\OT_c(\hat\nu_B,\hat\mu_1^B)\le\epsilon\log B$.
\end{proposition}
\begin{proof}
Compare with an optimal permutation $P^\ast$, for which $\KL(P^\ast\|\hat\nu_B\otimes\hat\mu_1^B)=\log B$, and use $\KL\ge0$.
\end{proof}

\noindent The entropic plan is dense, so its barycentric target $\E_{P_\epsilon}[x\mid z]$ reintroduces averaging, and its image is contracted relative to $\hat\mu_1^B$. The hard assignment instead returns an extreme point of the transportation polytope, i.e.\ a deterministic target.

\section{Bias of fresh plans and the debiased Majorize step}\label{app:repulsion}

This section makes precise the claims of \cref{sec:algorithm} on fresh mini-batch plans and on the debiased step \eqref{eq:debiased}, for the $\ell_2$ cost. All laws have finite second moments, and $\Var$ is the total variance (trace of the covariance), as in \eqref{eq:floor}.

\paragraph{Convex order.} A law $\nu$ is smaller than a law $q$ in the convex order, written $\nu\le_{\mathrm{cx}}q$, if $\int\phi\dd\nu\le\int\phi\dd q$ for every convex $\phi$ (both integrals are defined in $(-\infty,+\infty]$, since $\phi$ is bounded below by an affine function). Taking $\phi$ affine, then $\phi=\norm{\cdot}^2$, shows that $\nu$ has the mean of $q$ and a smaller variance. This is the sense in which a law is more concentrated than another in \cref{sec:algorithm}, where \cref{lem:cx} is stated.

\begin{proof}[Proof of \cref{lem:cx}]
For a convex $\phi$, Jensen's inequality for the conditional law of $x$ given $z$ gives $\phi(h(z))\le\E_\pi[\phi(x)\mid z]$, and integrating against $q_0$ gives $\int\phi\dd\nu\le\int\phi\dd q_1$. The identity is the law of total variance under $\pi$. If $\nu=q_1$, the right-hand side vanishes, so $x=h(z)$ $\pi$-almost surely. Conversely, if $\pi=(\Id,h)_\#q_0$, its second marginal is $q_1=h_\#q_0=\nu$.
\end{proof}

\paragraph{Fresh plans.} Consider one step with $B$ outputs $x_i=T_{\theta^k}(z_i)$ and $Bm$ data points $y\sim \mu_1$, all independent, and let $\sigma$ assign $m$ data points to each output by any rule (exact assignment with capacity $m$ in our experiments; $m=1$ is \eqref{eq:assignment}). The plan $\hat\pi_{B,m}$ that gives mass $\frac1{Bm}$ to each pair $(z_i,y_{\sigma(i,j)})$ has the empirical measures of the $z_i$ and of the $y$ as marginals, so that $\bar\pi_{B,m}:=\E[\hat\pi_{B,m}]\in\Cpl$, as in \cref{prop:mb}. With the plan held fixed, the expected attraction loss is linear in the plan:
\[
\E\Big[\frac1{Bm}\sum_{i=1}^B\sum_{j=1}^m\norm{T_\theta(z_i)-y_{\sigma(i,j)}}^2\Big]=\int\norm{T_\theta(z)-x}^2\dd\bar\pi_{B,m}(z,x).
\]
By \eqref{eq:floor}, its minimizer over all maps in $L^2(\mu_0)$ is $h_{B,m}(z):=\E_{\bar\pi_{B,m}}[x\mid z]$. By \cref{lem:cx}, a refit that realizes the conditional mean $h_{B,m}$ therefore outputs $(h_{B,m})_\#\mu_0\le_{\mathrm{cx}}\mu_1$, with a variance deficit equal to the floor $\E_{\mu_0}[\Var_{\bar\pi_{B,m}}(x\mid z)]$, which is positive unless $\bar\pi_{B,m}$ is deterministic. This holds for every $m$: more partners change the plan, but the target remains a conditional mean. For $m=1$, the deficit is the floor measured in \cref{fig:floor-scaling}.

\paragraph{An exact example.} Let $T=\Id$ and $\mu_0=\mu_1=\mathcal U[0,1]$, so that the model is exact. Given $z$, its rank $R$ in a batch of $B$ has mean $1+(B-1)z$, and its $m$ partners are the order statistics of ranks $(R-1)m+1,\dots,Rm$ among $Bm$ fresh uniforms, whose means are $k/(Bm+1)$. Averaging,
\[
h_{B,m}(z)=z+\frac{m+1}{Bm+1}\Big(\frac12-z\Big).
\]
The attraction alone thus contracts the exact model towards the mean by the factor $(m+1)/(Bm+1)$, which depends on $m$ and tends to $1/B$, not to $0$, as $m\to\infty$. For $m=1$, the variance deficit is $\Var(\mu_1)-\Var\big((h_{B,1})_\#\mu_0\big)=B/[3(B+1)^2]$.

\paragraph{Debiased force.} For the $\ell_2$ cost, $\frac1m\sum_j\norm{x_i-y_{\sigma(i,j)}}^2=\norm{x_i-\bar y_i}^2+\frac1m\sum_j\norm{y_{\sigma(i,j)}-\bar y_i}^2$, and the second term has no gradient; the same holds for the repulsion, whose partners are under $\sg$. Partners thus enter \eqref{eq:debiased} only through their means $\bar y_i$ and $\bar x'_i$, and
\[
\nabla_{x_i}\hat L=\frac2B\big(\bar x'_i-\bar y_i\big),
\]
so a gradient step moves each output along $\bar y_i-\bar x'_i$. If $\nu_k=\mu_1$, the $y$ and the $x'$ are independent of the batch, have the same law and are matched by the same rule, so $\E[\bar y_i-\bar x'_i\mid x_{1:B}]=0$ for every $B$ and $m$ (\cref{prop:debias}).

\paragraph{From the hard step to the debiased step.} For the squared cost, an explicit Euler step of size $1$ on $\frac12\Wtwo^2(\cdot,\mu_1)$ moves each $x$ by $\nabla\varphi_k(x)-x$, where $\nabla\varphi_k$ is the Brenier map from $\nu_k$ to $\mu_1$, and returns $(\nabla\varphi_k)_\#\nu_k=\mu_1$: the hard Minimize step is the unit step of the soft branch with $\Psi=\frac12\Wtwo^2$ (compare \cref{prop:soft2hard} and \cref{app:imagenet-wflow}(b)). \Cref{prop:SB} places the debiased step on this line at finite $B$. We write $\hat\nu_B=\frac1B\sum_i\delta_{x_i}$, $\hat\mu_{1,n}$ and $\hat\nu'_n$ for empirical measures of $n$ independent samples of $\mu_1$ and $\nu_k$, and $\OT(q,q')$ for the optimal mean squared cost between two empirical measures (with capacity $m$ when their sizes are $B$ and $Bm$).

\begin{proof}[Proof of \cref{prop:SB}]
(i) Given $z_{1:B}$, the two pools are i.i.d.\ samples of the same law, independent of the batch, and are assigned by the same function of their cost matrices, so $\bar y_i$ and $\bar x'_i$ have the same conditional law.

(ii) Let $\gamma_B$ be the optimal plan between $\hat\nu_B$ and $\hat\mu_{1,Bm}$, so that $\bar y_i=B\int y\,\gamma_B(x_i,\mathrm dy)$. By Jensen's inequality, $\frac1B\sum_i\norm{\bar y_i-\nabla\varphi_k(x_i)}^2\le\int\norm{y-\nabla\varphi_k(x)}^2\dd\gamma_B$. Almost surely, $\hat\nu_B\to\nu_k$ and $\hat\mu_{1,Bm}\to \mu_1$ weakly, on compact supports; by stability of optimal plans \citep[Thm.~5.20]{villani2009optimal} and uniqueness of the limit plan $\gamma^\ast=(\Id,\nabla\varphi_k)_\#\nu_k$ (Brenier), $\gamma_B\to\gamma^\ast$ weakly. Given $\varepsilon>0$, choose a continuous $g$ with $\norm{g-\nabla\varphi_k}^2_{L^2(\nu_k)}\le\varepsilon$. Then
\[
\int\norm{y-\nabla\varphi_k(x)}^2\dd\gamma_B\le2\int\norm{y-g(x)}^2\dd\gamma_B+2\int\norm{g-\nabla\varphi_k}^2\dd\hat\nu_B,
\]
where the first term tends to $2\norm{\nabla\varphi_k-g}^2_{L^2(\nu_k)}$ by weak convergence and the second to the same limit by the law of large numbers. The limit superior is at most $4\varepsilon$, for every $\varepsilon$, and bounded convergence gives the expectation. The same argument for the pool from $\nu_k$, whose limit plan is $(\Id,\Id)_\#\nu_k$, gives $\frac1B\sum_i\E\norm{\bar x'_i-x_i}^2\to0$. Finally, $\E\nabla_\theta\hat L=\E\big[\frac2B\sum_i\partial_\theta T_\theta(z_i)^\top(\bar x'_i-\bar y_i)\big]$ and $\nabla_\theta\inner{c_\theta}{\pi^{k+1}}=\E\big[2\,\partial_\theta T_\theta(z)^\top(x-\nabla\varphi_k(x))\big]$ at $\theta=\theta^k$; their difference is at most $2L$ times the root mean square of $F_i-(\nabla\varphi_k(x_i)-x_i)$, by Cauchy--Schwarz.
\end{proof}

\begin{proposition}[Gradient structure of the debiased step]\label{prop:SB-grad}
In the setting of \cref{prop:SB}, if $\mu_1$ and $\nu_\theta$ have densities, then for $m=1$
\[
\E\big[\nabla_\theta\hat L\big]=\nabla_\theta S_B(\nu_\theta),\qquad
S_B(\nu):=\E\,\OT(\hat\nu_B,\hat\mu_{1,B})-\tfrac12\,\E\,\OT(\hat\nu_B,\hat\nu'_B)-\tfrac12\,\E\,\OT(\hat\mu_{1,B},\hat\mu'_{1,B}),
\]
with $S_1(\nu)=\norm{\E_\nu x-\E_{\mu_1}x}^2$ and $S_B\to\Wtwo^2(\cdot,\mu_1)$ as $B\to\infty$. For $m>1$, the expected step is in general not a gradient field (\cref{prop:SB-1d}), although \cref{prop:SB} still holds.
\end{proposition}
\begin{proof}
Ties have probability zero, so $\OT$ is almost surely differentiable in the atoms with the derivative of the matched costs, the plan held fixed (envelope theorem). For $m=1$, $\hat L$ evaluated at the optimal plans equals $\OT(\hat\nu_B,\hat\mu_{1,B})-\OT(\hat\nu_B,\sg\hat\nu'_B)$. The batches $\hat\nu_B$ and $\hat\nu'_B$ are exchangeable, so the derivative of $\E\,\OT(\hat\nu_B,\hat\nu'_B)$ through its first argument is half its total derivative, which gives $\nabla_\theta S_B$. For $m>1$, the two arguments have sizes $B$ and $Bm$, the exchangeability fails, and the first-argument derivative is no longer proportional to the total one. The limits of $S_B$ are those of the empirical transport costs (\cref{prop:mb}): for $B=1$ the plan is the product coupling, and $S_1=\norm{\E_\nu x-\E_{\mu_1}x}^2$.
\end{proof}

\noindent For $m=1$, the expected step of finite-batch MMC thus has the form of a soft-branch step with $\Psi=S_B$ (\cref{tab:costs}), whose limit $B\to\infty$ is the hard step. The analogy concerns the gradient formula only, since $\mu_1$ need not minimize $S_B$ (\cref{prop:SB-zeros}). $S_B$ is not convex for $B\ge2$ and, already in one dimension, it has zeros other than $\mu_1$ for every target with at least $B+1$ support points (\cref{prop:SB-zeros}), although it is within $O(1/B)$ of $\Wtwo^2(\cdot,\mu_1)$ for laws with Lipschitz quantile differences (\cref{prop:SB-1d}).

\noindent Part (ii) of \cref{prop:SB} carries no rate; \cref{prop:mb} bounds the excess transport cost of mini-batch plans, not the convergence of the plans themselves. The next paragraph describes the finite-$B$ signal in the limit of many partners, and \cref{prop:partners} bounds the noise at finite $m$; a quantitative estimate of the signal at finite $B$ in high dimension is left open. In one dimension, the discrepancy $S_B$ of \cref{prop:SB-grad} is explicit.

\begin{proposition}[Finite-batch discrepancy in one dimension]\label{prop:SB-1d}
Let $\cX=\R$, let $\nu,\mu_1$ have finite second moments and quantile functions $Q_\nu,Q_{\mu_1}$, let $U_{(r:B)}$ be the $r$-th order statistic of $B$ independent uniforms on $[0,1]$, and let $a_r(\nu):=\E\,Q_\nu(U_{(r:B)})$ be the mean of the $r$-th order statistic of $B$ draws of $\nu$. Write $\Delta Q:=Q_\nu-Q_{\mu_1}$.
\begin{enumerate}[(i)]
\item $S_B(\nu)=\frac1B\sum_{r=1}^B\big(a_r(\nu)-a_r(\mu_1)\big)^2$, and $\Wtwo^2(\nu,\mu_1)-S_B(\nu)=\frac1B\sum_{r=1}^B\Var\big[\Delta Q(U_{(r:B)})\big]$. If $\Delta Q$ is $\Lambda$-Lipschitz, $0\le\Wtwo^2(\nu,\mu_1)-S_B(\nu)\le\Lambda^2/[6(B+1)]$.
\item For $\mu_1=\mathcal U[0,1]$ and every finite $B$, there exists an absolutely continuous $\nu\neq\mu_1$ with $S_B(\nu)=0$. (For some targets, e.g.\ $\mu_1=\delta_0$ and $B\ge2$, $S_B(\nu)=0$ forces $\nu=\mu_1$.)
\item For $\mu_1=\mathcal U[0,1]$ and $B\ge2$, $S_B$ can fail to be convex under mixtures.
\item For $B=m=2$, the expected debiased step need not be a gradient field: it is not one for $\mu_1=\mathcal U[0,1]$ and the family of models of the proof.
\end{enumerate}
\end{proposition}
\begin{proof}
(i) For the squared cost on the line, the optimal plan between two empirical measures of size $B$ pairs order statistics. Let $X_{(r)},X'_{(r)}$ and $Y_{(r)},Y'_{(r)}$ be the order statistics of independent batches of $\nu$ and $\mu_1$. Then $\E\,\OT(\hat\nu_B,\hat\mu_{1,B})=\frac1B\sum_r\big(\E X_{(r)}^2+\E Y_{(r)}^2-2a_r(\nu)a_r(\mu_1)\big)$ by independence, and likewise $\E\,\OT(\hat\nu_B,\hat\nu'_B)=\frac2B\sum_r\big(\E X_{(r)}^2-a_r(\nu)^2\big)$; the second moments cancel in $S_B$. Since $X_{(r)}$ has the law of $Q_\nu(U_{(r:B)})$ and the average over $r$ of the laws of $U_{(r:B)}$ is uniform, $\Wtwo^2(\nu,\mu_1)=\int_0^1\Delta Q^2=\frac1B\sum_r\E[\Delta Q(U_{(r:B)})^2]$, which gives the identity. For the bound, $\Var[\Delta Q(U_{(r:B)})]\le\Lambda^2\Var(U_{(r:B)})=\Lambda^2r(B+1-r)/[(B+1)^2(B+2)]$, and $\sum_rr(B+1-r)=B(B+1)(B+2)/6$.
(ii) Take $\mu_1=\mathcal U[0,1]$ and $Q_\epsilon(u)=u+\epsilon P_B(2u-1)$, with $P_B$ the Legendre polynomial of degree $B$ and $0<\abs{\epsilon}<1/[B(B+1)]$, so that $Q_\epsilon'\ge1-\abs\epsilon B(B+1)>0$ and $Q_\epsilon$ is the quantile function of an absolutely continuous law $\nu_\epsilon\neq\mu_1$. The density of $U_{(r:B)}$ is a polynomial of degree $B-1$, orthogonal to $P_B(2u-1)$ on $[0,1]$, so $a_r(\nu_\epsilon)=a_r(\mu_1)$ for every $r$, and $S_B(\nu_\epsilon)=0$ by (i).
(iii) The mean of the maximum of two draws, $M(\nu)=\int x\dd(F_\nu^2)(x)$ with $F_\nu$ the distribution function, is a linear combination of the $a_r(\nu)$, since two of $B$ draws chosen at random have the law of two independent draws. For $\eta=\frac12(\nu_\epsilon+\mu_1)$, $M(\eta)-\frac12\big(M(\nu_\epsilon)+M(\mu_1)\big)=\frac14\int(F_{\nu_\epsilon}-F_{\mu_1})^2\dd x>0$, while $M(\nu_\epsilon)=M(\mu_1)$. Hence some $a_r(\eta)\ne a_r(\mu_1)$, and $S_B(\eta)>0=\frac12\big(S_B(\nu_\epsilon)+S_B(\mu_1)\big)$.
(iv) Let $\mu_1=\mathcal U[0,1]$ and $T_{a,b}(u)=(1+a)u+bu^3$, $u\sim\mathcal U[0,1]$, increasing near $(a,b)=(0,0)$. On the line, the capacity-$2$ assignment gives the order statistics of ranks $2r-1,2r$ among $4$ to the output of rank $r$ among $2$, for both pools. For $h$ a function on $[0,1]$, let $A_r(h)$ be the mean of $h(U_{(r:2)})$ and $D_r(h)$ the mean of $h$ at the ranks $2r-1,2r$ of $4$ uniforms. With $h_a(u)=u$ and $h_b(u)=u^3$, the partial derivatives of the output are $h_a,h_b$, and the independence of the batch and the two pools gives the expected step $g_j=\sum_{r=1}^2A_r(h_j)\,D_r(ah_a+bh_b)$, $j\in\{a,b\}$. Beta moments give $A(h_a)=(\frac13,\frac23)$, $A(h_b)=(\frac1{10},\frac25)$, $D(h_a)=(\frac3{10},\frac7{10})$ and $D(h_b)=(\frac1{14},\frac37)$, so $\partial_bg_a=\frac{13}{42}\neq\frac{31}{100}=\partial_ag_b$: the field is not a gradient.
\end{proof}

\noindent Part (i) says when a spurious zero must be close to $\mu_1$: if $\Delta Q$ is $\Lambda$-Lipschitz, $S_B(\nu)=0$ implies $\Wtwo^2(\nu,\mu_1)\le\Lambda^2/[6(B+1)]$. The zeros of (ii) are of this kind: there $\Lambda=\abs\epsilon B(B+1)<1$ and $\Wtwo^2(\nu_\epsilon,\mu_1)=\epsilon^2/(2B+1)$.

\begin{proposition}[Zeros and sign of $S_B$]\label{prop:SB-zeros}
Let $m=1$.
\begin{enumerate}[(i)]
\item On $\cX=\R$, $S_B(\nu)=0$ if and only if $\nu$ and $\mu_1$ have the same first $B$ L-moments \citep{hosking1990lmoments}, that is, $\int_0^1\Delta Q(u)\,u^j\dd u=0$ for $j=0,\dots,B-1$.
\item On $\cX=\R$, if the support of $\mu_1$ contains at least $B+1$ points, there is a law $\nu\neq\mu_1$ with $S_B(\nu)=0$; it can be taken absolutely continuous when $\mu_1$ is. This holds in particular for every nondegenerate Gaussian.
\item On $\cX=\R^2$, $S_B$ can be negative, so that $\mu_1$ need not minimize it: for $B=2$, $\mu_1$ uniform on $\{\pm e_1,\pm e_2\}$ and $\nu$ its rotation by $45^\circ$, $S_2(\nu)=(7-5\sqrt2)/16<0=S_2(\mu_1)$. By continuity of the expected transport costs in $\Wtwo$, laws with densities close to these give the same strict inequality.
\end{enumerate}
\end{proposition}
\begin{proof}
(i) By \cref{prop:SB-1d}(i), $S_B(\nu)=0$ if and only if $a_r(\nu)=a_r(\mu_1)$ for $r=1,\dots,B$, that is, $\int_0^1\Delta Q\,\beta_r=0$, where $\beta_r$ is the density of $U_{(r:B)}$. The $\beta_r$ are the Bernstein polynomials of degree $B-1$, up to constants, and span the polynomials of degree at most $B-1$. So do the shifted Legendre polynomials $P^\ast_0,\dots,P^\ast_{B-1}$, and the L-moments are $\lambda_{j+1}=\int_0^1Q\,P^\ast_j$.
(ii) Choose $B+1$ points of the support of $\mu_1$ and disjoint open intervals $I_0,\dots,I_B$ around them, so that $\mu_1(I_j)>0$. Let $\phi_j\ge0$ be Lipschitz, supported in $I_j$ and positive on it. The $B$ linear conditions $\int_0^1h(Q_{\mu_1}(u))\,u^i\dd u=0$, $i<B$, on $h=\sum_jc_j\phi_j$ have a solution $c\neq0$. For $0<\epsilon<1/\mathrm{Lip}(h)$, $g=\Id+\epsilon h$ is continuous and strictly increasing, so $\nu:=g_\#\mu_1$ has quantile function $g\circ Q_{\mu_1}$ and $\Delta Q=\epsilon\,h\circ Q_{\mu_1}$, and $S_B(\nu)=0$ by (i). Moreover $\Wtwo^2(\nu,\mu_1)=\epsilon^2\int h^2\dd\mu_1>0$, since some $c_j\neq0$ and $\mu_1(I_j)>0$. If $\mu_1$ is absolutely continuous, so is $\nu$, since $g$ is bi-Lipschitz.
(iii) $S_B$ is symmetric in $\nu$ and $\mu_1$. Enumerating the $4^4$ equally likely pairs of batches gives $\E\,\OT(\hat\nu_2,\hat\mu_{1,2})=(32-5\sqrt2)/16$ and $\E\,\OT(\hat\nu_2,\hat\nu'_2)=\E\,\OT(\hat\mu_{1,2},\hat\mu'_{1,2})=25/16$, hence $S_2(\nu)=(7-5\sqrt2)/16$.
\end{proof}

\noindent The negative value in (iii) is the sign issue of debiased mini-batch transport discussed by \citet{fatras2021minibatch}. It does not affect \cref{prop:SB} or \cref{prop:SB-grad}, which concern the expected gradient, not the sign of $S_B$.

\paragraph{The limit of many partners.} Fix distinct outputs $x_{1:B}$ and a law $q\ll\Leb$. The optimal transport from $q$ to $\frac1B\sum_i\delta_{x_i}$ is described by power cells: there are weights $w\in\R^B$ such that the cells
\[
L_i(q):=\big\{y:\ \norm{y-x_i}^2-w_i\le\norm{y-x_l}^2-w_l\ \text{ for all } l\big\}
\]
have $q$-mass $\frac1B$, and the optimal plan, which is unique, sends $L_i(q)$ to $x_i$ \citep{aurenhammer1998minkowski}. Let $b_i(q):=B\int_{L_i(q)}y\dd q(y)$ be the barycenter of the cell. If the $Bm$ partners are i.i.d.\ from $q$ and the assignment is exact with capacity $m$, the empirical plan converges weakly to this optimal plan almost surely as $m\to\infty$ (stability of optimal plans, \citealp[Ch.~5]{villani2009optimal}). Since the $x_i$ are isolated and the second moments converge, the mean of the partners of $x_i$ converges to $b_i(q)$. With $q=\mu_1$ and $q=\nu_k$ (both assumed $\ll\Leb$),
\[
\bar y_i\to b_i(\mu_1),\qquad\bar x'_i\to b_i(\nu_k),\qquad b_i(\mu_1)-x_i=\underbrace{b_i(\nu_k)-x_i}_{\text{self term}}+\underbrace{b_i(\mu_1)-b_i(\nu_k)}_{\text{signal}}.
\]
(this is \eqref{eq:self-signal}). The attraction alone moves $x_i$ by the sum, and the debiased step by the signal only, which vanishes when $\nu_k=\mu_1$, for every $B$. The self term is the bias of the attraction (\cref{fig:repulsion}a):
\begin{enumerate}[(i)]
\item It does not depend on $\mu_1$ and does not vanish when $\nu_k=\mu_1$. The barycenters are conditional means, $b_i(\nu_k)=\E[Y\mid I=i]$, where $Y\sim\nu_k$ and $I$ is the index of its cell, uniform on $\{1,\dots,B\}$. By \cref{lem:cx}, their empirical law $\frac1B\sum_i\delta_{b_i(\nu_k)}$ is smaller than $\nu_k$ in the convex order, with a variance deficit equal to the mean within-cell variance: the attraction alone moves the batch towards a law more concentrated than the model, even an exact one.
\item It shrinks with $B$. Splitting the transport cost cell by cell,
\[
\Wtwo^2\Big(\nu_k,\frac1B\sum_{i=1}^B\delta_{x_i}\Big)=\frac1B\sum_{i=1}^B\norm{b_i(\nu_k)-x_i}^2+\sum_{i=1}^B\int_{L_i(\nu_k)}\norm{y-b_i(\nu_k)}^2\dd\nu_k(y),
\]
so the mean squared self term is at most the squared distance between the batch and the law it is drawn from, which tends to zero with $B$ at the rates of empirical measures \citep[under the conditions of][]{weed2019sharp}.
\end{enumerate}

\paragraph{Error control in the number of partners.} At finite $m$, the partner means are random given the batch. Their fluctuations are controlled by a stability property of the assignment.

\begin{lemma}[One-point stability]\label{lem:swap}
Let $x_{1:B}$ be distinct, and assign $Bm$ points to them with capacity $m$ by the exact $\ell_2$ assignment. If the assignment is unique before and after one point is replaced by another, the partner set of each $x_i$ changes by at most one point removed and one point added.
\end{lemma}
\begin{proof}
Let $y$, assigned to $x_a$, be replaced by $y'$. Removing $y$ leaves an optimal assignment of the other points with capacity $m-1$ at $x_a$, since an improvement would improve the original assignment. Viewed as a min-cost flow, its residual graph has no negative cycle, so an optimal assignment of the new points is obtained by augmenting it along a shortest path from $y'$ to $x_a$ \citep{ahuja1993network}: $y'$ joins some $x_{a_1}$, which hands one of its points to some $x_{a_2}$, and so on until $x_a$. The path can be taken simple, so it visits each $x_i$ at most once, and each visited $x_i$ gains one point and loses one ($y$ for $x_a$). By uniqueness, this is the new assignment.
\end{proof}

\begin{proposition}[Error control in $m$]\label{prop:partners}
Fix the batch $z_{1:B}$, with distinct outputs $x_{1:B}$, and assume that $\mu_1$ and $\nu_k$ have densities and are each supported in a ball of radius $r$. Let both plans be exact assignments with capacity $m$, and split the debiased force into its conditional mean and a noise,
\[
\bar y_i-\bar x'_i=s_i+\xi_i,\qquad s_i:=\E\big[\bar y_i-\bar x'_i\mid z_{1:B}\big].
\]
For a pool, let $\ell_j\in\{1,\dots,B\}$ be the number of outputs visited by the augmenting path of \cref{lem:swap} when its $j$-th point is replaced by an independent copy, and let $\bar\ell$ be the larger, over the two pools, of $\frac1{Bm}\sum_j\E[\ell_j\mid z_{1:B}]$.
\begin{enumerate}[(i)]
\item \emph{Mean.} If $\nu_k=\mu_1$, then $s_i=0$ for every $B$ and $m$. As $m\to\infty$, $s_i\to b_i(\mu_1)-b_i(\nu_k)$.
\item \emph{Noise per output.} $\E\big[\norm{\xi_i}^2\mid z_{1:B}\big]\le 4Br^2/m$, and on average over the outputs, $\frac1B\sum_i\E\big[\norm{\xi_i}^2\mid z_{1:B}\big]\le4\bar\ell r^2/m$. Since the outputs are exchangeable, unconditionally $\E\norm{\xi_i}^2\le4\E[\bar\ell]\,r^2/m$ for every $i$; the factor $B$ of the first bound is an artifact of the Efron--Stein worst case.
\item \emph{Noise of the batch mean.} $\frac1B\sum_i\xi_i$ is the difference of the two pool means, centered, for any assignment that gives each pool point to one output; hence $\E\big[\norm{\frac1B\sum_i\xi_i}^2\mid z_{1:B}\big]=\big(\Var(\mu_1)+\Var(\nu_k)\big)/(Bm)$ exactly.
\item \emph{Gradient.} Let $J_i:=\partial_\theta T_\theta(z_i)$, $\bar J:=\frac1B\sum_iJ_i$, $\norm{\bar J}_{\mathrm{op}}\le L$ and $\Delta:=\max_i\norm{J_i-\bar J}_{\mathrm{op}}$. The gradient of \eqref{eq:debiased} satisfies
\[\E\big[\norm{\nabla_\theta\hat L-\E[\nabla_\theta\hat L\mid z_{1:B}]}^2\,\big|\,z_{1:B}\big]\le\frac{8L^2\big(\Var(\mu_1)+\Var(\nu_k)\big)}{Bm}+\frac{32\,\Delta^2\bar\ell r^2}{m},\]
and, in the worst case ($\norm{J_i}_{\mathrm{op}}\le L$ only), by $16BL^2r^2/m$.
\end{enumerate}
\end{proposition}
\begin{proof}
(i) Given $z_{1:B}$, the $y$ and the $x'$ are i.i.d.\ samples of $\mu_1$ and $\nu_k$, independent of the batch, and $\sigma,\sigma'$ are the same function of the cost matrices. If $\nu_k=\mu_1$, $\bar y_i$ and $\bar x'_i$ thus have the same conditional law. The limit follows from the almost sure convergence of the partner means and dominated convergence, since all points lie in balls of radius $r$.
(ii) Two assignments that differ have costs that differ by a nonconstant affine function of the points, so ties have probability zero and the assignment is almost surely unique. Given $z_{1:B}$, $\bar y_i$ is a function of $Bm$ independent points, and replacing one of them by an independent copy changes it by at most $2r/m$ (\cref{lem:swap}). By the Efron--Stein inequality \citep{boucheron2013concentration}, $\Var(\bar y_i\mid z_{1:B})\le\frac12\,Bm\,(2r/m)^2=2Br^2/m$. More precisely, the replacement of the $j$-th point changes $\bar y_i$ only if the path visits $x_i$, so $\Var(\bar y_i\mid z_{1:B})\le\frac12(2r/m)^2\sum_j\Pr(x_i\text{ visited})$; summing over $i$ turns $\sum_i\Pr(x_i\text{ visited})$ into $\E[\ell_j]$, and $\frac1B\sum_i\Var(\bar y_i\mid z_{1:B})\le2\bar\ell r^2/m$. The same bounds hold for $\bar x'_i$, and the two are conditionally independent, so the variances add.
(iii) Each pool point is the partner of exactly one output, so $\frac1B\sum_i\bar y_i=\frac1{Bm}\sum_jy_j$, and likewise for $\bar x'$; the two pool means are independent, with variances $\Var(\mu_1)/(Bm)$ and $\Var(\nu_k)/(Bm)$.
(iv) With the plans held fixed, $\nabla_\theta\hat L=\frac2B\sum_iJ_i^\top(\bar x'_i-\bar y_i)$, so its deviation is $-\frac2B\sum_iJ_i^\top\xi_i=-2\bar J^\top\bar\xi-\frac2B\sum_i(J_i-\bar J)^\top\xi_i$, with $\bar\xi:=\frac1B\sum_i\xi_i$. The bound follows from $\norm{a+b}^2\le2\norm{a}^2+2\norm{b}^2$, (iii) for the first term, and $\norm{\frac1B\sum_iv_i}^2\le\frac1B\sum_i\norm{v_i}^2$ with (ii) for the second. The worst case applies the last inequality to the whole sum.
\end{proof}

\noindent The mean $s_i$ carries the signal, and the noise $\xi_i$ is the price of the repulsion. More partners shrink this noise as $1/m$ for a fixed radius $r$; for data with $O(1)$ coordinates, $r^2$ and $\Var(\mu_1)$ grow linearly with $d$, so the per-output noise is of order $d/m$ and that of the batch mean of order $d/(Bm)$. They do not remove the self term: for the attraction alone, $\bar y_i-x_i$ obeys the same noise bound ($2Br^2/m$), but its mean tends to $b_i(\mu_1)-x_i$, which does not vanish when $\nu_k=\mu_1$ and decays only with $B$. The constant $4Br^2$ is crude, since a replacement moves $\bar y_i$ only when the path of \cref{lem:swap} visits $x_i$; (ii) replaces $B$ by the mean path length $\bar\ell$, and for $\mathcal N(0,I_{16})$ the measured $m\,\E\norm{\xi_i}^2$ does not grow with $B$ (about $29$ at $B=8$ and $24$--$25$ at $B=32$, for $m=1,4,16$), which indicates $\bar\ell=O(1)$. The same simulation confirms (iii): $Bm\,\E\norm{\bar\xi}^2\approx32=2d$.

\begin{table}[h]
\caption{Partners at the solution, $\nu_k=\mu_1$, for a fixed batch of $B$ outputs and $m$ partners per output (exact assignment with capacity $m$; averages over the outputs and over $300$ batches for the disc, $150$ for the Gaussian). The second moment of the debiased force, here the noise $\E\norm{\xi_i}^2$ of \cref{prop:partners}, decays as $1/m$. The radial slope of the attraction alone, $\sum_i\inner{\bar y_i-x_i}{x_i}/\sum_i\norm{x_i}^2$ (negative: towards the center of $\mu_1$), stays of the same order.}
\label{tab:partners}
\centering\small
\begin{tabular}{@{}llccc@{}}
\toprule
$\mu_1=\nu_k$ & & $m=1$ & $m=4$ & $m=16$\\
\midrule
Uniform on the unit disc ($d=2$), $B=12$ & $m\,\E\norm{\bar y_i-\bar x'_i}^2$ & $0.29$ & $0.26$ & $0.25$\\
 & radial slope of $\bar y_i-x_i$ & $-0.22$ & $-0.16$ & $-0.15$\\
\midrule
$\mathcal N(0,I_{16})$, $B=16$ & $m\,\E\norm{\bar y_i-\bar x'_i}^2$ & $26.9$ & $26.1$ & $26.4$\\
 & radial slope of $\bar y_i-x_i$ & $-0.63$ & $-0.59$ & $-0.58$\\
\bottomrule
\end{tabular}
\end{table}

\section{Persistent assignments}\label{app:persistent-alg}

The repulsion of \cref{sec:algorithm} keeps fresh plans and removes the bias of their gradient at the cost of variance, and it applies to one-step maps only. Persistent assignments break the variance floor the other way: they remove the variance at the cost of a bias. They change only the Minimize step, so they apply to flow maps as well as to one-step maps.

We fix pools $\hat z_{1:N}\sim \mu_0$, $\hat x_{1:N}\sim \mu_1$ with $N\gg B$ and keep a bijection $\sigma$ that is refined only every $R$ steps, by solving \eqref{eq:assignment} on random blocks of size $B_c$ (cost $O(NB_c^2)$ per refinement); an image may also own several noise vectors, with a capacity-constrained plan. Between refinements, the target of each $\hat z$ is a fixed data point, so the conditional variance is exactly zero (\cref{prop:persistent}). The price is a bias, of two kinds. The plan is solved with the parameters of the start of the round: this staleness error grows with $R$ and with the drift of $\theta$ within the round, and enters \cref{thm:rate} as a Minimize error $\delta_k$ in the sense of \eqref{eq:inexMin}. And the coupling targets the empirical measure of the pool rather than $\mu_1$: a small pool is cheap to re-match but can be memorized, while a large one approximates $\mu_1$ better but revisits each noise vector, and updates its partner, more rarely.

\begin{proposition}[Persistent assignments]\label{prop:persistent}
With pools $\hat z_{1:N},\hat x_{1:N}$ and a bijection $\sigma_r$ held fixed during refinement round $r$, the regression target of $\hat z_{\sigma_r(j)}$ is the fixed point $\hat x_j$ at every step of the round, so $\Var(x\mid z=\hat z_{\sigma_r(j)})=0$ within the round. Moreover, a sweep of the pool realizes the empirical target marginal $\frac1N\sum_j\delta_{\hat x_j}$ exactly. Block-wise refinement on a random partition of $[N]$ into blocks of size $B_c$ preserves bijectivity, at cost $O(NB_c^2)$ per round.
\end{proposition}
\begin{proof}
$\sigma_r$ does not change within the round; each block update is a bijection of the block onto itself, so the global map remains a bijection.
\end{proof}

\paragraph{Atomic marginals.} With $n_z$ noise vectors per image, the pools run the scheme of \cref{def:mm} on the empirical marginals $\hat\mu_0=\frac1{n_zN}\sum_{i\le n_zN}\delta_{\hat z_i}$ and $\hat\mu_1=\frac1N\sum_{j\le N}\delta_{\hat x_j}$. The results of \cref{sec:setting,sec:scheme} that do not use a Brenier map assume only finite second moments, and hold for these marginals unchanged: \cref{lem:dirac,prop:F}, the floor \eqref{eq:floor}, \cref{lem:lift}, \cref{prop:hard}(i), and \cref{thm:fixedpoint,thm:rate}. The model output $\nu_k$ is then atomic and has no Brenier map, but the projection of \cref{prop:hard} can still be chosen deterministic: since each $\hat x_j$ receives exactly $n_z$ atoms of $\hat\mu_0$, the transport polytope has integral vertices (Birkhoff--von Neumann), so an optimal plan is an assignment $\sigma$ with capacity $n_z$, and its conditional variance is zero. This assignment replaces $\nabla\varphi_k\circ T_{\theta^k}$ in \eqref{eq:regress-ot}, and \cref{thm:warmstart} holds with $T^+_k(\hat z_i)=\hat x_{\sigma(i)}$, since the interpolation along any optimal plan is a $\Wtwo$-geodesic. These statements concern the pool problem only. $F$ depends on $T_\theta$ only through its values at the $n_zN$ atoms, and its zero-loss fixed points map the noise pool onto the data pool. The outputs on fresh noise $z\sim \mu_0$, on which the model is evaluated, depend on how the network interpolates between atoms, which the analysis does not cover. The exact multiplicity $n_z$ is what makes the projection deterministic. With $M$ noise atoms against $\mu_1\ll\Leb$, every conditional satisfies $\kappa_{\hat z_i}\le M\mu_1$, so it is absolutely continuous and has a positive variance: no admissible coupling is deterministic, and the floor \eqref{eq:floor} is at least the error of the best partition of $\mu_1$ into $M$ cells of mass $\frac1M$. Against a data pool whose size does not divide $M$, some atom must also be split, so again no admissible coupling is deterministic.

\section{Which guarantee applies to which implementation}\label{app:guarantees}

\Cref{tab:guarantees} lists, for each implementation of the scheme used in the paper, which of the results of \cref{sec:scheme,sec:algorithm} apply to it.

\begin{table}[h]
	\caption{Which guarantee applies to which implementation. $\Wtwo$ descent: \cref{prop:marginal-descent}, which assumes exact rematching and a refit that does not increase the loss on the new pairs; best-gap rate: \cref{thm:rate}, with exact steps or summable errors \eqref{eq:inexMin}--\eqref{eq:inexMaj}; zero expected gradient at the target and large-batch limit: \cref{prop:SB}, at a frozen generator with $m$ fixed. For a flow map, $\varepsilon_k$ concerns the endpoint regression loss.}
	\label{tab:guarantees}
	\centering\small
	\renewcommand{\arraystretch}{1.2}
	\begin{tabular}{@{}>{\raggedright\arraybackslash}p{0.36\textwidth}>{\raggedright\arraybackslash}p{0.15\textwidth}>{\raggedright\arraybackslash}p{0.17\textwidth}>{\raggedright\arraybackslash}p{0.24\textwidth}@{}}
		\toprule
		Implementation & $\Wtwo$ descent & Best-gap rate & Zero expected gradient at $\mu_1$\\
		\midrule
		Population hard step (\cref{sec:scheme}) & yes & yes & --\\
		Persistent pools (\cref{app:persistent-alg}) & on the pool marginal & on the pool marginal & --\\
		Fresh mini-batch plans, flow maps (\cref{alg:mm}) & no general descent guarantee & $\liminf_k\gamma_k\le\bar\delta$ under \eqref{eq:inexMin}--\eqref{eq:inexMaj} with $\delta_k+\varepsilon_k\le\bar\delta$ & --\\
		Debiased step, fresh pools, one-step maps (\cref{alg:mm}) & no & no & yes, every $B$ and $m$; the force converges to the population transport displacement under \cref{prop:SB}(ii)\\
		ImageNet: per-feature plans, pools reused within a round (\cref{sec:exp-imagenet}) & no & no & only for exchangeable pools, at a frozen generator\\
		\bottomrule
	\end{tabular}
\end{table}

\clearpage
\appendixpart{Part II}{Experimental details}

\Cref{tab:variants} lists the experiments of the paper, with the map, the Minimize and Majorize steps of the variant of MMC that each one uses, the results it tests and the appendix that describes it. The checks of the theory come first (\cref{app:exp-theory}), followed by the three benchmarks of \cref{sec:experiments}: ImageNet (\cref{app:imagenet}), time series (\cref{app:ts}) and offline RL (\cref{app:rl}).

\begin{table}[H]
\caption{The experiments of the paper and the variant of MMC used in each.}
\label{tab:variants}
\centering\small
\setlength{\tabcolsep}{4pt}
\renewcommand{\arraystretch}{1.15}
\newcommand{\varrule}{\arrayrulecolor{black!25}\midrule\arrayrulecolor{black}}
\begin{tabularx}{\textwidth}{@{}>{\raggedright}p{0.2\textwidth}>{\raggedright}p{0.1\textwidth}>{\raggedright}X>{\raggedright}X>{\raggedright}p{0.14\textwidth}c@{}}
\toprule
Experiment & Map & Minimize step & Majorize step & Analyzed in & App.\tabularnewline
\midrule
\multicolumn{6}{@{}l}{\emph{Checks of the theory}}\tabularnewline
Variance floors, five image datasets (\cref{fig:floor}) & one-step & fresh exact plans of $n=4$ to $2048$ pairs & regression on the matched pairs & \cref{sec:floor}, \cref{prop:mb} & \ref{app:floor}\tabularnewline
\varrule
Stationarity gap with atomic noise, MNIST (\cref{fig:gap-pool}) & one-step & persistent capacity-$n_z$ assignment, re-solved every epoch & regression on the assignment & \cref{thm:rate} & \ref{app:mnist-floor}\tabularnewline
\varrule
Marginal admissibility, 2D suite (\cref{fig:admissibility}) & one-step, flow map & exact assignment (hard), Sinkhorn or MMD field (soft), none (rectified flow) & regression; debiased ($m{=}1$) & \cref{prop:hard}, \cref{prop:soft2hard} & \ref{app:admissibility}\tabularnewline
\varrule
Gaussian check of the debiased step (\cref{tab:imagenet-toy}) & linear, $x=sz$ & exact plans on blocks of $512$ & attraction alone or debiased \eqref{eq:debiased} & \cref{prop:debias} & \ref{app:imagenet}\tabularnewline
\midrule
\multicolumn{6}{@{}l}{\emph{Benchmarks (\cref{sec:experiments})}}\tabularnewline
ImageNet $256{\times}256$ & one-step & per-feature exact plans, $m{=}2$--$8$ & debiased \eqref{eq:debiased} & \cref{sec:debiased}, \cref{app:repulsion} & \ref{app:imagenet}\tabularnewline
\varrule
Time series & flow map & fresh, Hungarian on blocks of $2048$ & flow matching on matched pairs & \cref{sec:minibatch,sec:floor} & \ref{app:ts}\tabularnewline
\varrule
Time series & one-step & fresh, $m{=}4$ & debiased \eqref{eq:debiased} & \cref{sec:debiased} & \ref{app:ts}\tabularnewline
\varrule
Offline RL, behavior model $T_b$ & one-step, conditional & exact capacity-$m$ plans on blocks of $64$ states, with a price $\lambda$ on borrowed actions ($m{=}4$) & debiased \eqref{eq:rl-bc} & \cref{prop:debias} & \ref{app:rl}\tabularnewline
\varrule
Offline RL, policy $T_\theta$ & one-step, conditional & per-state exact plans to $m{=}4$ resampled targets of the tilted policy & debiased $+$ policy gradient \eqref{eq:rl-actor} & \cref{prop:debias} & \ref{app:rl}\tabularnewline
\bottomrule
\end{tabularx}
\end{table}

\section{Empirical checks of theoretical results}\label{app:exp-theory}

We test the predictions of \cref{sec:algorithm,sec:convergence} in controlled settings: the variance floor of fresh mini-batch plans as a function of the plan size and of the data (\cref{app:floor}); on MNIST, the convergence rate of the stationarity gap with atomic noise (\cref{app:mnist-floor}); and the correction of the output marginal on a 2D suite (\cref{app:admissibility}).

\subsection{Variance floors}\label{app:floor}

By \eqref{eq:floor}, the Majorize loss is floored by the conditional variance of the coupling. Re-solving the assignment on fresh batches leaves this floor in place, since the partner of a given $z$ changes from batch to batch (\cref{prop:mb}). We measure it on five image datasets at $32{\times}32$ (MNIST, SVHN and CIFAR-10 with one plan per class; CelebA and ImageNet unconditional), training one-step generators on fresh exact plans between $n$ noise vectors and $n$ images, for $n{=}4$ to $2048$ (\cref{fig:floor-scaling}). The loss settles on the floor (\cref{fig:floor-majorant}; \emph{Fit gap} below). Normalized by the floor of the independent coupling, the floor is well fitted by $n^{-2/d}$ over the reported ranges; this exponent is fitted, not derived (\cref{prop:mb} bounds the excess transport cost, not the floor). The exponent is set by the data: the same plans computed between data samples, without a generator, give consistent values (\cref{fig:floor-scaling,tab:floor}), from $d{\approx}13$--$14$ for SVHN and MNIST to $18.5$ for CelebA, $22$--$24$ for CIFAR-10 and $25$--$28$ for ImageNet, whose exponent grows with $n$. Halving the floor thus takes plans $2^{d/2}$ times larger: about $10^2$ times for MNIST and $10^3$--$10^4$ times for CIFAR-10 and ImageNet. With $8192$ images per plan, the ImageNet floor still holds $46\%$ of the independent one.

\paragraph{Setup.} MNIST, SVHN (cropped digits) and CIFAR-10 are class-conditional, with one plan per class. CelebA (official training split, center crop of $140$ pixels resized to $32{\times}32$) and ImageNet ($256{\times}256$ center crops box-downsampled to $32{\times}32$; $1.28$M training images) are unconditional. Pixels are scaled to $[-1,1]$, and the cost is the per-pixel squared error. The generator maps $z\sim\mathcal N(0,I)$ ($32$ dimensions for MNIST, $128$ otherwise) to an image through $8$ residual blocks of $64$ channels at full resolution, starting from a learned canvas, with $z$ and the class label injected by FiLM conditioning. At every step, we draw blocks of $n$ noise vectors and $n$ training images per class, solve the exact assignment for the current cost (Hungarian algorithm), and regress the generator on $256$ of the matched pairs, balanced over classes, with Adam (learning rate $10^{-3}$) for $10$k steps. For small $n$, several blocks per class supply the regression batch, so the plan size $n$ is decoupled from the regression batch. All runs have plateaued at the end (relative change below $0.3\%$ per $1$k steps).

\paragraph{Floor estimator.} We fix $640$ probe noise vectors, spread over the classes. For each of $64$ draws, we embed the probes in fresh blocks of size $n$ ($\max(1,n/32)$ probes per block), solve the plan, and record the image matched to each probe. The variance of these $64$ images, averaged over the probes, estimates $\E_{\mu_0}[\Var_\pi(x\mid z)]$, and the distance from the generator output to their mean estimates the fit gap of \eqref{eq:floor}. Data-to-data plans replace the generator by the data: the probe is a test image, its block holds $n{-}1$ training images from one half of the training set, and its targets are $n$ images from the other half. All floors are divided by the floor of the independent coupling, $\E_\ell\Var(\mu_1\mid \ell)$, which is the $n{=}1$ value.

\paragraph{Finite-pool correction.} Blocks are drawn without replacement from a pool of $N$ images per class ($N\approx6$k for MNIST, SVHN and CIFAR-10; half of it for the data-to-data plans). When $r=n/N$ is not small, two draws share a fraction ${\approx}r$ of their images, the same image is matched again, and the variance is biased low. We re-estimate each floor with pools of $N/2$ and $N/4$, fit $V(n,r)=V_\infty(n)(1-br-gr^2)$ jointly over $n$ ($b,g\ge0$, $r\le0.4$), and report $V_\infty$ for $r\le0.35$, propagating the uncertainty of $(b,g)$. The correction is at most $10\%$. CelebA and ImageNet ($N\ge160$k) need none.

\paragraph{Fits.} $d=-2/\text{slope}$ of a weighted least-squares fit of $\log V$ on $\log n$ for $n\ge64$, with errors scaled by the reduced $\chi^2$ (\cref{tab:floor}). MNIST is close to a pure power law. On natural images, the exponent drifts with $n$: fits starting at larger $n$ give larger $d$. This drift, and the wider range of $n$ reached by the data-to-data plans ($8192$ vs.\ $2048$), explain most of the gap between the two ImageNet estimates; on the common range $64\le n\le2048$, the data-to-data plans give $d=26.7\pm1.0$, against $24.9\pm1.1$ for the trained generator. At every $n$, the trained floor lies $1$--$4\%$ below the data-to-data floor (SVHN: up to $8\%$), so the floor is set by the data and the plan size rather than by the generator.

\paragraph{Majorant during training.} \Cref{fig:floor-majorant} follows, for each dataset and plan size $n$, the realized Majorize loss $\inner{c_\theta}{\pi}$ on the fresh plan of each step, which upper-bounds $F(\pi)$ and approaches it as the regression converges. It is divided by the floor $F(\mu_0\otimes \mu_1)=\E_\ell\Var(\mu_1\mid \ell)$ of the independent coupling, so that every curve starts near $1$. Each curve is one run (seed $0$) of the setup above: the loss on the $256$ matched pairs of each step is averaged over windows of $50$ steps and smoothed by a moving average over $5$ windows. The dashed lines are the floors $\E_{\mu_0}[\Var_\pi(x\mid z)]$ of the final models, estimated as above on the same finite pools and without the pool correction, so that they are directly comparable with the loss. The loss falls within a few hundred steps, then stays flat just above its floor, and the floor decreases with $n$ at the rates of \cref{fig:floor-scaling}.

\paragraph{Fit gap.} The gap between the final Majorize loss and the floor (solid and dashed lines in \cref{fig:floor-majorant}) is below $4\%$ for $n\le256$ on all datasets. At larger $n$, it grows for the class-conditional datasets ($8$--$9\%$ at $n{=}1024$, $14$--$16\%$ at $n{=}2048$) but not for the unconditional ones (at most $3.3\%$ up to $n{=}2048$). The fixed budget of $2.56$M regression pairs is spread over ${\approx}Kn$ conditional cells, ten times more for the class-conditional datasets at equal $n$, which may explain the difference.

\begin{table}[h]
\caption{Dimension $d=-2/\text{slope}$ of the variance floor of the fresh mini-batch coupling (fit on $n\ge64$, $\pm$ one standard error; in brackets, the range over fits starting at $n\ge32$, $64$ and $128$). Seed $0$; CIFAR-10: $3$ seeds for $n\ge256$.}
\label{tab:floor}
\centering\small
\begin{tabular}{@{}lllcc@{}}
\toprule
Dataset & Plans & $n$ (trained / data) & $d$, trained generator & $d$, data to data\\
\midrule
MNIST & per class & $4$--$2048$ / $4$--$1024$ & $14.4\pm0.7$ [$14.3$--$14.5$] & $14.2\pm0.9$ [$13.6$--$14.2$]\\
SVHN & per class & $4$--$2048$ / $4$--$1024$ & $13.0\pm0.6$ [$11.8$--$13.5$] & $13.4\pm0.9$ [$12.6$--$14.1$]\\
CelebA $32{\times}32$ & unconditional & $4$--$2048$ / $4$--$4096$ & $18.5\pm0.5$ [$17.2$--$19.4$] & $18.7\pm0.5$ [$17.8$--$19.4$]\\
CIFAR-10 & per class & $4$--$1024$ / $4$--$512$ & $23.5\pm1.5$ [$20.9$--$24.2$] & $22.3\pm2.7$ [$19.7$--$22.3$]\\
ImageNet $32{\times}32$ & unconditional & $4$--$2048$ / $4$--$8192$ & $24.9\pm1.1$ [$23.4$--$25.5$] & $28.1\pm0.9$ [$25.8$--$29.4$]\\
\bottomrule
\end{tabular}
\end{table}

\subsection{Stationarity gap with atomic noise on MNIST}\label{app:mnist-floor}

\begin{figure}[!ht]
\centering
\includegraphics[width=0.75\textwidth]{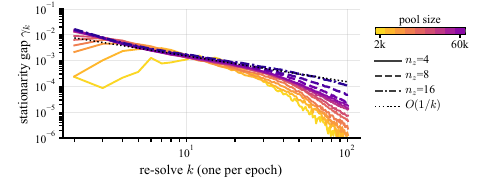}
\caption{Block re-assignment decrease, a lower bound on the stationarity gap $\gamma_k$, on unconditional MNIST with atomic noise: each image of a pool of $2$k to $60$k images owns $n_z{=}4$ noise vectors (color), $n_z{=}8$ (dashed; $30$k and $60$k images) or $n_z{=}16$ (dash-dot; $60$k images), and the capacity-$n_z$ assignment between noise vectors and images (\cref{app:persistent-alg}) is re-solved every epoch by blocks of 512 pairs; plotted: the decrease $\Delta^{\mathrm{block}}_k\le\gamma_k$ of its cost at the $k$-th re-solve (\cref{sec:convergence}); the axis label $\gamma_k$ stands for this lower bound. Dotted: $O(1/k)$ (\cref{thm:rate}). Details in \cref{app:mnist-floor}.}
\label{fig:gap-pool}
\end{figure}

\paragraph{Measuring the gap.} By \cref{prop:marginal-descent}(i), $\gamma_k=V_k-d_k^2$ requires the transport cost $d_k^2$ between the output and the data, which is not directly available from the sampled assignments. With atomic noise, a pool $\hat z_{1:n_zN}\sim \mu_0$ drawn once, in which each of $N$ images owns $n_z$ noise vectors (persistent assignments, \cref{app:persistent-alg}), the current coupling $\pi^k$ is a stored assignment between atoms and images, and $d_k^2$ is the cost of the same assignment re-solved for $\theta^k$. The optimal plan between these atomic marginals is itself an assignment, so every atom has a single target and the variance floor of \eqref{eq:floor} is zero. Our re-solves are computed by blocks: since the old assignment is feasible in each block, the decrease of the cost at a block re-solve satisfies $0\le\Delta^{\mathrm{block}}_k:=V_k-C^{\mathrm{block}}_k\le\gamma_k$. \Cref{fig:gap-pool} plots $\Delta^{\mathrm{block}}_k$, a lower bound on $\gamma_k$. On MNIST it decays at a rate close to $O(1/k)$, or faster once the generator fits the assignment and the plan stops changing; a certified value of $\gamma_k$ would require a full re-solve or a dual bound on $d_k^2$. With fresh noise, each $z$ is instead paired anew at every step: the coupling is an average of mini-batch plans that is never stored, its conditionals have a positive variance, and the realized loss $V_k$ cannot fall below this floor (\cref{sec:floor}). In terms of \cref{thm:rate}, fresh plans are a Minimize error $\delta_k$ that does not vanish, and the gap stalls instead of decaying: in the same experiment with the noise vectors re-drawn at every epoch, $\Delta^{\mathrm{block}}_k$ stays between $6.8\cdot10^{-3}$ and $7.1\cdot10^{-3}$ from $k{=}4$ to $k{=}100$, while it falls to $1.8\cdot10^{-5}$ for the persistent pool (below).

\paragraph{Setup.} \Cref{fig:gap-pool} uses unconditional MNIST ($28{\times}28$, pixels in $[-1,1]$, $60$k training digits) and a one-step generator, a convolutional network with $128$ channels and $8$ residual blocks at full resolution, fed a latent $z\in\R^{128}$; 2 seeds.

\paragraph{Stationarity gap.} For \cref{fig:gap-pool}, pools of $P$ images own $n_z$ noise vectors each. Every epoch, the capacity-$n_z$ assignment is re-solved exactly on reshuffled blocks of $256$ images, then every noise vector is used once, in shuffled batches of $256$; $100$ epochs. $\Delta^{\mathrm{block}}_k$ is the decrease of the matching cost at the $k$-th block re-solve, per noise vector and pixel, a lower bound on $\gamma_k$ (\cref{sec:convergence}). The slopes quoted in the text are least-squares fits of $\log\Delta^{\mathrm{block}}_k$ on $\log k$, from its peak to $k{=}100$: before the peak, the generator is too untrained for re-matching to change the cost. $n_z{=}4$: $-4.2$, $-3.3$, $-2.8$, $-2.5$, $-2.3$, $-2.1$, $-1.9$, $-1.8$, $-1.8$ for $P=2$, $5$, $10$, $15$, $20$, $30$, $40$, $50$, $60$k; $n_z{=}8$: $-1.7$ and $-1.4$ for $P=30$ and $60$k; $n_z{=}16$: $-1.2$ for $P=60$k. \emph{Fresh-noise control} (\cref{sec:convergence}): the same protocol with $n_z{=}4$ and $P{=}60$k, but the $4P$ noise vectors are re-drawn at every epoch. The decrease is measured on the noise vectors of the previous epoch before they are discarded, and the new ones receive an exact capacity-$4$ plan on blocks of $256$ images. Both runs start at the same gap ($1.4\cdot10^{-2}$ at $k{=}1$, mean of $2$ seeds). With fresh noise, $\Delta^{\mathrm{block}}_k$ stays between $6.8\cdot10^{-3}$ and $7.1\cdot10^{-3}$ from $k{=}4$ to $k{=}100$, and $58\%$ of the noise vectors still change image at the last re-solve; with the persistent pool, $\Delta^{\mathrm{block}}_k$ ends at $1.8\cdot10^{-5}$ and $0.8\%$ of the noise vectors change image.

\paragraph{Results.} $\Delta^{\mathrm{block}}_k$ first rises while the generator is untrained, then decays. On small pools, the generator fits the assignment within a few epochs, the assignment freezes, and $\Delta^{\mathrm{block}}_k$ falls much faster than $O(1/k)$ (it is zero once no noise vector changes image). As the pool, and with it the matching problem, grows, the plan keeps changing for more epochs and the decay slows: the log-log slope after the peak goes from $-4.2$ with $2$k images to $-1.8$ with $60$k, and to $-1.4$ with $n_z{=}8$ noise vectors per image (\cref{fig:gap-pool}). Since $\Delta^{\mathrm{block}}_k\le\gamma_k$, these slopes describe the diagnostic, not the rate of \cref{thm:rate}.

\subsection{Marginal admissibility on the 2D suite}\label{app:admissibility}

\Cref{fig:admissibility} (end of \cref{sec:related}) compares the hard branch, which returns an admissible coupling at every iterate, with soft steps on MMD and Sinkhorn penalties, which do not enforce the marginal and are not covered by \cref{prop:soft2hard}, and with rectified flow ($G\equiv0$), which does not correct it. One-step curves are scored on the raw weights of the network, and final values are means over iterations $3700$--$4000$ with $95\%$ intervals over $5$ seeds (two independent data samples give $.132$, $.175$ and $.036$ on \texttt{checkerboard}, \texttt{8gaussians} and \texttt{moons}). All one-step maps reach their plateau within a few hundred iterations. With the hard Minimize step, the plateau is $.162\pm.011$, $.181\pm.004$ and $.071\pm.004$. W-Flow (drifting with the Sinkhorn potential) ends above it on all three targets, at $.196\pm.007$, $.188\pm.004$ and $.095\pm.005$, and drifting with the MMD potential far above ($.258$, $.313$, $.169$). One-step MMC with the debiased step (repulsion, $m{=}1$) ends at $.157\pm.006$, $.174\pm.005$ and $.068\pm.004$: below the hard step alone on every target, as the bias of fresh plans predicts (\cref{sec:floor}), but within its $95\%$ intervals. Scoring on averaged weights (EMA, decay $0.999$, as in the reference implementation of W-Flow) lowers every plateau and keeps the order (W-Flow $.169$, $.180$, $.086$; debiased step $.141$, $.163$, $.061$), but delays the decrease by about $2000$ iterations, since the average starts from the initial weights. For flow maps, the two methods coincide in the first round. Afterwards, rectified flow inherits the marginal error of its first round and stays flat, while re-projecting each rectified coupling onto $\Cpl$ keeps reducing it ($.225\to.158$, $.223\to.185$, $.131\to.079$ at $4000$ iterations).

\input{sections/appendix_imagenet}

\section{Time-series generation}\label{app:ts}

\paragraph{Data and metrics.} We follow the protocol and code of \citet{yuan2024diffusionts}. Each series is cut into all stride-1 windows of length $L$ (24 in \cref{tab:ts}; 64, 128, 256 for the long-window study on ETTh and Energy), min-max scaled per channel, and mapped to $[-1,1]$ for training. Generated sets have as many windows as the training set and are compared with it. The discriminative score trains a GRU with hidden size $d/2$ for 2000 iterations on an 80/20 split of real and generated windows and reports $\lvert\mathrm{acc}-0.5\rvert$ \citep{yoon2019timegan}. The predictive score trains a GRU forecaster on generated data and tests it on real data. Context-FID is the Fréchet distance between TS2Vec embeddings \citep{yue2022ts2vec,jeha2022psagan}, with the encoder retrained at every evaluation. The correlational score is the error of cross-channel correlations. Each metric is averaged over 5 evaluation iterations, and we report the mean and standard deviation over training seeds: 5 in \cref{tab:ts,tab:ts-corr}, each the average of two independent sample draws, and 3 elsewhere. To check the evaluation pipeline, we re-ran the official Diffusion-TS code with one seed. It gives discriminative scores $.008/.103/.082/.022/.126/.183$ (Sines/Stocks/ETTh/MuJoCo/Energy/fMRI), close to the published $.006/.067/.061/.008/.122/.167$.

\paragraph{Networks and training.} All flows use the Diffusion-TS transformer with its per-dataset configuration: an encoder--decoder with timestep-conditioned layer norms and interpretable trend (polynomial) and seasonal (top-$k$ Fourier) heads, whose sum is read as the prediction $\hat x_1(x_t,t)$ of the clean sample. The flow time $t\in[0,1]$ is fed as the diffusion timestep $1000t$. All flows minimize $\norm{\hat x_1(x_t,t)-x_1}^2$ on the linear interpolation $x_t=(1-t)z+tx_1$ with $t\sim\mathcal U[0,1]$, using Adam (learning rate $5\cdot10^{-4}$, 500 warm-up steps, cosine decay), batch size 256, gradient clipping at 1, and an EMA of rate $0.999$. The number of steps is the Diffusion-TS training budget of each dataset (10k--25k).

\paragraph{Sampling.} The velocity is $v=(\hat x_1-x)/(1-t)$. Full-resolution samples integrate it with dopri5 (relative and absolute tolerance $10^{-5}$) up to $t=0.95$ and output $\hat x_1$ there, which costs ${\approx}180$--$245$ evaluations (100--160 for ReFlow). Integrating closer to $t=1$ amplifies the network error through the factor $(1-t)^{-1}$ and removes high frequencies: on fMRI, OT-CFM scores $.065$ with 100 Euler steps, $.338$ with dopri5 to $t=0.999$, and $.061$ to $t=0.95$. Few-step samples use plain Euler steps, the last of which outputs $\hat x_1$.

\paragraph{MMC with fresh noise (\cref{tab:ts}).} Flow matching transports $\mu_0$ to $\mu_1$ under any coupling of the two, so the variance floor of fresh plans does not bias a flow map's marginal; it only affects how straight the flow is. \cref{tab:ts} therefore uses fresh noise rather than a persistent pool. Every 32 training steps, 8192 fresh noise vectors are integrated with 5 Euler steps of the EMA flow, and their endpoints are matched to 8192 training windows (each window drawn equally often, up to one) by the Hungarian algorithm in blocks of 2048. Every pair is regressed exactly once. The first 1000 steps match the noise itself, as OT-CFM does. The next pool is built on a separate CUDA stream from a snapshot of the EMA while the network trains on the current one, so plans are at most 64 steps old.

\emph{Wall-clock.} On an idle RTX A6000, a training step takes $0.08$, $0.10$ and $0.12$\,s on ETTh, Energy and fMRI, against $0.056$--$0.063$, $0.072$--$0.097$ and $0.083$--$0.108$\,s for OT-CFM (two benchmark runs; OT-CFM solves its assignment on the CPU at every step), i.e.\ $1.3$--$1.5\times$, $1.0$--$1.4\times$ and $1.1$--$1.4\times$ OT-CFM. Most of the overhead is the endpoint integration: with 20 Euler steps, a step costs $1.6$--$2.5\times$ OT-CFM at blocks of 256 and $2.2$--$2.8\times$ at blocks of 2048, where building a pool takes longer than training on one.

\emph{Endpoint solver and block size.} Scored on the endpoints of the evaluation solver (dopri5, tolerance $10^{-5}$, to $t=0.95$), the block plans computed from 20 Euler steps cost at most $0.3\%$ more than the exact ones, and those from 5 Euler steps at most $1.5\%$ (blocks of 256, trained seed-0 models); an adaptive solver (dopri5, tolerance $10^{-3}$) needs 57--90 evaluations to match 20 Euler steps. In two-seed pilots, 5 and 20 Euler steps showed no consistent difference in any metric, at blocks of 256 or of 2048, while 20 steps doubled the training time at blocks of 2048. Blocks of 2048 lower the matched cost by 28--67\% relative to blocks of 256 (fMRI: 3\%) for 0.4--1.0\,s per pool on 8 CPU threads. Over 5 seeds, MMC as in \cref{tab:ts} has a lower Context-FID than the variant at OT-CFM's plan size (blocks of 256, 20 Euler steps) on ETTh ($.010{\pm}.000$ against $.014{\pm}.001$; in the pilots, this gain follows the block size, not the number of Euler steps) and on Stocks ($.004$ against $.006$); their other discriminative and Context-FID scores agree within one standard deviation. With fresh noise, MMC matches the persistent pool below ($n_z{=}8$, decoupled; 5 seeds): its discriminative score is lower on Sines, Stocks and MuJoCo and within one standard deviation elsewhere, and its Context-FID is within $.001$.

\paragraph{One-step MMC (\cref{tab:ts}).} The one-step row trains $T_\theta(z)$, the same transformer evaluated at $t=0$, with the debiased Majorize step \eqref{eq:debiased}. At every training step, $n=256$ fresh noise vectors are pushed through the network, and $4n$ fresh data windows and $4n$ outputs of independent noise (without gradient) are drawn. Exact plans with $m=4$ partners per output (network simplex) match the outputs to the windows (attraction) and to the independent outputs (repulsion), and the loss is the attraction minus the repulsion. Network, optimizer, batch size, EMA and step budget are those of the flows, and each seed is scored on two independent sample sets. Without the repulsion (attraction only, fresh plans of 256, $m=1$; \cref{tab:ts-few}), the same one-step training reaches discriminative scores of $.012/.076/.135/.358/.500/.366$ (Sines/Stocks/ETTh/MuJoCo/Energy/fMRI; 3 seeds, Energy raw); with it, $.006/.015/.006/.006/.357/.051$ (Energy raw; $.262$ snapped). Unlike the teacher-free one-step rows of \cref{tab:ts-few}, it beats the teacher-based ReFlow and distillation on ETTh (discriminative score $.006$ against $.012$--$.013$, Context-FID $.013$ against $.032$--$.033$), on MuJoCo ($.006$ against $.012$--$.016$) and on fMRI ($.051$ against $.092$--$.116$). It is worse on Energy (raw $.357$ against $.147$--$.213$) and in the Context-FID of MuJoCo ($.026$ against $.020$--$.021$) and fMRI ($.136$ against $.110$--$.115$). On Energy, its Context-FID ($.029$) is close to the flows' and its correlational score ($.516$, \cref{tab:ts-corr}) is the lowest of all models, so the discriminator detects a defect that these two metrics miss.

\paragraph{Samples.} The flow map reproduces the shape of the real windows on every dataset. The one-step map stays within the range of the data but adds high-frequency noise to the smooth series. Over all windows and channels, the mean absolute second difference of its windows is $23$ and $26$ times that of the real windows on Sines and MuJoCo, $2.5$ times on Stocks, and $0.9$--$1.5$ times on ETTh, Energy and fMRI; for the flow map, the ratio is $0.7$--$1.6$ on all six. The discriminative score does not detect this noise: the one-step map scores $.006$ on both Sines and MuJoCo.

\paragraph{Baselines.} OT-CFM matches each batch of 256 noise vectors to 256 data windows with the Hungarian algorithm \citep{tong2024improvinggeneralizingflowbasedgenerative,pooladian2023multisample}; I-CFM pairs them independently. ReFlow \citep{liu2023flow} is initialized from the OT-CFM teacher of the same seed and trained on $\max(4N,40\text{k})$ pairs (noise, teacher endpoint with 100 Euler steps); distillation regresses a one-step network on the same pairs. The one-step MM generators draw fresh noise at every step, match the generated batch to a data batch with the Hungarian algorithm, in $\ell_2$ or in a joint space of $\ell_2$ and time-series features (a SimCLR-type 1-D encoder, distinct from the evaluation's TS2Vec), and regress on the matches. The drift variant regresses instead on a drift target (attraction to the matched data plus entropic self-repulsion), in the spirit of the soft Minimize step of \cref{prop:soft}.

\begin{table}[h]
\caption{Discriminative score with few sampling steps ($L=24$; 3 seeds). $^\dagger$Needs an OT-CFM teacher. Bold: best per block.}
\label{tab:ts-few}
\centering\small\setlength{\tabcolsep}{4pt}
\begin{tabular}{@{}lcccccc@{}}
\toprule
& Sines & Stocks & ETTh & MuJoCo & Energy & fMRI\\
\midrule
\multicolumn{7}{@{}l}{\textit{4 Euler steps}}\\
OT-CFM & $.005{\pm}.002$ & $\mathbf{.009}{\pm}.001$ & $.059{\pm}.010$ & $.037{\pm}.000$ & $.299{\pm}.007$ & $.455{\pm}.028$ \\
ReFlow$^\dagger$ & $.005{\pm}.003$ & $.016{\pm}.002$ & $\mathbf{.011}{\pm}.003$ & $.014{\pm}.007$ & $\mathbf{.118}{\pm}.030$ & $\mathbf{.094}{\pm}.027$ \\
MM, frozen $n_z{=}1$ & $\mathbf{.003}{\pm}.001$ & $.012{\pm}.005$ & $.017{\pm}.002$ & $\mathbf{.010}{\pm}.003$ & $.344{\pm}.030$ & $.484{\pm}.003$ \\
MM, $n_z{=}1$ & $.009{\pm}.004$ & $.020{\pm}.006$ & $.032{\pm}.003$ & $.018{\pm}.001$ & $.288{\pm}.009$ & $.467{\pm}.028$ \\
MM, $n_z{=}8$ & $.006{\pm}.001$ & $.009{\pm}.003$ & $.039{\pm}.036$ & $.015{\pm}.003$ & $.299{\pm}.004$ & $.458{\pm}.012$ \\
\midrule
\multicolumn{7}{@{}l}{\textit{1 step}}\\
OT-CFM & $.016{\pm}.002$ & $.104{\pm}.004$ & $.239{\pm}.021$ & $.234{\pm}.015$ & $.500{\pm}.000$ & $.324{\pm}.105$ \\
Distillation$^\dagger$ & $.008{\pm}.002$ & $\mathbf{.013}{\pm}.002$ & $.013{\pm}.003$ & $\mathbf{.012}{\pm}.006$ & $.213{\pm}.035$ & $.116{\pm}.042$ \\
ReFlow$^\dagger$ & $.006{\pm}.001$ & $.021{\pm}.009$ & $\mathbf{.012}{\pm}.002$ & $.016{\pm}.004$ & $\mathbf{.147}{\pm}.039$ & $\mathbf{.092}{\pm}.036$ \\
One-step MM ($\ell_2$) & $.012{\pm}.004$ & $.076{\pm}.018$ & $.135{\pm}.005$ & $.358{\pm}.020$ & $.500{\pm}.000$ & $.366{\pm}.095$ \\
One-step MM (features) & $.011{\pm}.004$ & $.172{\pm}.069$ & $.169{\pm}.009$ & $.291{\pm}.026$ & $.488{\pm}.017$ & $.414{\pm}.054$ \\
One-step drift & $.016{\pm}.004$ & $.219{\pm}.036$ & $.305{\pm}.011$ & $.318{\pm}.024$ & $.467{\pm}.004$ & $.500{\pm}.000$ \\
MM, frozen $n_z{=}1$ & $\mathbf{.004}{\pm}.002$ & $.020{\pm}.015$ & $.059{\pm}.006$ & $.068{\pm}.007$ & $.381{\pm}.010$ & $.471{\pm}.035$ \\
MM, $n_z{=}1$ & $.009{\pm}.004$ & $.042{\pm}.014$ & $.094{\pm}.014$ & $.143{\pm}.016$ & $.500{\pm}.000$ & $.361{\pm}.056$ \\
MM, $n_z{=}8$ & $.008{\pm}.004$ & $.025{\pm}.007$ & $.074{\pm}.010$ & $.136{\pm}.007$ & $.500{\pm}.000$ & $.329{\pm}.025$ \\
\bottomrule
\end{tabular}
\end{table}

\paragraph{Few steps and one-step maps (\cref{tab:ts-few}).} Among teacher-free methods, the MM flow with a persistent noise pool is far straighter than OT-CFM on the low-dimensional datasets (one step on ETTh: $.074$ vs.\ $.239$). The frozen $n_z{=}1$ plan is the straightest, at the price of failing in high dimension (below). The teacher-based ReFlow and distillation remain best at one to four steps. One-step maps trained by mini-batch MM with attraction only never matched distillation, and feature-space matching made their samples easier, not harder, to detect; the repulsion of \eqref{eq:debiased} removes this gap on most datasets (one-step MMC, \cref{tab:ts}).

\begin{table}[h]
\caption{Block scheme and bank size ($L=24$; 3 seeds). Discriminative score with the adaptive solver / 100 Euler steps. The last column snaps the discrete Energy channels (see below). Bottom: fraction of the plan re-assigned per refinement at the end of training.}
\label{tab:ts-ablation}
\centering\footnotesize\setlength{\tabcolsep}{3pt}
\begin{tabular}{@{}lccccccc@{}}
\toprule
Scheme & Sines & Stocks & ETTh & MuJoCo & Energy & fMRI & Energy (snapped)\\
\midrule
frozen, $n_z{=}1$ & $.008/.006$ & $.012/.016$ & $.007/.011$ & $.037/.010$ & $.267/.231$ & $.235/.367$ & $.043/.099$ \\
decoupled, $n_z{=}1$ & $.007/.007$ & $.014/.015$ & $.005/.006$ & $.015/.009$ & $.174/.145$ & $.048/.289$ & $.041/.042$ \\
decoupled, $n_z{=}8$ & $.005/.006$ & $.010/.017$ & $.007/.005$ & $.008/.010$ & $.118/.084$ & $.041/.077$ & $.039/.045$ \\
\midrule
re-assigned (frozen, $n_z{=}1$) & $.06$ & $.19$ & $.07$ & $.01$ & $.00$ & $.00$ & \\
re-assigned (decoupled, $n_z{=}1$) & $.94$ & $.87$ & $.97$ & $.93$ & $.97$ & $.92$ & \\
\bottomrule
\end{tabular}
\end{table}

\begin{table}[h]
\caption{Correlational score (error of cross-channel correlations; lower is better), full resolution ($L=24$; adaptive solver for the flows, one network evaluation for MMC (one step); models as in \cref{tab:ts}: 5 seeds, each the average of two sample draws; Energy snapped). Published rows: values and 95\% intervals from \citet{yuan2024diffusionts}; $^\ddagger$raw. $^\dagger$Needs an OT-CFM teacher. Bold: best of our models.}
\label{tab:ts-corr}
\centering\small\setlength{\tabcolsep}{4pt}
\begin{tabular}{@{}lcccccc@{}}
\toprule
& Sines & Stocks & ETTh & MuJoCo & Energy & fMRI\\
\midrule
TimeGAN (published) & $.045{\pm}.010$ & $.063{\pm}.005$ & $.210{\pm}.006$ & $.886{\pm}.039$ & $4.010{\pm}.104^{\ddagger}$ & $23.502{\pm}.039$ \\
Diffusion-TS (published) & $.015{\pm}.004$ & $.004{\pm}.001$ & $.049{\pm}.008$ & $.193{\pm}.027$ & $.856{\pm}.147^{\ddagger}$ & $1.411{\pm}.042$ \\
I-CFM & $\mathbf{.016}{\pm}.002$ & $.011{\pm}.003$ & $.027{\pm}.003$ & $.199{\pm}.005$ & $.632{\pm}.027$ & $\mathbf{.852}{\pm}.007$ \\
OT-CFM & $\mathbf{.016}{\pm}.001$ & $.007{\pm}.002$ & $.027{\pm}.001$ & $.203{\pm}.006$ & $.650{\pm}.023$ & $.855{\pm}.011$ \\
ReFlow$^\dagger$ & $\mathbf{.016}{\pm}.001$ & $.007{\pm}.002$ & $.027{\pm}.001$ & $.202{\pm}.012$ & $.707{\pm}.036$ & $.939{\pm}.003$ \\
MMC (flow map) & $\mathbf{.016}{\pm}.002$ & $\mathbf{.006}{\pm}.001$ & $.027{\pm}.002$ & $.191{\pm}.003$ & $.670{\pm}.069$ & $.903{\pm}.017$ \\
MMC (one step) & $\mathbf{.016}{\pm}.001$ & $.011{\pm}.002$ & $\mathbf{.025}{\pm}.002$ & $\mathbf{.190}{\pm}.006$ & $\mathbf{.516}{\pm}.045$ & $.958{\pm}.017$ \\
\bottomrule
\end{tabular}
\end{table}

\paragraph{Correlational score (\cref{tab:ts-corr}).} All flows reproduce cross-channel correlations far better than TimeGAN. Compared with the published Diffusion-TS, they are better on ETTh, Energy and fMRI, comparable on Sines and MuJoCo, and slightly worse on Stocks. Among the flows, MMC is best on Stocks and MuJoCo, tied on Sines and ETTh, and between OT-CFM and ReFlow on Energy and fMRI, where I-CFM and OT-CFM are best. The one-step MMC is best on ETTh, MuJoCo and Energy and worst on fMRI.

\paragraph{Discrete channels of Energy.} Two of the 28 Energy channels are discrete: \emph{lights} takes 8 values and is exactly zero 77\% of the time, and \emph{Appliances} lies on a 10\,Wh grid. Continuous flows spread these values, and the discriminator exploits it: OT-CFM and I-CFM reach $.04$--$.07$ on two seeds and fail at ${\approx}.25$ on the third. Snapping these two channels to the nearest level observed in the training set at decoding, the analogue of rounding generated images to integer intensities, is applied to every method in \cref{tab:ts-snap}. It removes the seed failures and leaves Diffusion-TS unchanged at $L=24$. \cref{tab:ts} reports snapped Energy scores for our flows; the published Diffusion-TS values are raw, and snapping our Diffusion-TS run changes it little at $L=24$ ($.126\to.131$). Snapping does hurt Diffusion-TS at $L=128$ ($.174\to.299$), so \cref{tab:ts-long} reports raw scores.

\begin{table}[h]
\caption{Energy ($L=24$) with the two discrete channels snapped at decoding (3 seeds; Diffusion-TS: our 1-seed run). $^\dagger$Needs an OT-CFM teacher.}
\label{tab:ts-snap}
\centering\small
\begin{tabular}{@{}lccc@{}}
\toprule
& Discriminative & Context-FID & Correlational\\
\midrule
Diffusion-TS & $.131$ & $.094$ & $.824$ \\
I-CFM & $.046{\pm}.004$ & $.020{\pm}.001$ & $.644{\pm}.059$ \\
OT-CFM & $.049{\pm}.003$ & $.021{\pm}.002$ & $.682{\pm}.055$ \\
ReFlow$^\dagger$ & $.056{\pm}.011$ & $.023{\pm}.002$ & $.720{\pm}.043$ \\
MM, frozen $n_z{=}1$ & $.043{\pm}.005$ & $.019{\pm}.001$ & $\mathbf{.607}{\pm}.052$ \\
MM, $n_z{=}1$ & $.041{\pm}.003$ & $.017{\pm}.001$ & $.613{\pm}.038$ \\
MM, $n_z{=}8$ & $\mathbf{.039}{\pm}.000$ & $\mathbf{.017}{\pm}.001$ & $.682{\pm}.021$ \\
\bottomrule
\end{tabular}
\end{table}

\begin{table}[h]
\caption{Long windows, full resolution (adaptive solver; 25k training steps; raw samples). Mean${\pm}$std over 3 seeds; $^\ast$fewer seeds. Published Diffusion-TS: its paper's long-window table (95\% interval). $^\dagger$Needs an OT-CFM teacher.}
\label{tab:ts-long}
\centering\small\setlength{\tabcolsep}{4pt}
\begin{tabular}{@{}lcccccc@{}}
\toprule
& ETTh 64 & ETTh 128 & ETTh 256 & Energy 64 & Energy 128 & Energy 256\\
\midrule
\multicolumn{7}{@{}l}{\textit{Discriminative score}}\\
Diffusion-TS (published) & $.106{\pm}.048$ & $.144{\pm}.060$ & $.060{\pm}.030$ & $.078{\pm}.021$ & $.143{\pm}.075$ & $.290{\pm}.123$ \\
I-CFM & $.013{\pm}.002$ & $\mathbf{.027}{\pm}.008$ & $.048{\pm}.011$ & $.183{\pm}.020$$^\ast$ & $.437{\pm}.008$$^\ast$ & $.434{\pm}.001$$^\ast$ \\
OT-CFM & $.013{\pm}.006$ & $.033{\pm}.013$ & $.056{\pm}.010$ & $.211{\pm}.033$ & $.360{\pm}.032$$^\ast$ & $.443{\pm}.031$ \\
ReFlow$^\dagger$ & $.023{\pm}.004$ & $.089{\pm}.025$ & $.078{\pm}.004$ & $\mathbf{.120}$$^\ast$ & $.397{\pm}.014$$^\ast$ & $.433$$^\ast$ \\
MM, $n_z{=}8$ & $\mathbf{.009}{\pm}.002$ & $.030{\pm}.014$ & $\mathbf{.041}{\pm}.013$ & $.266{\pm}.012$$^\ast$ & $\mathbf{.346}{\pm}.028$$^\ast$ & $\mathbf{.333}$$^\ast$ \\
\midrule
\multicolumn{7}{@{}l}{\textit{Context-FID}}\\
Diffusion-TS (published) & $.631{\pm}.058$ & $.787{\pm}.062$ & $.423{\pm}.038$ & $.135{\pm}.017$ & $.087{\pm}.019$ & $.126{\pm}.024$ \\
I-CFM & $.074{\pm}.005$ & $.121{\pm}.010$ & $.245{\pm}.025$ & $.073{\pm}.003$$^\ast$ & $.138{\pm}.001$$^\ast$ & $.194{\pm}.011$$^\ast$ \\
OT-CFM & $.069{\pm}.004$ & $.126{\pm}.007$ & $.231{\pm}.017$ & $.069{\pm}.008$ & $.138{\pm}.001$$^\ast$ & $.187{\pm}.039$ \\
ReFlow$^\dagger$ & $.081{\pm}.006$ & $.158{\pm}.004$ & $.299{\pm}.013$ & $.065$$^\ast$ & $.138{\pm}.003$$^\ast$ & $.176$$^\ast$ \\
MM, $n_z{=}8$ & $\mathbf{.036}{\pm}.001$ & $\mathbf{.070}{\pm}.004$ & $\mathbf{.167}{\pm}.001$ & $\mathbf{.049}{\pm}.001$$^\ast$ & $\mathbf{.079}{\pm}.004$$^\ast$ & $\mathbf{.125}$$^\ast$ \\
\bottomrule
\end{tabular}
\end{table}

\paragraph{Long windows (\cref{tab:ts-long}).} We use the same networks as for $L=24$. On ETTh, every flow is well below the published Diffusion-TS. MMC has the best Context-FID at every length and keeps its few-step advantage over OT-CFM: with 4 steps its Context-FID is about half of OT-CFM's, although ReFlow is better still. Energy is the hard case. Larger networks (width up to 256, or deeper) and longer training keep lowering Context-FID, down to $.027$ at $L=128$, but not the discriminative score, which plateaus after ${\approx}50$k steps. Their samples are also closer to the training windows than a new real window would be, as are those of Diffusion-TS; Energy at $L=128$ contains only ${\approx}150$ non-overlapping windows. Loss variants (an $\ell_1$ objective, the Fourier loss of Diffusion-TS) and dropout did not help. With 50k steps, MMC improves on OT-CFM at $L=64$, ties at $L=128$ and trails at $L=256$. It has the best Context-FID at every length, below Diffusion-TS, but its discriminative score remains above Diffusion-TS. At $L=64$, the 25k-step models score better after snapping than the 50k-step ones, so the best training length depends on $L$; we did not tune it per length.

\input{sections/appendix_rl}

\input{sections/appendix_samples}

%% file: sections/appendix_imagenet.tex
\providecommand{\IMtbd}{\textcolor{red}{\textit{tbd}}}

\section{ImageNet \texorpdfstring{$256\times256$}{256x256}}\label{app:imagenet}

\begin{figure}[h]
\centering
\includegraphics[width=0.6\textwidth]{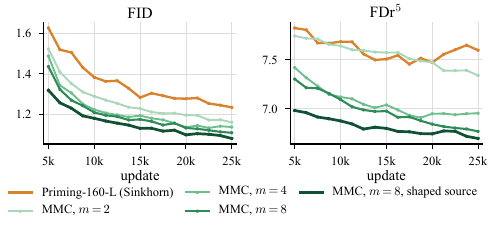}
\caption{ImageNet $256\times256$, L-scale runs of \cref{tab:imagenet} (post-training of Priming-L-160): in-training evaluation of the EMA weights (one seed, $50$k images every $1250$ updates; at $25$k these read $0.045$--$0.075$ above the official evaluator in FID). Orange: Sinkhorn post-training of Priming, rerun; greens: MMC with $m{=}2$, $4$ and $8$ targets per atom; darkest: $m{=}8$ with the shaped source.}
\label{fig:imagenet}
\end{figure}

\paragraph{Evaluation.} Final checkpoints are scored with the official evaluator of \citet{park2026are}: EMA weights, one sampling step, no guidance, $50$k images for each of the sampling seeds $1,2,3$ (4 ranks, batch 32, which fixes the sample stream). FID uses FP32 Inception features of rounded 8-bit images against the reference statistics of the evaluator. FDr$^5$ averages, over five frozen encoders (Inception, CLIP, DINOv2, SigLIP, MAE), the Fréchet distance divided by a fixed per-encoder normalizer ($1.68$, $5.60$, $14.19$, $0.60$, $0.04$), on float images. Training evaluates the online and EMA weights every $1250$ updates with one seed of $50$k images through a BF16 path. At $25$k updates, these in-training scores read $0.01$--$0.03$ above the official ones in FID for B-160 (Sinkhorn: $1.375$ vs.\ $1.365$; per feature: $1.286$ vs.\ $1.257$) and $0.005$--$0.015$ in FDr$^5$. For the L-160 runs of \cref{fig:imagenet}, they read $0.045$--$0.075$ above in FID and within $0.035$ of the official FDr$^5$, in either direction.

\paragraph{Sinkhorn baseline.} We run the released post-training configuration of Priming-B-160 unchanged, on 8 H100 GPUs. Each update uses $16$ classes with $64$ generated images each ($1024$ in total) and $128$ real images per class for the cross term. The self term uses $64$ independent generated images per class. Features come from $97$ maps (13 ConvNeXt, 84 ResNet-MAE) with calibrated weights and bandwidths. For each feature and class, the transport plan is entropic, with a mixture of regularizations ($\epsilon\in\{0.001,0.01\}$ with weights $0.75,0.25$), and the loss coefficient is $\kappa=5$. Optimization uses AdamW with learning rate $10^{-5}$ for $25$k updates and EMA $0.999$. Training takes ${\approx}15$\,h.

\paragraph{MMC.} Only the loss changes. Atoms are persistent within a round: atom $s$ of round $r$ is the noise $z=\varepsilon(\mathrm{seed},r,s)$, generated from a counter-based hash, and repulsion atoms use a separate key. A round lasts $250$ updates ($125$ during the first $1000$ updates, when the generator moves fastest), and each class receives $256$ atoms per round. At the start of a round, the generator is frozen. For each class, we compute the outputs of its $256$ atoms, the features of $256m$ real images and of the outputs of $256m$ repulsion atoms, and solve both exact plans of \eqref{eq:debiased} on the summed cost (TF32 matrix products; the partners are identical to those of an FP32 cost). Each update then takes $64$ atoms per class, their $4\times64$ targets and their $4\times64$ repulsion atoms. The repulsion samples $x'$ are recomputed with the current generator, without gradient. With per-feature plans, each update also re-solves the $97\times16\times2$ plans of size $256\times256$ (replicated rows) on FP32 costs from the current features, with scipy's \texttt{linear\_sum\_assignment} in a thread pool. The resulting gradient treats all plans as constants, which is the gradient of the matched cost wherever the optimal plan is unique. Memory is $72$ of $80$\,GB per GPU, and training takes ${\approx}38$\,h ($5.2$\,s per update, of which $2.2$\,s for the round-start matching). A round recomputes the features of over two million images and solves $2000$ problems of size $256\times1024$ (targets and repulsion samples) in $9$ minutes on $8$ H100 GPUs, and matching lowers the cost by $27\%$ relative to a random assignment. The per-feature plans raise the time of an update, excluding the round-start matching, from $2.37$\,s to $2.98$\,s.

\paragraph{Attraction alone is mode-seeking.} Our first attempt kept the Sinkhorn loss and added the regression on matched pairs, $\frac{\lambda}{B}\sum_ic(x_i,y_{\sigma(i)})$. At $\lambda=\frac13$, precision rises from $.79$ to $.86$ and recall drops from $.58$ to $.47$ within $3.75$k updates (online weights). At $\lambda=0.03$, the FID is worse on each of the three seeds ($1.401{\pm}.019$ vs.\ $1.365{\pm}.023$ for the Sinkhorn rerun), and FDr$^5$ does not change ($11.210$ vs.\ $11.218$). The matched cost plateaus at ${\approx}0.30$ while the Sinkhorn discrepancy decays to $0.006$, so the pairing term dominates late in training although its minimizer is not $\mu_1$. This is the variance floor of \cref{sec:algorithm}: images have $6.5$M feature dimensions in total, two independent samples of the same law stay far apart, and the regression pulls each output towards the barycenter of its targets. We therefore train with the debiased step \eqref{eq:debiased} alone, class by class, scaled by Priming's weight $\kappa$ and with repulsion samples $x'=T_\theta(z',\ell)$ of the same class. During training, the matched attraction is $0.270$ and the repulsion $0.259$: the two costs are close, and only their difference responds to $\nu_k\neq \mu_1$. Their ratio ($96\%$) is not an estimate of the conditional-variance floor of \eqref{eq:floor}.

\paragraph{Joint and per-feature plans.} To isolate the effect of the plan, we froze the final $m{=}4$ model (joint plans) and measured, on $48$ classes, the costs reached by several plans for the same atoms, targets and repulsion samples ($256$ atoms against $1024$ partners per class; \cref{tab:imagenet-plans}). The \emph{net-force energy} is the mean over atoms of $\sum_f\norm{\bar y_f-\bar x'_f}^2$. Here $\bar y_f$ and $\bar x'_f$ are the plan-weighted means of the matched targets and repulsion samples in the scaled feature space $f$, so the energy is the squared norm of the per-sample feature-space gradient of the debiased loss. Per-feature plans lower both the matched cost and this energy. The forces of the Sinkhorn baseline, computed on its own mini-batches ($64$ atoms against $128$ reals and $64$ repulsion samples), are much noisier. Yet the baseline was better than the joint plan on FDr$^5$, so per-sample noise is not what limits the joint plan; the matched cost is.

\begin{table}[h]
\caption{Matched cost and net-force energy of different plans on the frozen final $m{=}4$ model ($48$ classes).}
\label{tab:imagenet-plans}
\centering\small
\begin{tabular}{@{}lcc@{}}
\toprule
Plan & Matched cost & Net-force energy\\
\midrule
Random assignment & $.429$ & $.108$\\
Joint exact plan (training, $m{=}4$) & $.300$ & $.087$\\
Per feature, within each update's partners (training) & $.272$ & $.081$\\
Per feature, over all $1024$ partners & $.260$ & $.078$\\
\midrule
Sinkhorn baseline, entropic & $.284$ & $.148$\\
Sinkhorn baseline mini-batch, exact per feature & $.282$ & $.237$\\
\bottomrule
\end{tabular}
\end{table}

\paragraph{Gaussian check of \cref{prop:debias}.} Let $z,y\sim\mathcal N(0,I_{16})$, let the model be $x=s\,z$ with solution $s=1$, and let $c(x,y)=\norm{x-y}^2/16$. A proper loss has $\E\,\partial_s\hat L=0$ at $s=1$ and $\E\,\partial_s\hat L<0$ at $s=0.7$, i.e.\ it expands a contracted model. \Cref{tab:imagenet-toy} reports Monte Carlo estimates with plans held fixed (standard errors ${\lesssim}0.005$). The attraction alone contracts the model even when it is already too narrow. The debiased loss is unbiased at $s=1$ and expands the model at $s=0.7$. Building the repulsion on smaller blocks than the attraction breaks the symmetry of \cref{prop:debias}(i) and over-disperses. The limit $\epsilon\to\infty$ (product coupling, squared cost) only matches means and gives no signal on the scale. The attraction bias decays slowly with the block size $n$: $+1.26$, $+1.00$, $+0.80$, $+0.64$ for $n=16$, $64$, $256$, $1024$, while the debiased loss stays within $0.03$ of zero.

\begin{table}[h]
\caption{Expected scale gradient $\E\,\partial_s\hat L$ in the Gaussian check (blocks of $512$ unless stated).}
\label{tab:imagenet-toy}
\centering\small
\begin{tabular}{@{}lcc@{}}
\toprule
Loss & $s=1$ (want $0$) & $s=0.7$ (want ${<}0$)\\
\midrule
Attraction only & $+0.719$ & $+0.117$\\
Debiased, \eqref{eq:debiased} & $+0.004$ & $-0.382$\\
Debiased, repulsion on blocks of $64$ & $-0.272$ & $-0.575$\\
Product coupling ($\epsilon\to\infty$) & $-0.001$ & $+0.001$\\
Sinkhorn baseline ($64$ vs.\ $128$ / $64$) & $-0.035$ & $-0.332$\\
\bottomrule
\end{tabular}
\end{table}

\begin{table}[h]
\caption{Drifting in latent space (ImageNet $256\times256$, $30$k steps): in-training FID of $50$k samples (one seed) by sampling guidance scale $\omega$.}
\label{tab:imagenet-latent}
\centering\small
\begin{tabular}{@{}lccccccc@{}}
\toprule
$\omega$ & $1.0$ & $1.5$ & $2.0$ & $2.5$ & $3.0$ & $3.5$ & best\\
\midrule
Drifting & $16.11$ & $9.29$ & $7.45$ & $7.36$ & $8.01$ & $8.79$ & $7.36$\\
Drifting + MM, v1 & $14.51$ & $9.15$ & $6.94$ & $6.38$ & $6.63$ & $7.22$ & $6.38$\\
Drifting + MM, v3 & $\mathbf{14.11}$ & $\mathbf{8.91}$ & $\mathbf{6.79}$ & $\mathbf{6.30}$ & $\mathbf{6.57}$ & $\mathbf{7.19}$ & $\mathbf{6.30}$\\
\bottomrule
\end{tabular}
\end{table}

\subsection{Per-feature MMC and the W-Flow loss}\label{app:imagenet-wflow}

The post-training loss of Priming is the Sinkhorn-divergence loss of W-Flow \citep{han2026}, applied feature by feature: its gradient is the Sinkhorn field of W-Flow, estimated on mini-batches with an independent batch for the self-transport term. Per-feature MMC keeps the cost and the attraction-minus-repulsion structure, and changes the plans. We write both losses in one form to see what this does to the gradient.

\paragraph{One form for both losses.} Fix a class and a feature map $f$, and write $u_i=\phi_f(x_i)/\sigma_f$, $v_j=\phi_f(y_j)/\sigma_f$ and $u'_j=\phi_f(x'_j)/\sigma_f$ for the scaled features of $n$ outputs, $M$ real images and $M'$ repulsion samples, so that $c_f=\frac{w_f}{2}\norm{u-v}^2$. Up to the factor $\kappa$, both losses read
\begin{equation}\label{eq:plan-loss}
\ell_f=\frac{w_f}{2}\Big[\sum_{i,j}P_{ij}\norm{u_i-v_j}^2-\sum_{i,j}Q_{ij}\norm{u_i-\sg u'_j}^2\Big],
\end{equation}
with plans $P\in\Pi(\frac1n\mathbf 1_n,\frac1M\mathbf 1_M)$ and $Q\in\Pi(\frac1n\mathbf 1_n,\frac1{M'}\mathbf 1_{M'})$ held fixed in the gradient. Only the plans differ.
\begin{itemize}
\item \emph{Sinkhorn (Priming, W-Flow).} $n=64$ outputs, $M=128$ fresh real images and $M'=64$ fresh repulsion samples. $P$ minimizes $\inner{C}{P}+\epsilon\sum_{ij}P_{ij}\log P_{ij}$ with $C_{ij}=\frac12\norm{u_i-v_j}^2$, and is a mixture of the plans for $\epsilon=10^{-3}$ and $10^{-2}$ (weights $0.75$, $0.25$); $Q$ likewise.
\item \emph{Per-feature MMC.} $M=M'=nm$: the targets and repulsion samples that the round assigned to the $n$ atoms of the update. $P$ and $Q$ are exact plans ($\epsilon=0$). The margins of $nmP$ are integers ($m$ per row, $1$ per column), so the optimal vertex is integral: $P_{ij}=\frac1{nm}$ on the $m$ targets $\sigma_f(i,1),\dots,\sigma_f(i,m)$ of output $i$ and $0$ elsewhere, and \eqref{eq:plan-loss} is \eqref{eq:debiased} restricted to feature $f$.
\end{itemize}
In both cases, holding the optimal plan fixed gives the gradient of the transport value: of $\OT_\epsilon$ by the envelope theorem, and of $\OT_0$ wherever the optimal plan is unique. So \eqref{eq:plan-loss} differentiates $\OT_\epsilon(\hat\nu,\hat\mu_1)-\OT_\epsilon(\hat\nu,\sg\hat\nu')$ on the batch, with $\epsilon>0$ for Sinkhorn and $\epsilon=0$ for MMC.

\paragraph{The gradient is a difference of barycenters.} Let $T_P(i)=n\sum_jP_{ij}v_j$ and $T_Q(i)=n\sum_jQ_{ij}u'_j$ be the barycentric projections of the two plans. Both plans give every output the mass $\frac1n$, so $u_i$ cancels:
\begin{equation}\label{eq:plan-grad}
-\nabla_{u_i}\ell_f=\frac{w_f}{n}\big(T_P(i)-T_Q(i)\big).
\end{equation}
For fixed plans, the loss is affine in the outputs, and the force on output $i$ is the gap between the plan-weighted mean of its targets and that of its repulsion samples. For Sinkhorn plans, $T_P-T_Q$ is the W-Flow field $T^\epsilon_{q,p}-T^\epsilon_{q,q}$ on the batch, and \eqref{eq:plan-loss} has the gradient of the W-Flow regression with step $\eta=\frac12$. For MMC, $T_P(i)$ is the mean of the $m$ targets of output $i$, and $T_Q(i)$ the mean of its $m$ repulsion samples. The two forces differ in four ways.

\paragraph{(a) The mean force is the same.} For any plan with uniform column marginals, $\frac1n\sum_iT_P(i)=\frac1M\sum_jv_j=:\bar v$. The batch mean of the force \eqref{eq:plan-grad} is therefore $\frac{w_f}{n}(\bar v-\bar u')$ for both losses and every $\epsilon$. The plans only distribute the force around this common translation. As $\epsilon\to\infty$, $P$ tends to the product coupling, every output receives the same force, and only the feature means are matched (\cref{tab:imagenet-toy}). At $\epsilon=0$, each output is pulled towards its own partners.

\paragraph{(b) Entropic plans attenuate the restoring force.} Consider one coordinate in population, with outputs $\mathcal N(m_a,a^2)$, targets $\mathcal N(m_b,b^2)$ and the cost $\frac12(u-v)^2$ (for isotropic Gaussians the entropic plan factorizes over coordinates). The entropic plan is Gaussian \citep{janati2020entropic}. Minimizing $-c-\frac\epsilon2\log\big(1-\frac{c^2}{a^2b^2}\big)$ over its cross-covariance $c$ gives $c_\epsilon(a,b)=\frac12\big(\sqrt{4a^2b^2+\epsilon^2}-\epsilon\big)$, so $T_P(u)=m_b+\frac{c_\epsilon(a,b)}{a^2}(u-m_a)$ and $T_Q(u)=m_a+\frac{c_\epsilon(a,a)}{a^2}(u-m_a)$. The force is
\[
T_P(u)-T_Q(u)=(m_b-m_a)+G_\epsilon\,\frac{b-a}{a}\,(u-m_a),\qquad G_\epsilon=\frac{c_\epsilon(a,b)-c_\epsilon(a,a)}{a(b-a)}.
\]
At $\epsilon=0$, $G_0=1$, and the unit step $u\mapsto u+T_P(u)-T_Q(u)=m_b+\frac ba(u-m_a)$ is the Monge map, i.e.\ the hard Minimize step. For $\epsilon>0$, $0<G_\epsilon<1$. The mean is corrected at full gain, but the spread only at gain $G_\epsilon$. Near equilibrium ($b\to a$), $G_\epsilon\to(1+\epsilon^2/4a^4)^{-1/2}$, and $G_\epsilon\approx a(a+b)/\epsilon$ when $\epsilon\gg ab$. A single $\epsilon$ is shared by all $97$ maps, whose scales differ, so each feature sees a different gain. On real batches the plans are far from this population limit. In the Sinkhorn baseline late in training, a row of $P$ spreads over $e^H\approx5.4$ of the $128$ targets ($H$: entropy of the row; weighted mean over features; $2.9$ at $\epsilon=10^{-3}$ and $19$ at $10^{-2}$). A row of $Q$ spreads over $3.0$ of the $64$ repulsion samples.

\paragraph{(c) Matched shapes keep the debiasing exact.} The two plans of the Sinkhorn baseline have different shapes, $64\times128$ and $64\times64$. As $\epsilon\to0$, they would give each output $2$ targets but only $1$ repulsion sample. The two terms of \eqref{eq:plan-grad} are then not exchangeable at $\nu=\mu_1$, and \cref{prop:debias}(i) does not apply. In the Gaussian check, the expected scale gradient of the baseline at the solution is $-0.035$ (\cref{tab:imagenet-toy}). Entropic smoothing keeps this residual small, whereas exact plans with repulsion blocks $8\times$ smaller than the attraction blocks give $-0.272$. MMC builds both plans by the same rule on pools of the same size, so every output has exactly $m$ partners on each side ($e^H=m$), and (i) holds at a frozen generator with exchangeable pools. Equal shapes alone do not give this symmetry after the parameters have been trained on reused pools within a round.

\paragraph{(d) Pre-matched partners lower the noise without blurring.} The baseline draws its $128$ real images per class i.i.d.\ at every update. With exact per-feature plans on such draws, the per-sample force is very noisy (net-force energy $.237$ in \cref{tab:imagenet-plans}), and the entropic plan brings it down to $.148$ by averaging, at the price of (b). MMC takes the partners of each update from the round's joint matching, so the $m$ targets of an atom are already close to it in the summed cost. Re-solving per feature within this pool keeps exact plans and lowers the energy to $.081$. Both losses thus reduce the variance of the same estimator \eqref{eq:plan-grad}: Sinkhorn by blurring the plan over more partners, and MMC by averaging over $m$ pre-matched partners with an exact plan. Finally, for $\epsilon>0$ the plan, and hence the force, varies smoothly with the outputs. For $\epsilon=0$, $\OT_0$ is a minimum of finitely many quadratics (one per vertex), so $\ell_f$ is piecewise quadratic and the force jumps when the optimal plan changes. MMC re-solves the per-feature plans at every update, so each step uses the exact displacement at the current outputs.

%% file: sections/appendix_rl.tex
\providecommand{\RLtbd}{\textcolor{red}{\textit{tbd}}}
\providecommand{\clip}[1]{\lfloor #1\rceil}

\section{Offline reinforcement learning}\label{app:rl}

\paragraph{Agent.} We fork the official FQL implementation \citep{park2025fql}. The critic (two 4$\times$512 MLPs with layer normalization; the TD target takes the minimum of the two target critics on every dataset, where FQL does so on antmaze only), the one-step actor (a 4$\times$512 MLP taking $(s,z)$), the optimizer (Adam, learning rate $3\cdot10^{-4}$, batch size 256), the Polyak rate $5\cdot10^{-3}$ and the per-environment BC weight $\alpha$ (300 on cube and scene, 1000 on puzzle, 10 on antmaze) are FQL's. The behavior model $T_b$ and the mean regressor $\bar a_\psi$ have the actor's architecture. One training step is: critic TD step; $K=7$ proposals (re-centered \eqref{eq:rl-recenter} on scene) and scores \eqref{eq:rl-weights} at the 256 batch states; systematic resampling of $m=4$ targets per state; $m$ atoms and $m$ independent samples of the policy per state and their exact plans; actor step on \eqref{eq:rl-actor}; Polyak and moving-average updates.

\paragraph{Behavior model.} A batch of 256 dataset states is split into blocks of $n=64$ atoms. Each atom brings $m=4$ partner transitions, its own and three at states drawn among the 16 nearest states from other episodes. The two capacity-$m$ plans of a block ($64\times256$) are solved exactly by the network simplex with the cost \eqref{eq:rlcost}, with $\lambda=0.01$ on the manipulation datasets and $0.1$ on antmaze. $T_b$ is trained for $5\cdot10^5$ steps with a cosine learning rate, on seed 0, and frozen; the same $T_b$ serves all seeds, discounts and tasks of a dataset. A separate behavior model is necessary: candidates drawn from the policy itself have the policy's law, so attraction and repulsion cancel on them, and the targets reweight the policy's samples without pulling it towards the data.

\paragraph{A one-step behavior model is enough.} Replacing $T_b$ by FQL's 10-step BC flow as the proposal, all else equal, changes the default-task average from $94.4$ to $94.9$ (cosine learning rate, no re-centring; \cref{tab:rl-default}). The two proposals trade wins per task: $T_b$ is better on cube ($+5.6$), the flow on scene ($+6.2$), a gap that the re-centring below closes. A training step costs 4.3--4.9\,ms on one A6000 GPU (3.2--4.5\,ms with the BC-flow proposal), plus the pre-training of $T_b$ once per dataset, and an action costs one network call at test time.

\paragraph{Re-centered proposal.} Because neighboring states share partners, $T_b(s,\cdot)$ has the right spread but its center is averaged over neighboring states. On the scene dataset, this blurs the fine approach to an object: the policy closes the gripper 1.7--3.3\,cm from the center of the cube, against 0.3\,cm in the data. We keep the shape of $T_b$ and take the center from a conditional-mean regressor $\bar a_\psi(s)$, trained jointly by $\min_\psi\E_{\mathcal D}\norm{\bar a_\psi(s)-a}^2$. The $K$ proposals at a state $s$ are then
\begin{equation}\label{eq:rl-recenter}
a^k=\Big\lfloor \bar a_\psi(s)+\sqrt{\tfrac{K}{K-1}}\,\Big(T_b(s,\varepsilon^k)-\frac1K\sum_{l=1}^KT_b(s,\varepsilon^l)\Big)\Big\rceil,\qquad \varepsilon^{1:K}\sim \mu_0,\quad k=1,\dots,K,
\end{equation}
where $\sqrt{K/(K-1)}$ restores the variance removed by subtracting the sample mean. If $T_b$ is exact, $\bar a_\psi(s)$ is the mean of $T_b(s,\cdot)$, and \eqref{eq:rl-recenter} leaves the law of the proposals unchanged as $K\to\infty$. A larger $\lambda$ does not fix the blurred center: once the price binds, every atom takes its own state's partners and the spread of $T_b$ collapses (from $0.054$ to $0.007$--$0.011$). On the tuning seeds, re-centring raises scene task 3 from $82.0$ to $91.0$, and the gripper closes 0.6--1.0\,cm from the cube center. Together with a constant learning rate, which removes late critic blow-ups on scene, it raises the evaluation-seed scores from $89.1$ to $96.4$ on task 2 and from $59.3$ to $84.2$ on task 3.

\paragraph{Two settings.} We run MMC and AG in two settings of the action and reward interface, all else in our protocol (discount, $10^6$ steps, evaluation): S, single actions with OGBench's default reward, and C, the setting of AG's published experiments, with open-loop chunks of 5 actions and a sparse reward ($-1$ until the task is solved, $0$ after). The sparse reward differs from OGBench's default only on scene and puzzle, where the default counts the unsolved subtasks; on cube and antmaze, the default reward is already $-1/0$. \Cref{tab:rl-settings} gives the mean per dataset of both methods in both settings. Neither setting is better for every method and dataset, and we report each method in the setting with the higher mean per dataset (\cref{fig:rl-bars}): S on cube and antmaze and C on scene and puzzle for MMC, C on cube, scene and puzzle and S on antmaze for AG. This choice is made on the reported seeds, for both methods; FQL is run in S only.

\paragraph{MMC with action chunks.} The behavior model and the policy output a chunk $(a_t,\dots,a_{t+4})$ as one vector of $\R^{5d_a}$, on which the plans, the proposals and the losses of \cref{sec:rl-bc,sec:rl-tilt} act unchanged; clipping and the box penalty act coordinate-wise. As in AG, the critic $Q_\phi(s_t,a_{t:t+5})$ is trained on the 5-step target $\sum_{i=0}^{4}\gamma^i r_{t+i}+\gamma^5\min_{l}\bar Q_{\phi_l}(s_{t+5},a')$, with $a'$ a chunk of the policy at $s_{t+5}$; sampled chunks never cross an episode end. $T_b$ is pre-trained again on chunks ($5\cdot10^5$ steps, same $n$, $m$ and $\lambda$; the partner of a transition is the chunk that starts there). At test time, the 5 actions of a chunk are executed open loop. All other choices are kept from the single-action recipe of each dataset, without re-tuning, and we report evaluation seeds 2--4. In C, MMC solves scene task 5 ($0.2\to55.3$; seeds $72.7$, $74.0$ and $19.3$) but drops on task 3 ($84.2\to64.4$), and reaches $100\%$ on every puzzle task. It loses $13.6$ points on cube and fails on antmaze tasks 2, 4 and 5 for every seed ($88.7\to14.2$ on the dataset).

\paragraph{Advantage guidance.} We run the official AG implementation with the hyperparameters of its OGBench experiments (IQL critic \citep{kostrikov2022offline} with two $Q$ networks and a value network, $2\times128$ MLPs, expectile $0.9$; $4\times512$ flow actors; 7 actions imagined by the reference BC flow per state; residual parameterization; unconditional loss weight $0.1$; batch size 256), with our discount and our evaluation protocol, in both settings. Its published results use C with $5\cdot10^5$ steps and 10 seeds $\times$ 30 episodes. The implementation reproduces there: on puzzle task 4, two seeds give $49.4$ at the published guidance weight, against $63.0{\pm}8.4$ published over 10 seeds. In our protocol, C gives AG $96.5$ on cube, $93.7$ on scene and $95.8$ on puzzle, above its published $94.9$, $86.0$ and $79.3$ (\cref{tab:rl-all}). In S, it scores at most $3.1\%$ at every guidance weight on puzzle tasks 2--5. The two parts of C play different roles. Chunks alone account for the gain on cube, where both rewards coincide ($79.8\to96.5$). With chunks but the default reward (seeds 0--1), AG stays at or below $10.3\%$ at every guidance weight on puzzle tasks 2--5 and scene tasks 4--5: the sparse reward is what solves them. On antmaze, chunks lower AG from $30.2$ to $21.2$. We did not run FQL in C; AG reports it there at $95.7$ on cube, $59.7$ on scene and $46.3$ on puzzle ($5\cdot10^5$ steps), against $91.6$, $72.7$ and $84.5$ in our runs in S.

\begin{table}[!htb]
\caption{Mean success (\%) per dataset in the two settings, S (single actions, OGBench reward) and C (5-step action chunks, sparse reward, as in AG). Bold: the setting reported for each method and dataset (\cref{fig:rl-bars}); \emph{reported} combines them. Default tasks: mean over the four default tasks. MMC: evaluation seeds 2--4, online actor (moving-average actor in brackets). AG: published guidance weight, seeds 0--4. FQL: matched discount, seeds 0--2.}
\label{tab:rl-settings}
\centering\footnotesize\setlength{\tabcolsep}{4.5pt}
\begin{tabular}{@{}llcccccc@{}}
\toprule
method & setting & cube & scene & puzzle-3x3 & antmaze-large & all 20 & default tasks\\
\midrule
MMC & S & \textbf{92.4} & 71.2 & 99.3 & \textbf{88.7} & 87.9 (88.3) & 95.3\\
 & C & 78.8 & \textbf{79.8} & \textbf{100.0} & 14.2 & 68.2 (70.0) & 72.8\\
 & reported & 92.4 & 79.8 & 100.0 & 88.7 & 90.2 (92.1) & 96.1\\
\midrule
AG & S & 79.8 & 50.1 & 16.2 & \textbf{30.2} & 44.1 & 62.7\\
 & C & \textbf{96.5} & \textbf{93.7} & \textbf{95.8} & 21.2 & 76.8 & 85.3\\
 & reported & 96.5 & 93.7 & 95.8 & 30.2 & 79.1 & 91.3\\
\midrule
FQL & S & 91.6 & 72.7 & 84.5 & 78.8 & 81.9 & 85.8\\
\bottomrule
\end{tabular}
\end{table}

\begin{table}[!htb]
\caption{Default tasks: success (\%), mean${\pm}$std over seeds; for MMC, online\,/\,moving-average actor. Settings S and C as in \cref{tab:rl-settings}; \emph{reported}: the better setting per dataset. The rows below MMC in S use S. Matched $\gamma$: 0.995 on manipulation, 0.99 on antmaze (FQL publishes 0.99 on all four). Persistent MMC: regression onto persistent conditional assignments (\cref{app:persistent-alg}) plus the policy-gradient term, without tilt. Bold: best of MMC and AG as reported and FQL at matched $\gamma$. $^\dagger$AG's own setting, published values \citep[Table 5]{zhou2026reinforcement}.}
\label{tab:rl-default}
\centering\footnotesize\setlength{\tabcolsep}{3pt}
\begin{tabular}{@{}llccccc@{}}
\toprule
 & seeds & cube & scene & puzzle-3x3 & antmaze-large & mean\\
\midrule
\textbf{MMC}, reported & 2--4 & $96.0{\pm}2.7$\,/\,95.6 & $\mathbf{99.1}{\pm}1.0$\,/\,99.8 & $\mathbf{99.8}{\pm}0.4$\,/\,99.6 & $\mathbf{89.3}{\pm}2.4$\,/\,95.8 & $\mathbf{96.1}$\,/\,97.7\\
MMC, S & 2--4 & $96.0{\pm}2.7$\,/\,95.6 & $96.4{\pm}1.0$\,/\,93.1 & $99.6{\pm}0.4$\,/\,99.1 & $89.3{\pm}2.4$\,/\,95.8 & 95.3\,/\,95.9\\
\quad tuning seeds & 0--1 & 96.0\,/\,93.3 & 92.4\,/\,96.0 & 98.7\,/\,100 & 95.0\,/\,94.3 & 95.5\,/\,95.9\\
\quad cosine lr, no re-centring & 2--4 & $96.0{\pm}2.7$\,/\,95.6 & $89.1{\pm}5.8$\,/\,91.8 & $99.6{\pm}0.4$\,/\,99.1 & $92.7{\pm}1.4$\,/\,93.6 & 94.4\,/\,95.0\\
\quad same, BC-flow proposal & 2--4 & $90.4{\pm}4.0$\,/\,88.0 & $95.3{\pm}5.2$\,/\,98.0 & $99.8{\pm}0.4$\,/\,99.8 & $94.2{\pm}4.0$\,/\,95.8 & 94.9\,/\,95.4\\
MMC, C & 2--4 & $75.3{\pm}2.3$\,/\,75.1 & $99.1{\pm}1.0$\,/\,99.8 & $99.8{\pm}0.4$\,/\,99.6 & $16.9{\pm}10.2$\,/\,22.4 & 72.8\,/\,74.2\\
\midrule
FQL, matched $\gamma$ & 0--2 & $95.3{\pm}0.7$ & $93.6{\pm}5.4$ & $76.9{\pm}4.3$ & $77.6{\pm}10.9$ & 85.8\\
FQL, published ($\gamma$ 0.99) & 0--2 & $94.7{\pm}2.7$ & $82.2{\pm}8.4$ & $13.8{\pm}4.3$ & $77.6{\pm}10.9$ & 67.1\\
Persistent MMC, matched $\gamma$ & 2--4 & $94.0{\pm}0.7$ & $90.2{\pm}7.3$ & $84.4{\pm}21.9$ & $95.6{\pm}0.9$ & 91.1\\
Persistent MMC, $\gamma$ 0.99 & 0--4 & $92.5{\pm}2.5$ & $74.7{\pm}4.8$ & $35.1{\pm}6.1$ & $95.6{\pm}0.9$ & 74.5\\
\midrule
AG, reported & 0--4 & $\mathbf{99.2}{\pm}0.7$ & $98.0{\pm}1.1$ & $91.3{\pm}5.0$ & $76.7{\pm}8.8$ & 91.3\\
AG, S & 0--4 & $82.0{\pm}9.7$ & $92.1{\pm}7.4$ & $0.0{\pm}0.0$ & $76.7{\pm}8.8$ & 62.7\\
AG, C & 0--4 & $99.2{\pm}0.7$ & $98.0{\pm}1.1$ & $91.3{\pm}5.0$ & $52.7{\pm}5.9$ & 85.3\\
AG, published$^\dagger$ & 10 & 95.3 & 99.7 & 63.0 & -- & --\\
\bottomrule
\end{tabular}
\end{table}

\begin{table}[p]
\caption{All 20 tasks (success \%, mean over seeds; default task marked $^\ast$). Settings S and C as in \cref{tab:rl-settings}; in bold, the setting reported for MMC and AG (\cref{fig:rl-bars}). MMC: evaluation seeds 2--4, online actor (moving-average actor in brackets). FQL: seeds 0--2. AG in our protocol: published guidance weight, seeds 0--4. Bold mean: best per dataset among the reported settings. $^\dagger$AG's published values in its own setting ($5\cdot10^5$ steps, 10 seeds) \citep[Table 5]{zhou2026reinforcement}; AG reports no antmaze results.}
\label{tab:rl-all}
\centering\footnotesize\setlength{\tabcolsep}{4.5pt}
\begin{tabular}{@{}lllcccccc@{}}
\toprule
dataset & method & setting & task 1 & task 2 & task 3 & task 4 & task 5 & mean\\
\midrule
cube-single & MMC & \textbf{S} & 94.4 & 96.0$^\ast$ & 94.9 & 89.8 & 86.9 & 92.4 (91.9)\\
 & MMC & C & 74.7 & 75.3$^\ast$ & 82.2 & 81.6 & 80.0 & 78.8 (80.8)\\
 & FQL, matched $\gamma$ & S & 90.2 & 95.3$^\ast$ & 96.7 & 90.7 & 85.3 & 91.6\\
 & FQL, published ($\gamma$ 0.99) & S & 93.3 & 94.7$^\ast$ & 95.3 & 89.1 & 85.8 & 91.6\\
 & AG & \textbf{C} & 96.7 & 99.2$^\ast$ & 98.9 & 96.0 & 91.9 & \textbf{96.5}\\
 & AG & S & 80.5 & 82.0$^\ast$ & 86.3 & 74.1 & 76.3 & 79.8\\
 & AG, published$^\dagger$ & C & 96.7 & 95.3$^\ast$ & 98.3 & 93.7 & 90.7 & 94.9\\
\midrule
scene & MMC & \textbf{C} & 100.0 & 99.1$^\ast$ & 64.4 & 80.0 & 55.3 & 79.8 (84.8)\\
 & MMC & S & 98.0 & 96.4$^\ast$ & 84.2 & 77.3 & 0.2 & 71.2 (70.3)\\
 & FQL, matched $\gamma$ & S & 100.0 & 93.6$^\ast$ & 94.7 & 74.9 & 0.2 & 72.7\\
 & FQL, published ($\gamma$ 0.99) & S & 99.8 & 82.2$^\ast$ & 96.0 & 10.9 & 0.0 & 57.8\\
 & AG & \textbf{C} & 100.0 & 98.0$^\ast$ & 73.7 & 99.2 & 97.7 & \textbf{93.7}\\
 & AG & S & 97.1 & 92.1$^\ast$ & 58.9 & 2.5 & 0.0 & 50.1\\
 & AG, published$^\dagger$ & C & 99.7 & 99.7$^\ast$ & 38.0 & 99.3 & 93.3 & 86.0\\
\midrule
puzzle-3x3 & MMC & \textbf{C} & 100.0 & 100.0 & 100.0 & 99.8$^\ast$ & 100.0 & \textbf{100.0} (99.9)\\
 & MMC & S & 99.8 & 99.8 & 99.3 & 99.6$^\ast$ & 98.0 & 99.3 (99.1)\\
 & FQL, matched $\gamma$ & S & 99.3 & 88.7 & 76.9 & 76.9$^\ast$ & 80.7 & 84.5\\
 & FQL, published ($\gamma$ 0.99) & S & 93.3 & 12.9 & 10.9 & 13.8$^\ast$ & 16.9 & 29.6\\
 & AG & \textbf{C} & 100.0 & 98.4 & 93.9 & 91.3$^\ast$ & 95.5 & 95.8\\
 & AG & S & 80.8 & 0.0 & 0.0 & 0.0$^\ast$ & 0.0 & 16.2\\
 & AG, published$^\dagger$ & C & 98.7 & 93.7 & 69.3 & 63.0$^\ast$ & 72.0 & 79.3\\
\midrule
antmaze-large & MMC & \textbf{S} & 89.3$^\ast$ & 77.3 & 96.9 & 86.7 & 93.1 & \textbf{88.7} (91.7)\\
 & MMC & C & 16.9$^\ast$ & 0.0 & 54.2 & 0.0 & 0.0 & 14.2 (14.6)\\
 & FQL ($\gamma$ 0.99 $=$ published) & S & 77.6$^\ast$ & 58.9 & 94.4 & 82.4 & 80.9 & 78.8\\
 & AG & \textbf{S} & 76.7$^\ast$ & 0.0 & 19.2 & 0.0 & 55.2 & 30.2\\
 & AG & C & 52.7$^\ast$ & 0.0 & 27.6 & 3.1 & 22.5 & 21.2\\
\midrule
all 20 & MMC & reported & & & & & & \textbf{90.2} (92.1)\\
 & MMC & S & & & & & & 87.9 (88.3)\\
 & MMC & C & & & & & & 68.2 (70.0)\\
 & FQL, matched $\gamma$ & S & & & & & & 81.9\\
 & FQL, published ($\gamma$ 0.99) & S & & & & & & 64.5\\
 & AG & reported & & & & & & 79.1\\
 & AG & S & & & & & & 44.1\\
 & AG & C & & & & & & 76.8\\
\bottomrule
\end{tabular}
\end{table}

%% file: sections/appendix_samples.tex
\providecommand{\SamplePanel}[3]{\begin{minipage}[t]{0.49\textwidth}\centering\includegraphics[width=\linewidth]{images/xp_figures/samples/#1.jpg}\\[2pt]{\small #2 (#3)}\end{minipage}}
\clearpage
\section{ImageNet samples}\label{app:imagenet-samples}
\begin{figure}[H]
\centering
\SamplePanel{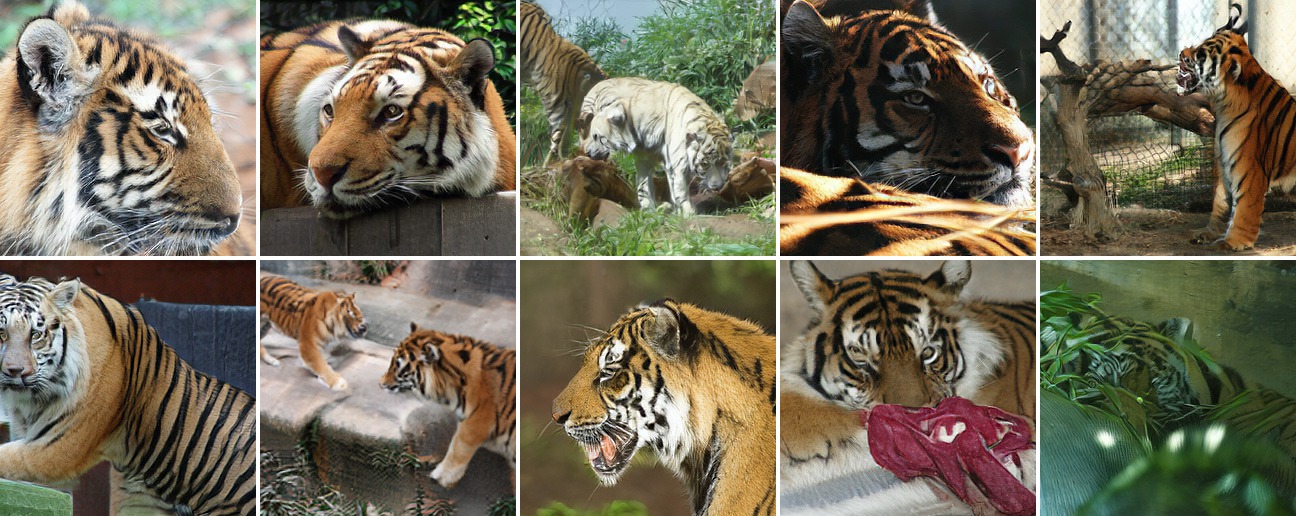}{tiger}{292}\hfill\SamplePanel{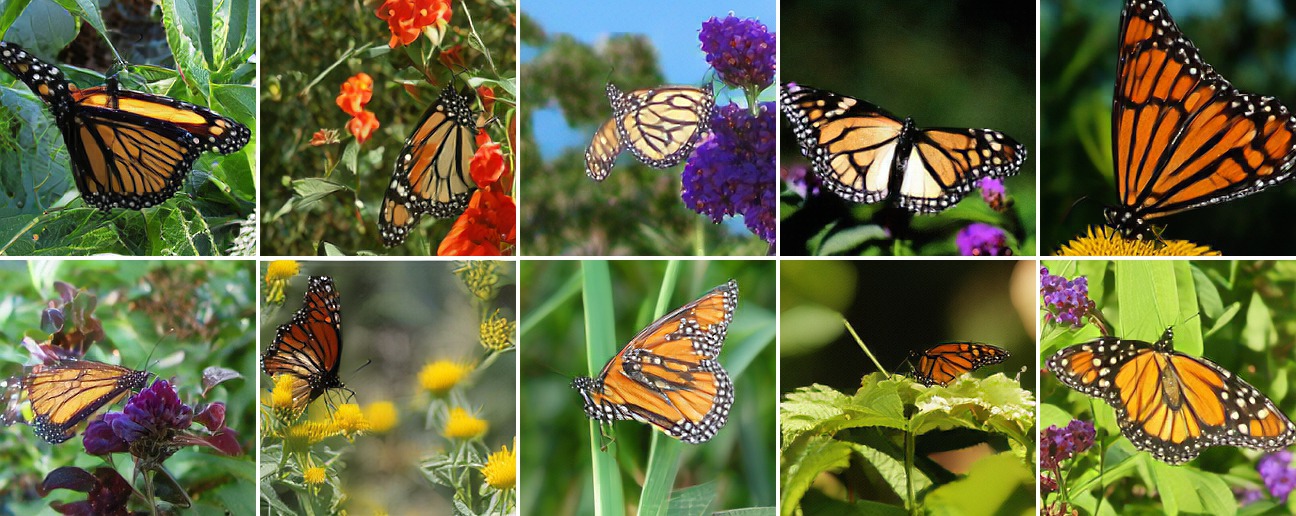}{monarch butterfly}{323}\\[8pt]
\SamplePanel{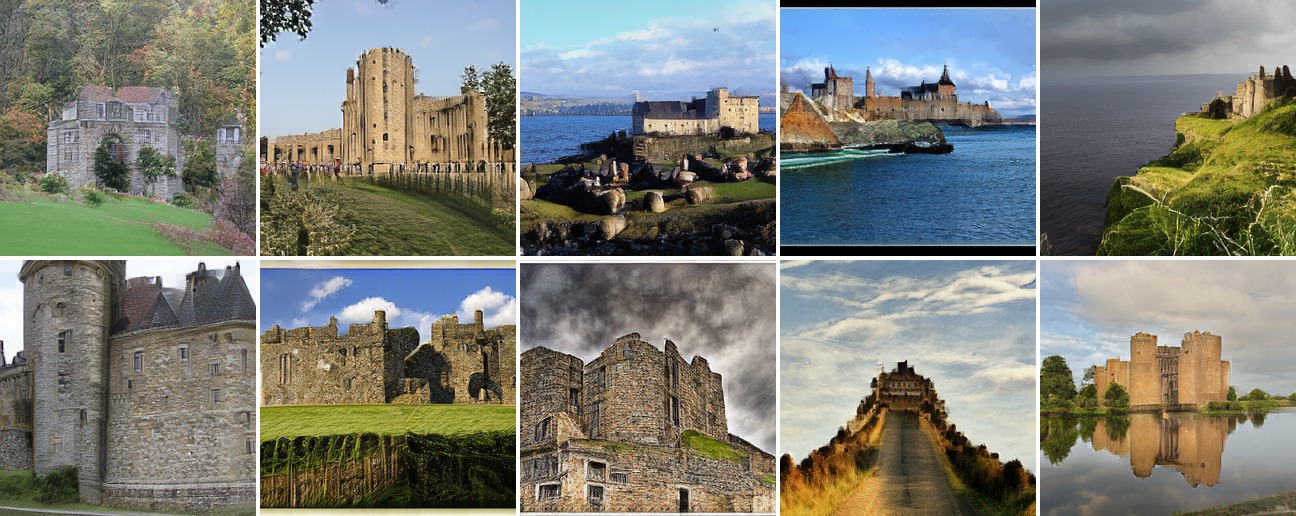}{castle}{483}\hfill\SamplePanel{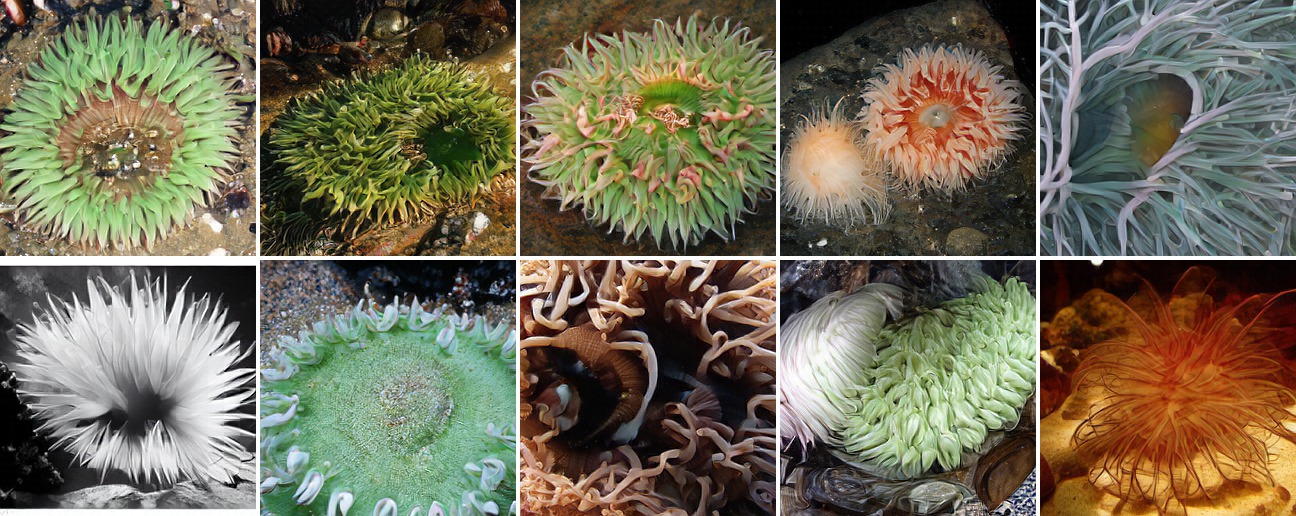}{sea anemone}{108}\\[8pt]
\SamplePanel{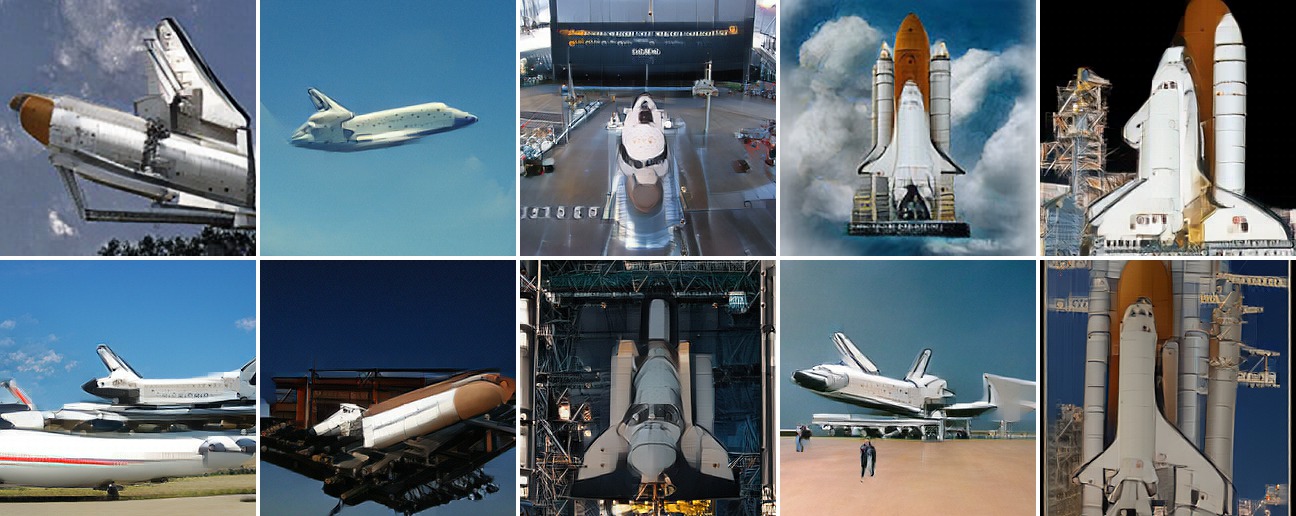}{space shuttle}{812}\hfill\SamplePanel{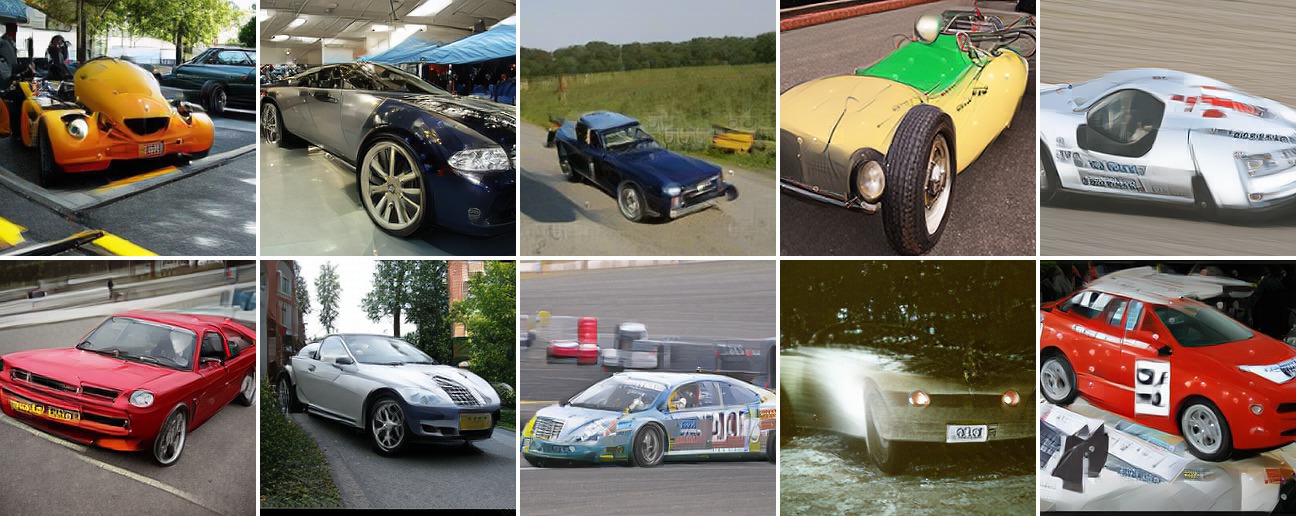}{sports car}{817}
\caption{Samples of per-feature MMC ($m{=}8$, shaped source) post-trained from Priming-L-160 (\cref{tab:imagenet}): first ten seeds of each class, one network evaluation, no guidance (\cref{app:imagenet-samples}).}
\label{fig:samples-a}
\end{figure}

\begin{figure}[H]
\centering
\SamplePanel{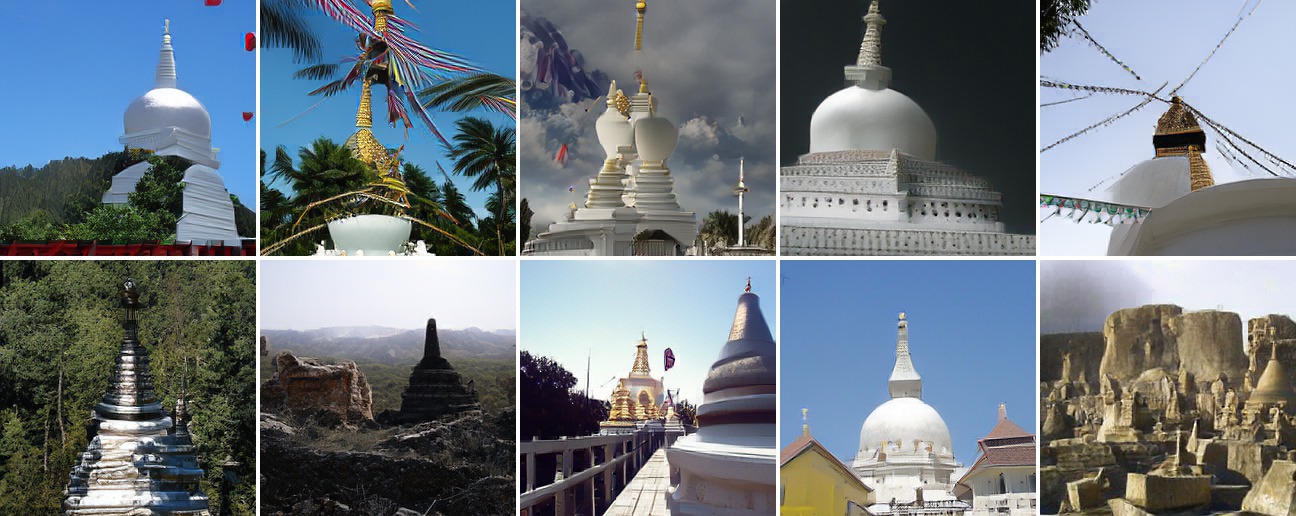}{stupa}{832}\hfill\SamplePanel{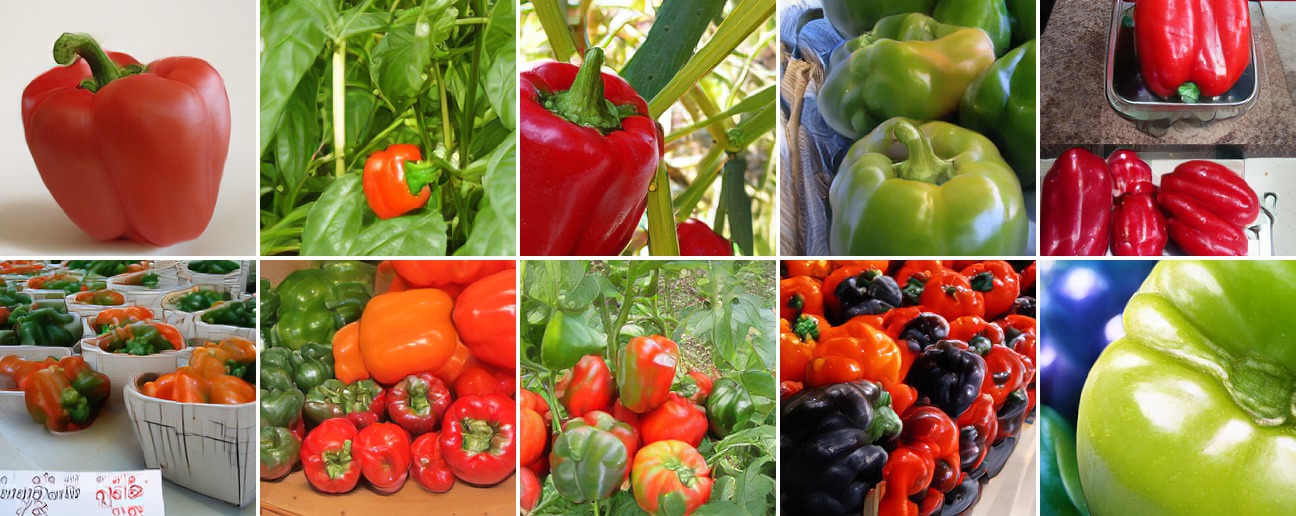}{bell pepper}{945}\\[8pt]
\SamplePanel{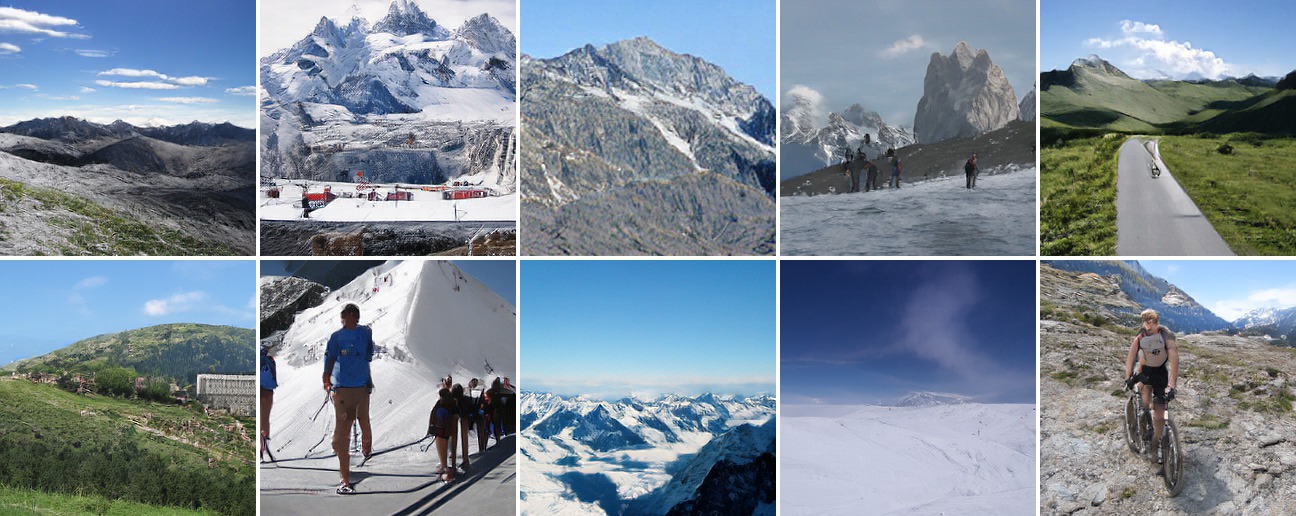}{alp}{970}\hfill\SamplePanel{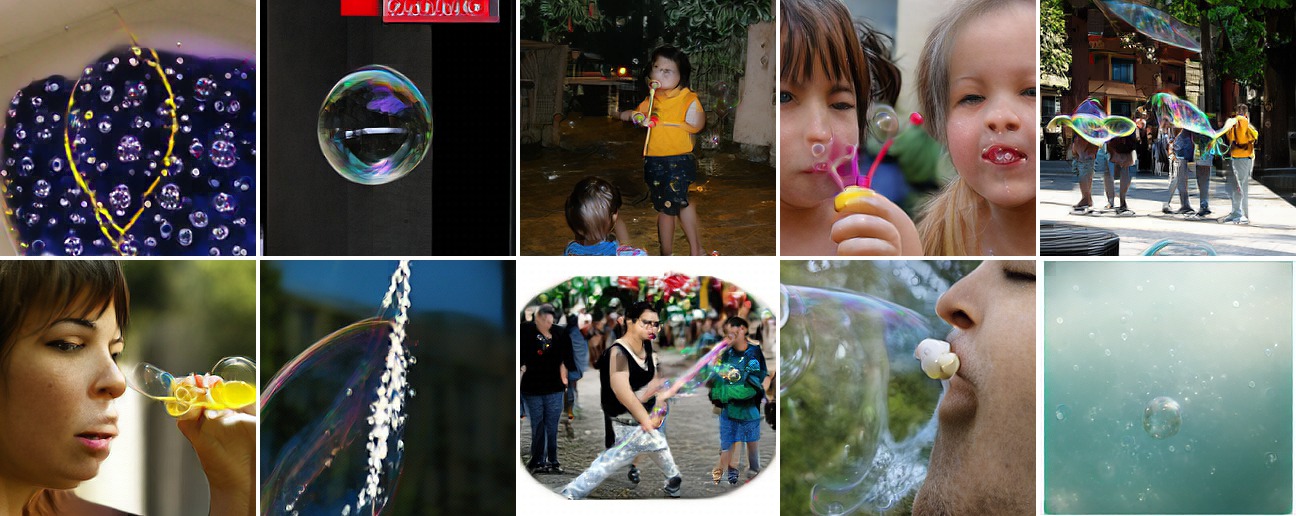}{bubble}{971}\\[8pt]
\SamplePanel{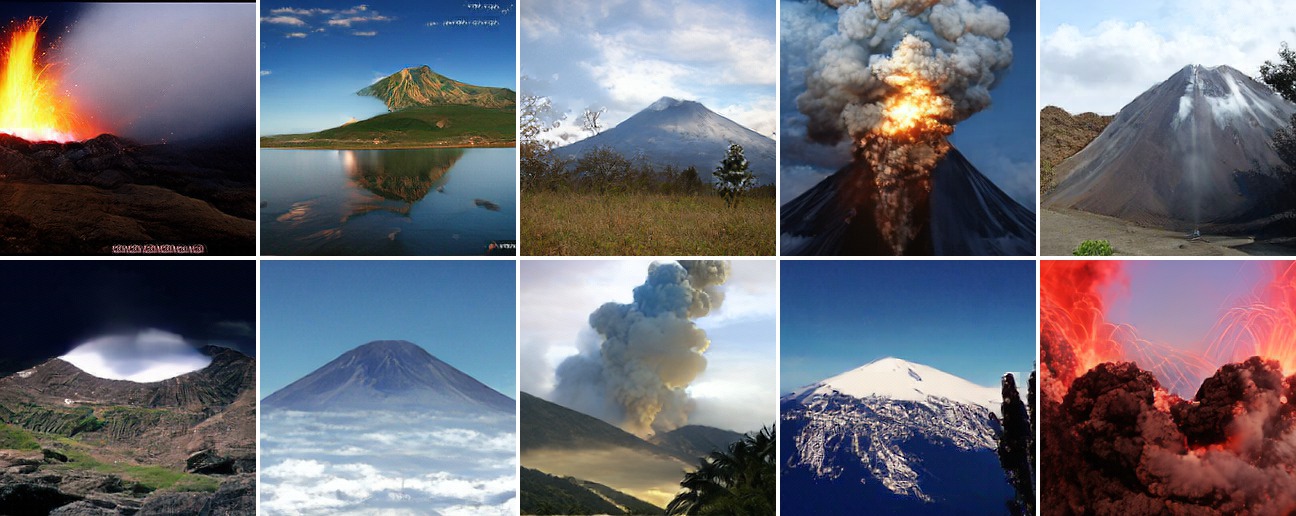}{volcano}{980}\hfill\SamplePanel{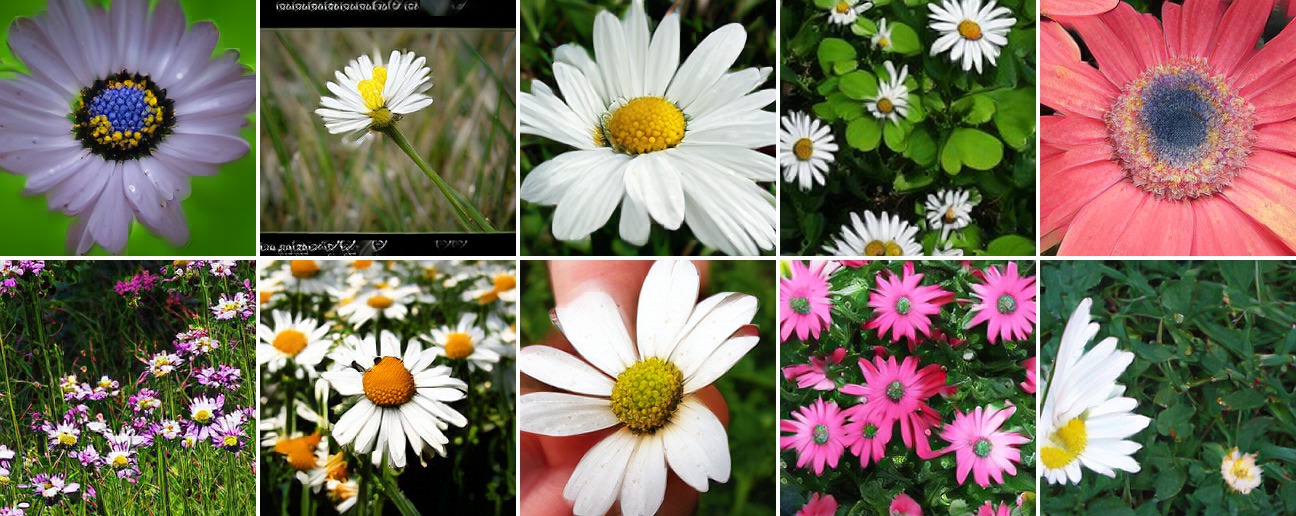}{daisy}{985}
\caption{Samples of the model of \cref{fig:samples-a}, continued.}
\label{fig:samples-b}
\end{figure}

\Cref{fig:samples-a,fig:samples-b} show samples of the best model of \cref{tab:imagenet}: per-feature MMC with $m{=}8$ and the shaped source, post-trained from Priming-L-160 (FID $1.03$, FDr$^5$ $6.77$). They use the EMA weights, one network evaluation and no guidance. 

